\documentclass[10pt,twocolumn,letterpaper]{article}
\usepackage{fontspec}
\usepackage{graphicx,amsmath,amssymb,booktabs,array,multirow,tabularx,placeins}
\usepackage[dvipsnames]{xcolor}
\usepackage[numbers,sort&compress]{natbib}
\usepackage[font=small]{caption}
\usepackage{cuted}
\usepackage[hyphens]{url}
\definecolor{linkblue}{HTML}{295777}
\definecolor{gray}{HTML}{626A72}
\definecolor{BrickRed}{HTML}{8C412D}
\definecolor{PineGreen}{HTML}{285D50}
\usepackage[pagebackref,breaklinks,colorlinks,allcolors=linkblue]{hyperref}
\hypersetup{pdftitle={WAM Beats VLA on Most Tasks in a Controlled Comparison},pdfauthor={Ying Wu, Boxuan Dong, Heshuai Li, Xuanchen Liu, Yuanhao Guo, Junyi Hu, Weijia Wu, Zhenxiong Tan, Weihao Yu}}
\renewcommand{\dbltopfraction}{0.99}
\makeatletter

\renewcommand{\section}{\@startsection{section}{1}{0pt}{-10pt plus -2pt minus -2pt}{7pt}{\normalfont\large\bfseries}}
\renewcommand{\subsection}{\@startsection{subsection}{2}{0pt}{-8pt plus -2pt minus -2pt}{5pt}{\normalfont\fontsize{11}{13}\selectfont\bfseries}}
\renewcommand{\@seccntformat}[1]{\csname the#1\endcsname.\enspace}

\renewcommand{\subsubsection}{\@startsection{subsubsection}{3}{0pt}{-6pt plus -2pt minus -2pt}{3pt}{\normalfont\normalsize\bfseries}}
\renewcommand{\@maketitle}{%
  \newpage
  \begingroup\centering
    {\Large\bfseries\@title\par}
    \vskip 13pt
    {\large\@author\par}
  \endgroup}
\makeatother
\renewenvironment{abstract}{\centerline{\large\bfseries Abstract}\vspace*{12pt}\noindent\itshape\ignorespaces}{\vspace*{12pt}}
\usepackage{enumitem}
\setlist[itemize]{noitemsep,leftmargin=*,topsep=0em}
\setlist[enumerate]{noitemsep,leftmargin=*,topsep=0em}
\newcommand{\wamvariants}{w/o~VCT omits the video co-training loss. Joint retains video supervision and lets actions attend to future video tokens during training and inference. It denoises video and actions together.}
\date{}
\newcommand{\papertitle}{WAM Beats VLA on Most Tasks in a Controlled Comparison}
\title{\papertitle}
\author{%
  Ying Wu\textsuperscript{1}\quad Boxuan Dong\textsuperscript{1}\quad Heshuai Li\textsuperscript{1}\quad
  Xuanchen Liu\textsuperscript{1}\quad Yuanhao Guo\textsuperscript{1}\\[3pt]
  Junyi Hu\textsuperscript{2}\quad Weijia Wu\textsuperscript{3}\quad
  Zhenxiong Tan\textsuperscript{3}\quad Weihao Yu\textsuperscript{1}\\[7pt]
  {\normalsize \textsuperscript{1}Peking University\qquad
   \textsuperscript{2}Southern University of Science and Technology\qquad
   \textsuperscript{3}National University of Singapore}\\[4pt]
  {\small\ttfamily
   \href{mailto:wuy26@stu.pku.edu.cn}{\textcolor{black}{wuy26@stu.pku.edu.cn}},
   \href{mailto:weihao@pku.edu.cn}{\textcolor{black}{weihao@pku.edu.cn}}}\\[1pt]
  {\normalsize Code: \href{https://github.com/iPPLab/WAM-vs-VLA}{\texttt{github.com/iPPLab/WAM-vs-VLA}}}}

\newcommand{\pairedtext}[2]{%
  \par\noindent\begin{minipage}[t]{.48\linewidth}\vspace{0pt}\noindent #1\end{minipage}\hfill%
  \begin{minipage}[t]{.48\linewidth}\vspace{0pt}\noindent #2\end{minipage}\par}
\begin{document}
\raggedbottom
\maketitle
\begin{strip}
  \centering
  \vspace*{0pt}
  \includegraphics[width=\textwidth]{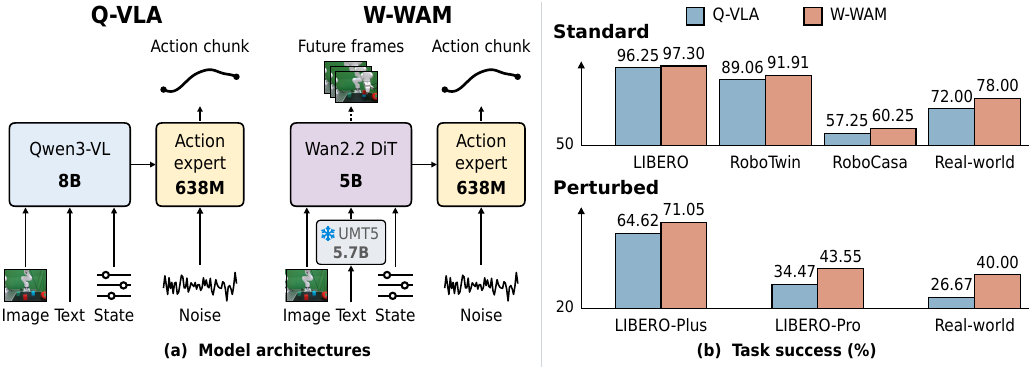}
  \captionsetup{hypcap=false}
  \captionof{figure}{Controlled comparison of Q-VLA and W-WAM. (a) Each pretrained backbone is paired with an independently trained action expert of identical design, and both policies are trained on the same demonstrations. Qwen3-VL processes image, instruction, and state tokens together. Wan processes image latents conditioned on instruction embeddings from frozen UMT5-XXL and a state token. W-WAM predicts future frames only during training (dashed arrow). (b) W-WAM achieves higher success than Q-VLA in all seven evaluations.}
  \label{fig:teaser}
  \captionsetup{hypcap=true}
\vspace{10pt}
\end{strip}
\enlargethispage{-39pt}
\begin{abstract}
Comparisons between vision-language-action models (VLAs) and world action models (WAMs) usually conflate differences in pretrained backbones, action experts, and training data. We present a controlled comparison built on two pretrained backbones of comparable scale: Qwen3-VL-8B, and Wan2.2-TI2V-5B with its frozen 5.7B UMT5-XXL text encoder. We pair each backbone with an independently trained 638M-parameter flow-matching action expert of identical design, and train the resulting policies, Q-VLA and W-WAM, on the same robot demonstrations and training schedules. Following Fast-WAM, W-WAM predicts future frames only during training, so both policies generate actions directly from the current observation at inference. W-WAM beats Q-VLA on most tasks: it wins 62 of 114 tasks across LIBERO, RoboTwin, and RoboCasa, with 20 ties, and achieves higher overall success on all three benchmarks. Under perturbations, it wins 29 of 40 tasks on LIBERO-Plus and 32 of 40 on LIBERO-Pro, and its lead in overall success grows from 1.05 percentage points on LIBERO to 6.43 and 9.08, respectively. Across four real-world tasks, W-WAM completes 78\% of standard trials versus 72\% for Q-VLA, and 40\% versus 26.67\% with distractors. The gap also widens with more data: on RoboCasa, doubling the demonstrations while halving the epochs raises W-WAM success from 60.25\% to 64.92\%, while Q-VLA declines from 57.25\% to 51.50\%. The advantage comes from video supervision: it raises success by 10.65--16.00 points across six benchmark and data-scale settings, and without it W-WAM trails Q-VLA in all six. Letting W-WAM's action expert also attend to future video tokens during both training and inference adds a further 0.50--4.67 points over standard W-WAM.
\end{abstract}
\clearpage
\section{Introduction}
\label{sec:introduction}
Vision-language-action models (VLAs) and world action models (WAMs) adapt foundation models for robot control through multimodal understanding and visual generation, respectively. Representative systems from both paradigms now use flow-matching action experts~\cite{pi0,pi05,qwenvlaofficial,fastwam}. Yet comparisons of complete systems conflate backbone architecture, action-expert design, embodied pretraining, and robot data. We ask \emph{which paradigm achieves higher task success with matched demonstrations and action experts, and under what conditions the ranking changes}.

We construct Q-VLA and W-WAM from Qwen3-VL-8B~\cite{qwen3vl} and Wan2.2-TI2V-5B~\cite{wan22}, respectively, without additional embodied pretraining. A mixture-of-transformers (MoT) architecture couples each backbone to an independently trained 638M-parameter action expert (Fig.~\ref{fig:teaser}). We match the demonstrations, optimization schedule, numerical precision, and evaluation protocol. Q-VLA learns to predict actions using the middle 30 layers of Qwen3-VL. Two variants shift these connections toward earlier or later layers.

For W-WAM, we adopt the standard Fast-WAM design for its favorable balance between task success and inference latency~\cite{fastwam}. Fast-WAM-IDM predicts future video before generating actions, and Fast-WAM-Joint generates both together. Standard Fast-WAM uses future frames as training targets but omits video generation at inference. Q-VLA and W-WAM thus both generate actions directly from the current observation, instruction, and robot state.

In the main comparison, W-WAM achieves higher aggregate success than Q-VLA on LIBERO, RoboTwin, and RoboCasa. Across these benchmarks, W-WAM wins a majority of individual tasks against Q-VLA and each of its variants. Its lead over Q-VLA widens on LIBERO-Plus and LIBERO-Pro, yet the ranking depends on the perturbation. With the original LIBERO demonstrations, every W-WAM variant outperforms Q-VLA and both variants under language changes on LIBERO-Plus. Background changes reverse this ordering.

Each policy leads on two of four standard real-world tasks. W-WAM completes more trials overall and retains its lead under each of three distractor types. Both policies have the lowest pickup and completion rates when distractors come from other training tasks. We also measure execution time and include $\pi_{0.5}$~\cite{pi05} as an external reference.

We then vary the number of demonstrations under two training schedules. On RoboCasa, we hold the training budget fixed by reducing the epoch count as the dataset grows. Doubling the demonstration pool from approximately 100 to 200 trajectories per task improves W-WAM success even as training falls from ten epochs to five. Q-VLA success declines over the same interval. On LIBERO-Plus, we fix the epoch count and add demonstrations with varied visual conditions. W-WAM gains more than Q-VLA and overtakes it under background changes. Training longer on a smaller dataset does not recover these gains.

We next distinguish video supervision from the use of video tokens for action prediction. With action supervision alone, W-WAM trails Q-VLA in all six settings. Adding a video loss during training puts W-WAM ahead of Q-VLA in all six and ahead of all three VLAs in five (Fig.~\ref{fig:wan-objectives}). In both cases, only current-frame video tokens are visible to the action expert. Allowing it to attend to future video tokens improves success further but requires generating those tokens at inference, substantially increasing latency.

Our study makes three contributions.
\begin{itemize}
  \item A controlled comparison of the VLA and WAM paradigms at the benchmark and task levels, including perturbations in simulation and on a physical robot.
  \item A study of how demonstration count and training duration affect the performance gap under a fixed training budget and a fixed epoch schedule.
  \item A comparison of training-only video supervision and explicit conditioning on future video tokens during both training and inference in terms of task success and latency, with further tests of how expert initialization and cross-attention to language and robot state affect robustness.
\end{itemize}
\section{Related work}
\label{sec:related}
\vspace{-1.5mm}
\paragraph{Vision-language-action models.}
Early VLAs extend token-based robot control~\cite{rt1} by representing actions in the vocabulary of a pretrained vision-language model~\cite{rt2,openvla}. Building on continuous action chunking~\cite{act,diffusionpolicy}, the $\pi_0$ family couples a vision-language backbone to a flow-matching action expert through shared attention~\cite{pi0,pi05}. GR00T N1, SmolVLA, and Qwen-VLA use different interfaces between the backbone and action expert~\cite{grootn1,smolvla,qwenvlaofficial}. OpenVLA-OFT and VLANeXt examine how action decoding and fine-tuning affect manipulation success~\cite{openvlaoft,wu2026vlanext}.

Large-scale robot datasets support pretraining across tasks and embodiments~\cite{oxe,droid,octo}. Studies of data scaling distinguish the effects of demonstration count, object diversity, and scene diversity~\cite{lin2024scaling}. EgoStudy examines how VLAs and WAMs benefit from scaling egocentric human data during pretraining~\cite{yuan2026egostudy}.

\vspace{-1.5mm}
\paragraph{World action models.}
Visual prediction can guide action selection or supervise policy learning~\cite{unipi,gr1,cotvla,imagewam}. Video-based WAMs often build on diffusion transformers~\cite{ddpm,dit} such as Wan~\cite{wan,wan22}. VideoVLA and DreamZero jointly generate actions and future frames~\cite{videovla,dreamzero}, whereas Fast-WAM predicts future frames only during training~\cite{fastwam}. Faster-WAM aggregates features from all video layers in one action block~\cite{fasterwam}.

GroundingPI uses a common action expert to compare its visual grounding model with several VLA and WAM backbones on manipulation tasks~\cite{yu2026groundingpi}, while VLANeXt tests whether design choices developed for VLAs also improve WAM performance on LIBERO~\cite{wu2026vlanext}. Other studies examine how policies use world representations~\cite{ma2026worldmodeling,wang2026openwam} and how generating future frames at inference affects generalization~\cite{zhou2026simplewam}.

Dyna-2 and DSWAM compare WAMs and VLAs on physical robots using matched training data~\cite{dyna2,zhu2026dswam}. Robustness studies compare the two paradigms under perturbations~\cite{zhang2026robustness} and test the effects of degraded or delayed observations~\cite{li2026liberovpro}. We compare VLA and WAM success across tasks and perturbations, then examine how data scale, training duration, and video supervision affect the gap.
\section{Method}
\label{sec:framework}
We compare the VLA and WAM paradigms within a mixture-of-transformers (MoT) architecture~\cite{pi0,fastwam} with identical action-expert designs and the same robot demonstrations (Fig.~\ref{fig:teaser}a). Q-VLA adapts a vision-language backbone through action prediction. W-WAM adapts a video backbone through joint supervision on actions and future observations. Following Fast-WAM~\cite{fastwam}, W-WAM retains video prediction during training while generating only actions at inference.

\subsection{Backbone conditioning}
The backbone encodes the task context, which the action expert reads through attention at successive layers.

\paragraph{Observation and state encoding.}
We initialize Q-VLA from Qwen3-VL-8B~\cite{qwen3vl} and W-WAM from Wan2.2-TI2V-5B~\cite{wan22}, without additional embodied pretraining. The 5B video backbone uses a separate frozen 5.68B UMT5-XXL text encoder.

Both policies condition on the current camera views $o$, the instruction $\ell$, and the robot state $s$. In Q-VLA, the image and instruction tokens form a prefix with a single token obtained by projecting $s$ into the language model's embedding space. In W-WAM, the Wan autoencoder maps the camera views to latent tokens for the current frame. We append a projected state token to the instruction embeddings from UMT5-XXL. The video backbone incorporates this context into the frame tokens through cross-attention.

\subsection{Unified action expert}
We pair each backbone with a 30-layer flow-matching action expert. We initialize the two experts independently at random and train each jointly with its backbone. Each receives language and robot state information exclusively through the backbone, with no separate state input or text cross-attention.

Let $E_{\phi_j}$ denote the backbone of policy $j\in\{Q,W\}$ and $c_j$ its layer-wise context. Given a noisy action chunk $a_t$ at flow time $t$, the action expert $A_{\theta_j}$ predicts a velocity for each step in the chunk,
\begin{equation}
 c_j=E_{\phi_j}(o,\ell,s),\qquad
 v_j(a_t,t)=A_{\theta_j}(a_t,t;c_j).
 \label{eq:encoder-expert}
\end{equation}

The expert maps a 32-step action chunk to 32 tokens, one per noisy action vector. Each block applies mixed attention followed by a feed-forward network, with flow time $t$ modulating both residual updates. A final linear layer projects the tokens back to action space. At inference, ten Euler steps transform Gaussian noise into an action chunk.

Each expert has approximately 638M parameters (Table~\ref{supp:tab-ae}). Both use BF16 for attention and feed-forward computations and FP32 for timestep modulation, normalization statistics, and gated residual updates (Appendix~\ref{supp:precision}).

\paragraph{Layer-wise attention.}
Mixed attention allows each action query to use both the observation context and the other actions in the chunk. At block $l$, the paired backbone layer supplies keys and values from the Qwen prefix or the current Wan frame. We denote these by $\widetilde K_{c,j}^{(l)}$ and $\widetilde V_{c,j}^{(l)}$ after aligning their head counts with the expert. The action tokens supply queries $Q_a^{(l)}$, keys $K_a^{(l)}$, and values $V_a^{(l)}$. Concatenating the two sets of keys and values along the token dimension gives
\begin{equation}
 h_j^{(l)}=\operatorname{Attn}\!\left(
 Q_a^{(l)},[\widetilde K_{c,j}^{(l)};K_a^{(l)}],
 [\widetilde V_{c,j}^{(l)};V_a^{(l)}]\right).
 \label{eq:mixed-attention}
\end{equation}
Qwen3-VL-8B uses grouped-query attention~\cite{qwen3vl,gqa}. In each language layer, 32 query heads share eight key--value heads in groups of four. Q-VLA follows the same sharing rule at the MoT interface. Each of the eight prefix key--value heads serves three of the expert's 24 query heads. In W-WAM, Wan uses multi-head attention~\cite{transformer} with 24 key--value heads, one per expert head. Neither interface requires an additional learned projection.

The backbone encodes the observation independently of the noisy actions. During training, the action loss updates the backbone through the keys and values in Eq.~\eqref{eq:mixed-attention}.

\paragraph{Backbone layer selection.}
In W-WAM, the 30 expert blocks pair one-to-one with the 30 Wan layers. Qwen3-VL has 36 language layers. We retain all 36 and connect the expert to a contiguous window of 30. This preserves the pretrained architecture and gives each expert block access to a single backbone layer without pooling features across depths.

Intermediate layers contribute to visual and linguistic alignment~\cite{palacios2026abstraction}. GR00T N1 reports higher manipulation success with intermediate features than with final-layer features~\cite{grootn1}. We therefore center the 30 connections on layers 4--33, leaving three layers on either side. We use this middle window (M30) as our default and refer to it simply as Q-VLA. Since layer contributions vary with depth~\cite{molevla} and the best layer depends on the backbone and task~\cite{liu2026layermystery}, we also shift the window to layers 1--30 in Q-VLA (F30) and 7--36 in Q-VLA (L30), preserving the number and order of the connections.

The window also determines how far the action loss propagates through Qwen. Layers below the window contribute to the hidden states from which the expert reads keys and values, so we retain the gradient path through these layers. Layers above the window receive no action gradient (Appendix~\ref{supp:gradients}).

\subsection{Training objectives}
We train both experts by flow matching~\cite{flowmatching} on the same action trajectories. For a demonstration chunk $a_0$ and Gaussian noise $\epsilon_a$, we construct $a_t=(1-t)a_0+t\epsilon_a$. The target velocity is $u_a=\epsilon_a-a_0$, giving the action loss
\begin{equation}
 \mathcal L_a^{(j)}=\mathbb E\!\left[
 w(t)\|v_j(a_t,t)-u_a\|_{m_a}^{2}\right],
 \label{eq:action-loss}
\end{equation}
where $w(t)$ weights the loss at time $t$ and $m_a$ excludes invalid action dimensions and time steps. We normalize the error over the action window.

Q-VLA trains its vision-language backbone with the action loss alone. W-WAM also encodes the demonstration video with a variational autoencoder (VAE). A second flow-matching loss $\mathcal L_v$ supervises the predicted velocity of the noisy video latents for subsequent frames~\cite{fastwam}. The objectives are
\begin{equation}
 \mathcal L_{\mathrm{Q\text{-}VLA}}=\mathcal L_a^{(Q)},\qquad
 \mathcal L_{\mathrm{W\text{-}WAM}}=\mathcal L_a^{(W)}+\mathcal L_v.
 \label{eq:comparison-objectives}
\end{equation}
We sample noise and timesteps independently for video and actions. We keep the first video latent clean and remove its time index from the predicted and target velocities before computing $\mathcal L_v$. Later video tokens attend to the current frame, so video supervision can update its representation. Neither current-frame nor action tokens attend to later frames in W-WAM. Section~\ref{sec:ablations} varies video supervision and the action expert's access to later video tokens.

\section{Experiments}
\label{sec:experiments}
\label{sec:results}
We compare the VLA and WAM paradigms by aggregate success rate and by task on three simulation benchmarks. LIBERO-Plus and LIBERO-Pro measure how the performance gap varies across perturbation categories. On a Franka robot, we evaluate four tasks under standard conditions and with three types of distractors. In the distractor trials, we record target pickup and task completion separately.

\subsection{Simulation setup}
\label{sec:simulation}
\paragraph{Controlled comparison.}
On each standard benchmark, we train W-WAM, Q-VLA, and two variants of Q-VLA independently on the same multi-task dataset. F30 and L30 shift the 30-layer connection window toward earlier and later layers, respectively. All four policies share an optimization schedule. We match camera views and image preprocessing so that the visual encoders yield equal token counts per observation.

\paragraph{Training and execution.}
We optimize the backbone and action expert jointly with AdamW~\cite{adamw}. The learning rate increases linearly to $10^{-4}$ over the first 5\% of training and follows a cosine decay to $10^{-6}$. The number of actions executed before replanning depends on the control protocol of each benchmark. Appendix~\ref{supp:sim-training} reports the data splits and optimizer updates for each training schedule.

\paragraph{LIBERO.}
Following Fast-WAM~\cite{fastwam}, we train one policy per configuration across the four LIBERO suites~\cite{libero}. Each suite contains ten tasks, with approximately 50 demonstrations per task in the original benchmark. Spatial, Object, and Goal vary spatial relations, object identities, and task goals, respectively. Long requires sequential manipulation over longer horizons. We train jointly on all 40 tasks for ten epochs with a global batch size of 128. We evaluate each task from 50 initial states (2,000 episodes per policy) and replan after ten actions.

\paragraph{RoboTwin.}
We follow the multi-task training protocol of Fast-WAM, Motus, and LingBot-VA~\cite{fastwam,motus,lingbotva} on RoboTwin 2.0~\cite{robotwin2}. Each of the 50 tasks contributes 50 demonstrations from Clean scenes and 500 from Randomized scenes before the validation split. We combine both sources in a single training set and train for five epochs with a global batch size of 1,024. To measure performance under each scene condition, we evaluate the same checkpoint in 100 Clean and 100 Randomized trials per task, executing 24 actions before replanning.

\paragraph{RoboCasa.}
We evaluate 24 kitchen manipulation tasks, including object transfer, door and drawer manipulation, and appliance control~\cite{nasiriany2024robocasa,kim2026cosmospolicy}. We combine 1,199 human demonstrations from Cosmos Policy with 1,200 MimicGen trajectories~\cite{mandlekar2023mimicgen} drawn from the GR00T subset released by the HAMLET authors~\cite{grootn1,koo2025hamlet}. We adopt the batch size of 128 and peak learning rate of $10^{-4}$ used for the Fast-WAM baseline in DreamFree~\cite{jo2026dreamfree}. We train for ten epochs and execute 16 actions before replanning.

Following the scene allocation in DreamFree~\cite{jo2026dreamfree}, we run ten trials per task in each of five kitchens, totaling 1,200 per policy. All kitchens contain held-out object instances. Three use familiar styles and two use styles absent from the training split. We can therefore vary the number of demonstrations of the same tasks while preserving the test objects and kitchen configurations (Sec.~\ref{sec:data-budget}).

\paragraph{LIBERO-Plus and LIBERO-Pro.}
We evaluate the standard LIBERO checkpoints without further training. LIBERO-Plus~\cite{liberoplus} varies backgrounds, initial robot states, camera viewpoints, instructions, sensor noise, object layouts, and lighting. Each of its 10,030 variants contributes one trial to the overall success rate. LIBERO-Pro~\cite{liberopro} alters object appearance, swaps object positions, rephrases instructions, modifies task goals, or alters the environment. We evaluate each task from 50 initial states per category, yielding 10,000 episodes. Appendix~\ref{supp:benchmark-eval} details the evaluation procedure.

We also evaluate the released Fast-WAM~\cite{fastwam} and $\pi_{0.5}$~\cite{pi05} checkpoints on Plus and Pro as external references.

\begin{table}[!t]
\centering
\small
\setlength{\tabcolsep}{3pt}
\caption{LIBERO success rates by task suite (\%). Each suite contains 10 tasks with 50 initial states per task. Best and second-best values in each column are bold and underlined; ties share the same formatting.}
\label{tab:libero-main}
\begin{tabular}{@{}lrrrrr@{}}
\toprule
Model & Spatial & Object & Goal & Long & Overall \\
\midrule
W-WAM & \underline{97.40} & \textbf{99.40} & \underline{96.60} & \textbf{95.80} & \textbf{97.30} \\
Q-VLA & \textbf{97.60} & \underline{99.00} & \textbf{97.20} & \underline{91.20} & \underline{96.25} \\
Q-VLA (F30) & 93.60 & 97.20 & 95.20 & 81.00 & 91.75 \\
Q-VLA (L30) & 95.20 & 98.40 & 96.20 & 90.00 & 94.95 \\
\bottomrule
\end{tabular}
\end{table}
\begin{table}[!t]
\centering
\small
\setlength{\tabcolsep}{3pt}
\caption{RoboTwin success rates (\%). Each configuration is evaluated on 50 tasks with 100 episodes per task under each of Clean and Random. Average is the equally weighted mean of the two conditions. Best and second-best values in each column are bold and underlined; ties share the same formatting.}
\label{tab:robotwin-main}
\begin{tabular}{@{}lrrr@{}}
\toprule
Model & Clean & Random & Average \\
\midrule
W-WAM & \textbf{92.04} & \textbf{91.78} & \textbf{91.91} \\
Q-VLA & 89.16 & 88.96 & 89.06 \\
Q-VLA (F30) & 89.76 & 89.48 & 89.62 \\
Q-VLA (L30) & \underline{89.78} & \underline{89.78} & \underline{89.78} \\
\bottomrule
\end{tabular}
\end{table}
\begin{table}[!t]
\centering
\small
\setlength{\tabcolsep}{3pt}
\caption{RoboCasa success rates (\%). All trials use held-out objects. Seen and unseen refer to kitchen styles included in or held out of the benchmark training split. The overall rate pools 720 and 480 trials, respectively. Bold and underlining mark the top two scores per column.}
\label{tab:robocasa-main}
\begin{tabular*}{\linewidth}{@{\extracolsep{\fill}}lccr@{}}
\toprule
\multirow{2.3}{*}{Model} & \multicolumn{2}{c}{Unseen objects} & \multirow{2.3}{*}{Overall} \\
\cmidrule(lr){2-3}
& Seen styles & Unseen styles & \\
\midrule
W-WAM & \underline{59.86} & \textbf{60.83} & \textbf{60.25} \\
Q-VLA & 55.69 & \underline{59.58} & 57.25 \\
Q-VLA (F30) & 56.67 & 52.71 & 55.08 \\
Q-VLA (L30) & \textbf{60.83} & 53.33 & \underline{57.83} \\
\bottomrule
\end{tabular*}
\end{table}

\begin{table*}[!t]
\centering
\small
\setlength{\tabcolsep}{3pt}
\caption{LIBERO-Plus success rates by perturbation category (\%). All configurations directly evaluate LIBERO-trained checkpoints. Gray rows are external references excluded from the ranking. Best and second-best values among the other models are bold and underlined; ties share the same formatting.}
\label{tab:plus-main}
\begin{tabular*}{\textwidth}{@{\extracolsep{\fill}}lrrrrrrrr@{}}
\toprule
Model & Background & Robot state & Camera & Language & Sensor noise & Object layout & Lighting & Overall \\
\midrule
W-WAM & 39.41 & \underline{62.45} & \textbf{59.29} & \textbf{88.87} & \underline{71.02} & \textbf{77.84} & \textbf{95.97} & \textbf{71.05} \\
Q-VLA & \textbf{79.37} & \textbf{65.16} & 48.03 & \underline{44.70} & 68.89 & 73.18 & \underline{82.57} & \underline{64.62} \\
Q-VLA (F30) & \underline{70.45} & 58.06 & 40.65 & 31.16 & 70.33 & 67.74 & 81.00 & 58.53 \\
Q-VLA (L30) & 68.77 & 55.35 & \underline{53.60} & 39.75 & \textbf{72.08} & \underline{74.69} & 80.39 & 62.58 \\
\midrule
\textcolor{gray}{$\pi_{0.5}$} & \textcolor{gray}{95.63} & \textcolor{gray}{77.16} & \textcolor{gray}{70.61} & \textcolor{gray}{86.27} & \textcolor{gray}{87.07} & \textcolor{gray}{86.49} & \textcolor{gray}{96.32} & \textcolor{gray}{84.68} \\
\textcolor{gray}{Fast-WAM} & \textcolor{gray}{58.64} & \textcolor{gray}{66.39} & \textcolor{gray}{40.03} & \textcolor{gray}{66.88} & \textcolor{gray}{64.08} & \textcolor{gray}{76.20} & \textcolor{gray}{90.72} & \textcolor{gray}{65.32} \\
\bottomrule
\end{tabular*}
\end{table*}
\begin{table*}[!t]
\centering
\small
\setlength{\tabcolsep}{3pt}
\caption{LIBERO-Pro success rates by perturbation category (\%). All configurations directly evaluate LIBERO-trained checkpoints. Gray rows are external references excluded from the ranking. Best and second-best values among the other models are bold and underlined; ties share the same formatting.}
\label{tab:pro-main}
\begin{tabular*}{\textwidth}{@{\extracolsep{\fill}}lrrrrrr@{}}
\toprule
Model & Object & Swap & Language & Task & Environment & Overall \\
\midrule
W-WAM & \textbf{79.00} & \textbf{3.50} & \textbf{92.85} & 19.60 & \textbf{22.80} & \textbf{43.55} \\
Q-VLA & 69.60 & \underline{0.75} & 63.70 & \textbf{19.90} & \underline{18.40} & 34.47 \\
Q-VLA (F30) & 66.95 & 0.30 & 60.30 & 19.10 & 11.55 & 31.64 \\
Q-VLA (L30) & \underline{71.60} & 0.55 & \underline{66.45} & \underline{19.75} & 18.00 & \underline{35.27} \\
\midrule
\textcolor{gray}{$\pi_{0.5}$} & \textcolor{gray}{88.80} & \textcolor{gray}{31.20} & \textcolor{gray}{95.75} & \textcolor{gray}{27.40} & \textcolor{gray}{49.45} & \textcolor{gray}{58.52} \\
\textcolor{gray}{Fast-WAM} & \textcolor{gray}{73.50} & \textcolor{gray}{0.25} & \textcolor{gray}{82.55} & \textcolor{gray}{15.10} & \textcolor{gray}{21.60} & \textcolor{gray}{38.60} \\
\bottomrule
\end{tabular*}
\end{table*}

\begin{figure*}[t]
\centering
\includegraphics[width=\textwidth]{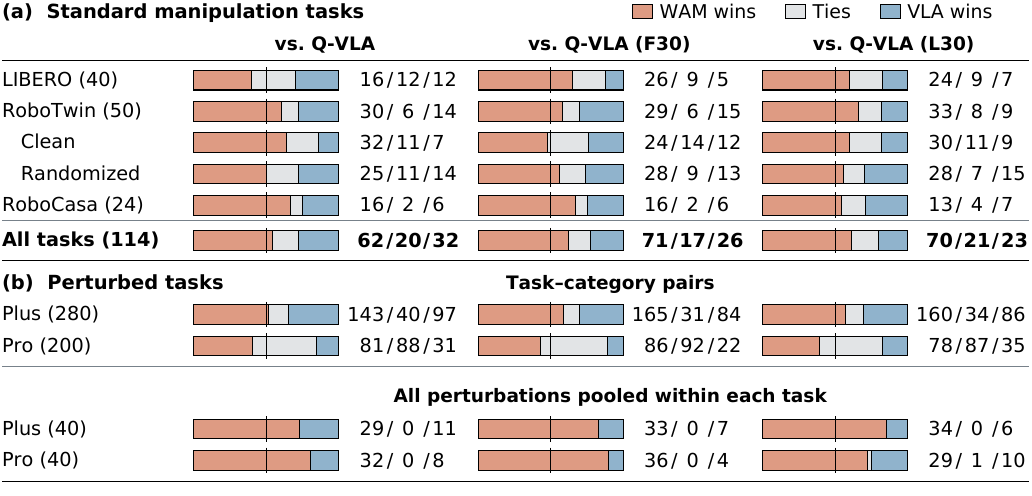}
\caption{Simulation results for W-WAM versus Q-VLA and its variants. Numbers give wins, ties, and losses in that order. Vertical ticks mark 50\%. (a) Each RoboTwin task counts once in the total, using the mean of its Clean and Randomized success rates. (b) We first compare individual task--category pairs, then pool all perturbed trials within each base task. Parentheses give the number of comparisons.}
\label{fig:task-outcomes}
\end{figure*}

\subsection{Standard task performance}
W-WAM achieves higher overall success than Q-VLA and both variants on each standard benchmark (Tables~\ref{tab:libero-main}, \ref{tab:robotwin-main}, and~\ref{tab:robocasa-main}). The gains vary by task suite on LIBERO, remain consistent across scene conditions on RoboTwin, and vary by kitchen style on RoboCasa.

On LIBERO, most of the 1.05-point advantage over Q-VLA comes from long-horizon manipulation. W-WAM succeeds in 95.80\% of Long episodes compared with 91.20\% for Q-VLA. In each of the other three suites, the gap is at most 0.60 percentage points. On RoboTwin, W-WAM reaches 91.91\% versus 89.06\% for Q-VLA. Its advantage over L30, the strongest variant in both scene conditions, is 2.13 points.

On RoboCasa, W-WAM achieves 60.25\% overall compared with 57.25\% for Q-VLA. The margin is larger on familiar kitchen styles (59.86\% vs.\ 55.69\%) than on held-out styles (60.83\% vs.\ 59.58\%). L30 leads on familiar styles at 60.83\% but falls to 53.33\% on held-out styles. Layout and style vary together in these kitchens (Appendix~\ref{supp:rc-eval}).

\paragraph{Effect of the connection window.}
Among the VLAs, Q-VLA ranks first on LIBERO, whereas L30 ranks first on RoboTwin and RoboCasa. F30 trails both other windows on LIBERO and RoboCasa but comes within 0.16 points of L30 on RoboTwin. Even within RoboCasa, the relative performance of Q-VLA and L30 depends on the kitchen split. L30 leads Q-VLA by 5.14 points on familiar styles, and Q-VLA leads L30 by 6.25 points on held-out styles. No window ranks last across all three benchmarks.

\paragraph{Task-level performance.}
W-WAM wins on 62 of 114 standard tasks against Q-VLA, 71 against F30, and 70 against L30 (Fig.~\ref{fig:task-outcomes}a). For each RoboTwin task, we pool 100 Clean and 100 Randomized trials and count the task once. On LIBERO, W-WAM wins 16 tasks against Q-VLA, ties 12, and loses 12. The larger gains on Long thus raise the benchmark mean even though fewer than half of the LIBERO tasks favor W-WAM over Q-VLA. W-WAM wins a majority against each VLA on RoboTwin and RoboCasa. Appendix~\ref{supp:fullresults} reports all task scores.

\subsection{Robustness under distribution shifts}
\label{sec:pro-results}
\label{sec:plus-results}
W-WAM retains its aggregate advantage over Q-VLA and both variants on both perturbation benchmarks (Tables~\ref{tab:plus-main} and~\ref{tab:pro-main}). With no further training, W-WAM achieves 71.05\% on LIBERO-Plus and 43.55\% on LIBERO-Pro. The margin over Q-VLA increases from 1.05 percentage points on standard LIBERO to 6.43 on Plus and 9.08 on Pro.

\begin{figure*}[t]
\centering
\includegraphics[width=\textwidth]{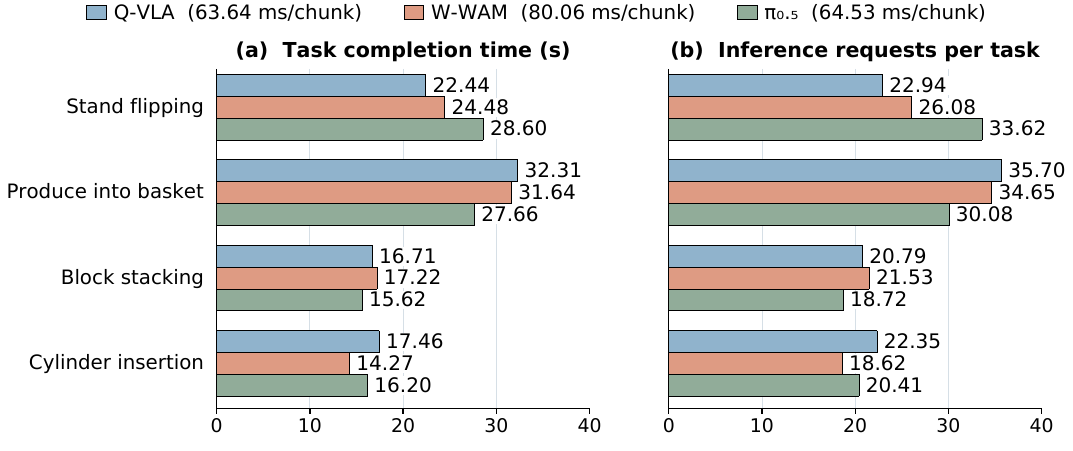}
\caption{Efficiency on four standard real-robot tasks. For each policy and task, we average (a) completion time and (b) inference requests over that policy's own successful trials. The legend gives mean inference time per action chunk. Timing starts at task acceptance and ends at the operator's confirmation of success. It includes inference and action execution but excludes scene and initial-pose resets.}
\label{fig:realrobot-task-completion}
\end{figure*}

\paragraph{Task performance under perturbations.}
We pool perturbed trials by task. Depending on the VLA comparator, W-WAM wins on 29 to 34 of the 40 Plus tasks and 29 to 36 of the 40 Pro tasks (Fig.~\ref{fig:task-outcomes}b). Against Q-VLA, W-WAM wins 29 on Plus and 32 on Pro.

Across the three comparisons, the fraction of task--category pairs favoring W-WAM ranges from 51.1\% to 58.9\% on Plus and from 39.0\% to 43.0\% on Pro. Against Q-VLA, W-WAM achieves higher success on 143 of 280 pairs on Plus and 81 of 200 on Pro. Of the 88 ties on Pro, 71 correspond to pairs on which neither policy succeeds in any trial. Pooling preserves differences on the other perturbations of the same task.

\paragraph{Category-specific sensitivity.}
On Plus, W-WAM succeeds in 1,366 of 1,537 language trials and Q-VLA in 687, a lead of 679 for W-WAM. Across the 8,493 trials in the other six categories combined, Q-VLA succeeds 34 more times than W-WAM (5,794 vs.\ 5,760). W-WAM therefore completes 645 more trials overall (7,126 vs.\ 6,481).

W-WAM outperforms every Q-VLA window under language changes (88.87\% vs.\ 31.16--44.70\%) but trails all three under background changes (39.41\% vs.\ 68.77--79.37\%). Background changes alone account for 430 additional successes for Q-VLA (854 vs.\ 424). The released Fast-WAM checkpoint follows the same pattern. The external $\pi_{0.5}$ checkpoint achieves 86.27\% and 95.63\%, respectively.

On Pro, language variations account for 583 of W-WAM's 908 additional successes over Q-VLA. Sections~\ref{sec:data-budget} and~\ref{sec:expert-design} examine how data and expert design affect these gaps. Section~\ref{sec:profiles} tests whether the language and background rankings persist across model variants.

\subsection{Real-world experiments}
\label{sec:realrobot}
\begin{figure*}[t]
\centering\small\sffamily
\newcommand{\scene}[1]{\includegraphics[width=.203\textwidth]{figures/franka/#1.jpg}}
\newcommand{\sceneRow}[2]{\raisebox{.069\textwidth}{\shortstack[l]{#1}}\hspace{3pt} &
  \scene{stand-#2} & \scene{produce-#2} & \scene{stack-#2} & \scene{insert-#2}}
\setlength{\tabcolsep}{1.5pt}
\begin{tabular}{@{}lcccc@{}}
 & Stand flipping & Produce into basket & Block stacking & Cylinder insertion \\
 \raisebox{.069\textwidth}{Standard} &
 \includegraphics[width=.203\textwidth]{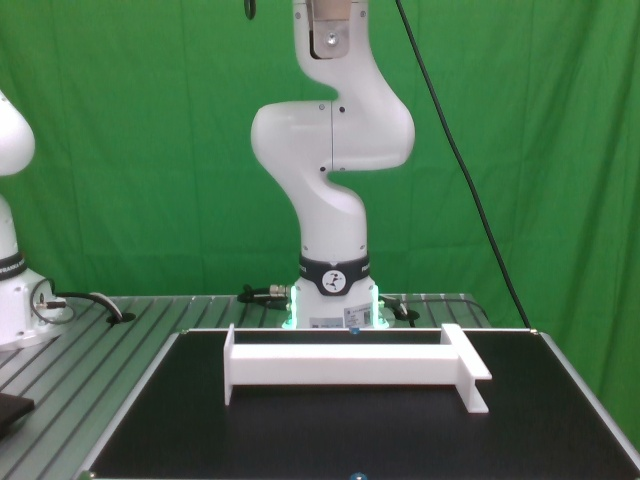} &
 \includegraphics[width=.203\textwidth]{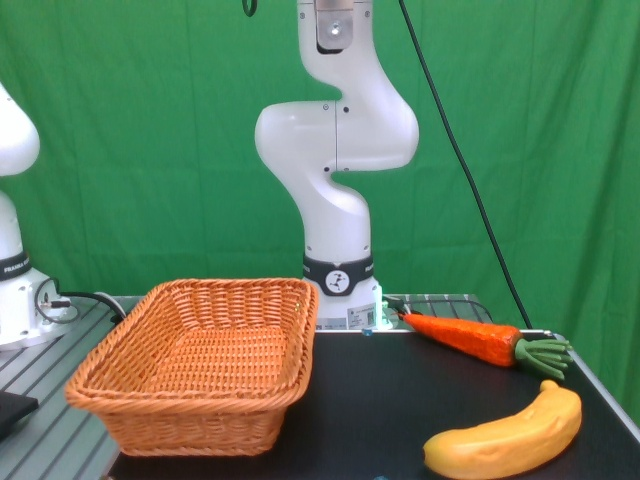} &
 \includegraphics[width=.203\textwidth]{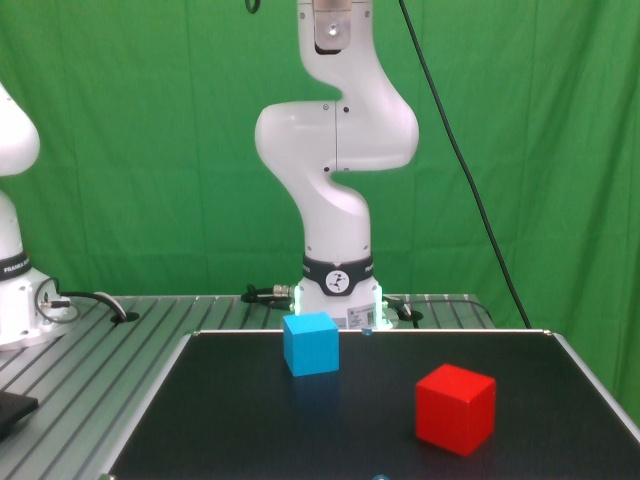} &
 \includegraphics[width=.203\textwidth]{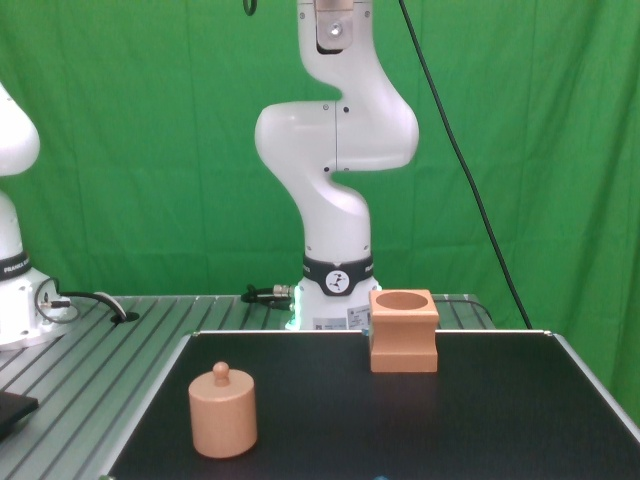} \\
\sceneRow{Irrelevant}{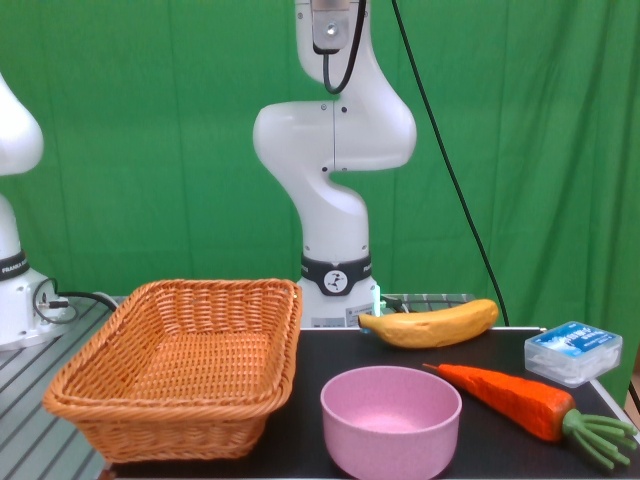} \\
\sceneRow{Visually similar}{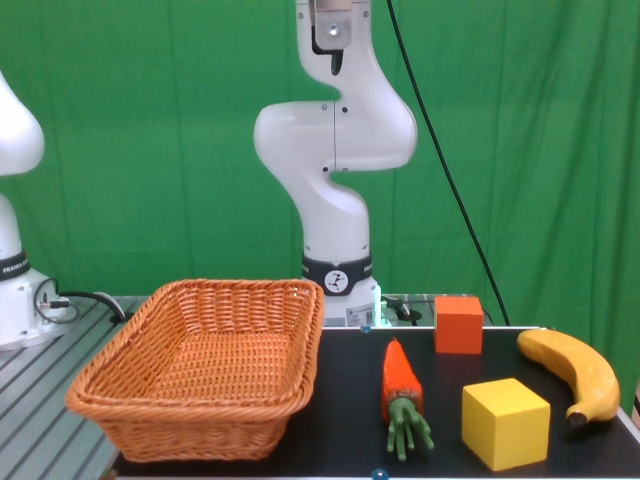} \\
\sceneRow{Task-related}{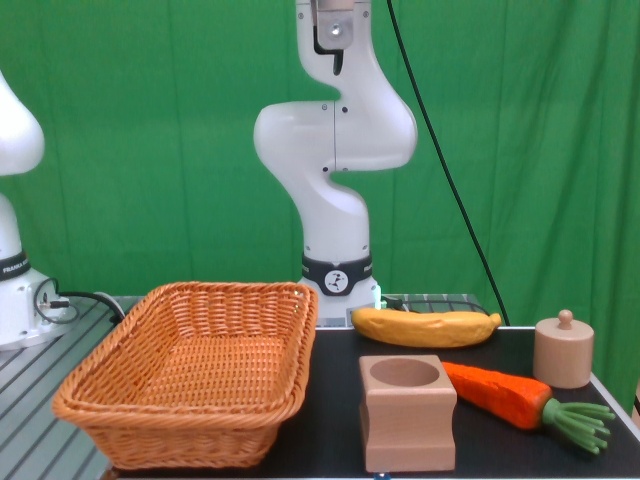}
\end{tabular}
\caption{Initial scenes for the four Franka tasks. The top row shows the standard setup. The remaining rows show challenging layouts from unsuccessful Q-VLA and W-WAM trials. In the third row, two red packages and a tomato share the target block's color. Figure~\ref{supp:fig-four-task} shows the outcome of this stacking trial.}
\label{fig:realrobot-scenes}
\end{figure*}

\paragraph{Tasks and experimental setup.}
We evaluate stand flipping, produce into basket, block stacking, and cylinder insertion on a Franka Research 3 arm (Fig.~\ref{fig:realrobot-scenes}, top row). We compare W-WAM with Q-VLA on these single-arm tasks. Among the VLAs in single-arm simulation, Q-VLA ranked first on LIBERO and LIBERO-Plus and second on LIBERO-Pro (Tables~\ref{tab:libero-main}, \ref{tab:plus-main}, and~\ref{tab:pro-main}). We include $\pi_{0.5}$~\cite{pi05} as an external reference with its native pretraining and input adapters. Each policy predicts 32 actions in ten denoising steps (Appendix~\ref{supp:timing}).

\paragraph{Standard task performance.}
With 25 trials per task and policy, W-WAM completes 78 of 100 trials, Q-VLA completes 72, and $\pi_{0.5}$ completes 93 (Table~\ref{tab:realrobot-standard}). W-WAM leads on stand flipping and produce placement, whereas Q-VLA leads on stacking and insertion.
\begin{table}[!b]
\centering\small
\caption{Standard task completions/trials (\%). Bold marks the higher rate in each row between W-WAM and Q-VLA. Gray denotes the external reference $\pi_{0.5}$.}
\label{tab:realrobot-standard}
\setlength{\tabcolsep}{2pt}
\begin{tabular*}{\linewidth}{@{\extracolsep{\fill}}lrr>{\color{gray}}r@{}}
\toprule
Task & W-WAM & Q-VLA & $\pi_{0.5}$ \\
\midrule
Stand flipping & \textbf{25/25 (100)} & 16/25 (64) & 21/25 (84) \\
Produce into basket & \textbf{23/25 (92)} & 20/25 (80) & 25/25 (100) \\
Block stacking & 17/25 (68) & \textbf{19/25 (76)} & 25/25 (100) \\
Cylinder insertion & 13/25 (52) & \textbf{17/25 (68)} & 22/25 (88) \\
\midrule
Overall & \textbf{78/100 (78)} & 72/100 (72) & 93/100 (93) \\
\bottomrule
\end{tabular*}
\end{table}

\paragraph{Inference and task-completion time.}
We time synchronous execution on an RTX 5090 after JAX compilation and warm-up. The robot waits for each prediction and executes the first 16 actions at 30\,Hz before the next request. On successful standard trials, mean per-chunk inference times are 63.64\,ms for Q-VLA, 80.06\,ms for W-WAM, and 64.53\,ms for $\pi_{0.5}$. Completion time includes both inference and execution. Despite its lower per-chunk latency, Q-VLA finishes sooner on only two tasks (flipping and stacking). W-WAM requires fewer requests and finishes sooner on the other two (Fig.~\ref{fig:realrobot-task-completion}).

\paragraph{Robustness to distractors.}
We introduce two or three distractors while keeping the instruction and goal fixed (Fig.~\ref{fig:realrobot-scenes}). \emph{Irrelevant} objects differ in appearance from the targets. \emph{Visually similar} objects share their color or shape. \emph{Task-related} objects serve as targets or receptacles in other training tasks. Each policy encounters ten layouts per task and condition, for 360 trials in total.

\paragraph{Target pickup and task completion.}
A distractor can interfere with the initial pickup or with subsequent manipulation. We therefore record two outcomes for each trial. Pickup requires lifting the instructed object. For produce placement, lifting either item suffices for pickup, whereas completion requires both items in the basket. We compute both rates over all trials, counting completed trials toward both outcomes. Appendix~\ref{supp:criteria} specifies the scoring criteria and reports counts by task (Table~\ref{supp:tab-four-task}).

\begin{table}[!htbp]
\centering\small
\caption{Pickup and full completion rates (\%) by distractor type. Each row pools 40 trials per policy across four tasks. Bold marks the higher rate between Q-VLA and W-WAM at each stage.}
\label{tab:realrobot-disturbance}
\setlength{\tabcolsep}{2pt}
\begin{tabular*}{\linewidth}{@{\extracolsep{\fill}}lrrrr>{\color{gray}}r>{\color{gray}}r@{}}
\toprule
 & \multicolumn{2}{c}{W-WAM} & \multicolumn{2}{c}{Q-VLA} & \multicolumn{2}{c}{\textcolor{gray}{$\pi_{0.5}$}} \\
\cmidrule(lr){2-3}\cmidrule(lr){4-5}\cmidrule(l){6-7}
Distractors & Pick & Full & Pick & Full & Pick & Full \\
\midrule
Irrelevant & \textbf{85.0} & \textbf{57.5} & 65.0 & 32.5 & 97.5 & 87.5 \\
Visually similar & \textbf{75.0} & \textbf{37.5} & 60.0 & 30.0 & 67.5 & 52.5 \\
Task-related & \textbf{60.0} & \textbf{25.0} & 45.0 & 17.5 & 77.5 & 65.0 \\
\midrule
Overall & \textbf{73.3} & \textbf{40.0} & 56.7 & 26.7 & 80.8 & 68.3 \\
\bottomrule
\end{tabular*}
\end{table}

W-WAM completes 48 of 120 trials with distractors, compared with 32 for Q-VLA. It also achieves higher pickup and completion rates in each condition (Table~\ref{tab:realrobot-disturbance}). The size of the difference depends on which objects compete with the target and on the stage of manipulation.

\paragraph{Irrelevant distractors.}
Adding unrelated objects produces the largest completion gap. W-WAM records eight more pickups (34 vs.\ 26) and ten more completions (23 vs.\ 13) than Q-VLA. In one produce trial, Q-VLA lifts a bowl and leaves both target items on the table (Fig.~\ref{supp:fig-irrelevant}a).

\paragraph{Visually similar distractors.}
W-WAM lifts the target in 30 of 40 trials with visually similar distractors, compared with 24 for Q-VLA. The difference narrows to three trials at completion (15 vs.\ 12). Both policies sometimes select a distractor that shares a target color. In the produce trials in Fig.~\ref{supp:fig-selection}a, Q-VLA lifts an orange block and W-WAM a yellow block, leaving the carrot and banana on the table.

\paragraph{Task-related distractors.}
Both policies reach their lowest pickup and completion rates when objects from another trained task are present. In stand flipping, for example, Q-VLA approaches the cylinder and W-WAM approaches a block (Fig.~\ref{supp:fig-related}b). The difficulty persists after pickup. W-WAM completes 10 of 24 such trials and Q-VLA 7 of 18, compared with 26 of 31 for $\pi_{0.5}$ (Table~\ref{supp:tab-four-task}).

\setcounter{dbltopnumber}{2}
\renewcommand{\dbltopfraction}{.81}
\section{Sources and scope of the WAM advantage}
\label{sec:scaling}
We first examine how training data and duration affect the gap between W-WAM and Q-VLA. We then ask how the ranking changes when we add video supervision to action training and when the action expert also attends to future video tokens. Finally, we vary the expert's initialization and access to language and robot state, and identify perturbation effects shared across variants.

\begin{figure*}[t]
\centering
\includegraphics[width=\textwidth]{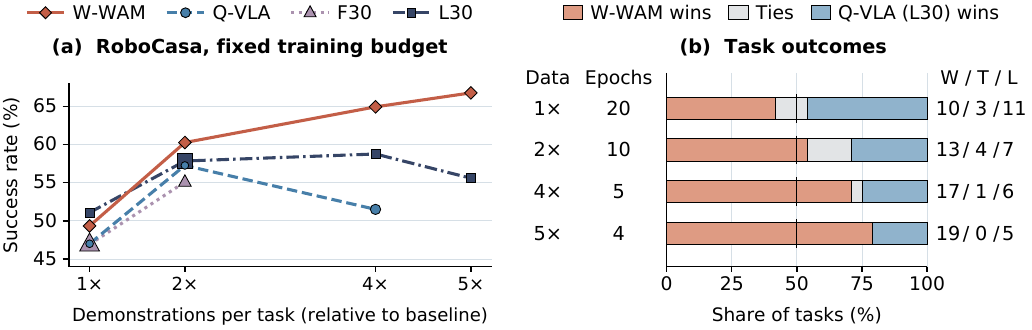}
\caption{RoboCasa under a fixed training budget. (a) The horizontal axis gives demonstrations per task relative to the baseline. The vertical axis gives success across 24 tasks. (b) Rows pair each data scale with its epoch count. Bar segments show the fractions of tasks won, tied, or lost by W-WAM against Q-VLA (L30). The product of scale and epochs is always 20.}
\label{fig:data-scaling}
\end{figure*}

\begin{table*}[t]\captionsetup{skip=4pt}
\centering\small
\caption{RoboCasa success (\%) under a fixed training budget. Q-VLA connects the action expert to Qwen3-VL layers 4--33. Two variants change only the connected layers to 1--30 (F30) or 7--36 (L30). Bold and underlining mark the top two scores per column at each scale. See Table~\ref{supp:rc-scale} for task scores.}
\label{tab:sweeps}
\renewcommand{\arraystretch}{1.00}
\begin{tabular*}{\textwidth}{@{\extracolsep{\fill}}lclrrr@{}}
\toprule
Data & Epochs & Model & Seen styles & Unseen styles & Overall \\
\midrule
$1\times$ & 20 & W-WAM & \underline{51.11} & 46.67 & \underline{49.33} \\
 &  & Q-VLA & 46.25 & \underline{48.13} & 47.00 \\
 &  & F30 & 49.17 & 43.54 & 46.92 \\
 &  & L30 & \textbf{52.50} & \textbf{48.96} & \textbf{51.08} \\
\midrule
$2\times$ & 10 & W-WAM & \underline{59.86} & \textbf{60.83} & \textbf{60.25} \\
 &  & Q-VLA & 55.69 & \underline{59.58} & 57.25 \\
 &  & F30 & 56.67 & 52.71 & 55.08 \\
 &  & L30 & \textbf{60.83} & 53.33 & \underline{57.83} \\
\midrule
$4\times$ & 5 & W-WAM & \textbf{65.14} & \textbf{64.58} & \textbf{64.92} \\
 &  & Q-VLA & 50.56 & 52.92 & 51.50 \\
 &  & L30 & \underline{58.33} & \underline{59.38} & \underline{58.75} \\
\midrule
$5\times$ & 4 & W-WAM & \textbf{66.94} & \textbf{66.46} & \textbf{66.75} \\
 &  & L30  & \underline{52.92}  & \underline{59.58}  & \underline{55.58}  \\
\bottomrule
\end{tabular*}
\end{table*}

\subsection{The WAM--VLA performance gap\texorpdfstring{\newline}{ }under data scaling}
\label{sec:data-budget}
The comparison in Sec.~\ref{sec:experiments} uses a single training set per benchmark. We now ask whether the advantage of W-WAM grows as both policies receive more demonstrations. Increasing the dataset size at a fixed epoch count also increases the number of optimizer updates. We therefore vary the data scale under a fixed training budget on RoboCasa and a fixed epoch schedule on LIBERO-Plus. On LIBERO-Plus, we further compare adding demonstrations with repeating the same data for more epochs.

\paragraph{Experimental design.}
Let $H_0$ and $H$ denote the baseline and expanded demonstration counts per task used to set the schedules, respectively. For $E$ epochs, the data scale $s$ and training budget $B_{\mathrm{traj}}$ in trajectory presentations per task are
\begin{equation}
s=H/H_0,\qquad B_{\mathrm{traj}}=HE.
\end{equation}
\newpage
Under a \emph{fixed training budget}, doubling the data halves the number of epochs. Under a \emph{fixed epoch schedule}, doubling the data doubles the budget. Our schedules are
\begin{equation}
 E(s)=
 \begin{cases}
 20/s & \text{on RoboCasa},\\
 10 & \text{on LIBERO-Plus}.
 \end{cases}
\end{equation}
On RoboCasa, we define the human demonstrations alone as $1\times$. Adding 50 generated trajectories per task gives the $2\times$ training set used in Sec.~\ref{sec:experiments}. On LIBERO-Plus, $1\times$ denotes the original LIBERO training set. Trajectory lengths vary, so equal budgets can yield different update counts (Appendix~\ref{supp:scaling}).

\paragraph{Reference policies.}
On RoboCasa, F30 ranked last among the VLAs at $1\times$ and $2\times$. We retained Q-VLA and L30 at $4\times$, where L30 led on both kitchen splits, and continued with L30 at $5\times$. We therefore use L30 for task comparisons across all four scales. On LIBERO-Plus, we use Q-VLA as the reference at all scales because it achieved the highest success rate among the VLAs at both $1\times$ and $1.5\times$ (Tables~\ref{tab:plus-main} and~\ref{tab:expanded-plus}).

\subsubsection{Data scaling under a fixed training budget}
Following DreamFree, we start with about 50 human demonstrations per task from Cosmos Policy~\cite{jo2026dreamfree,kim2026cosmospolicy} across the 24 RoboCasa tasks. We add trajectories from HAMLET's GR00T subset~\cite{grootn1,koo2025hamlet}, generated by MimicGen from segments of human demonstrations adapted to new scenes~\cite{mandlekar2023mimicgen,nasiriany2024robocasa}. We shuffle and split the combined data by task (Appendix~\ref{supp:rc-data}). We test on held-out objects in the same three seen and two unseen kitchens (Appendix~\ref{supp:rc-eval}).

\paragraph{Effect of data scale.} W-WAM trails L30 at $1\times$ (49.33\% vs.\ 51.08\%) and leads at $2\times$ (60.25\% vs.\ 57.83\%). At $4\times$, W-WAM rises to 64.92\% and L30 to 58.75\%, while Q-VLA falls from 57.25\% to 51.50\%. At $5\times$, the gap over L30 reaches 11.17 points (66.75\% vs.\ 55.58\%). W-WAM wins 10, 13, 17, and 19 of 24 tasks against L30 across the four scales (Fig.~\ref{fig:data-scaling}).

\paragraph{Performance across kitchen styles.}
W-WAM improves at every scale on both splits (Table~\ref{tab:sweeps}). From $4\times$ to $5\times$, success rises from 65.14\% to 66.94\% on seen styles and from 64.58\% to 66.46\% on unseen styles. For L30, the two trends diverge. At $2\times$, $4\times$, and $5\times$, the fixed budget allows ten, five, and four epochs, respectively. Success on seen styles falls from 60.83\% to 58.33\% and then 52.92\%, while success on unseen styles rises from 53.33\% to 59.58\%. Broader scene coverage may help L30 generalize to unseen styles, yet fewer passes over each trajectory may limit how well it learns to act in familiar scenes.

\setlength{\dbltextfloatsep}{11pt}\newpage
\subsubsection{Data scaling under a fixed epoch schedule}\label{sec:fixed-epochs}
We add equal numbers of demonstrations per task from three LIBERO-Plus training sources~\cite{liberoplus}.

We count background, camera viewpoint, and sensor noise as directly covered. In the environment samples, we observed texture changes but found no added distractors. We therefore assess object layout as transfer (Appendix~\ref{supp:coverage}). Each scale uses ten epochs and the same 10,030 test variants.

\smallskip
Most of the improvement occurs at the first expansion ($1.25\times$). W-WAM rises from 71.05\% to 86.23\% and Q-VLA from 64.62\% to 74.69\%. W-WAM wins 36 of 40 tasks, up from 29. At both larger scales it wins 38 tasks (Fig.~\ref{fig:plus-scaling}). Its lead reaches 12.53 percentage points at $2\times$.

\newpage\paragraph{Transfer across perturbation categories.}
From $1\times$ to $2\times$, W-WAM gains 1,599 successes across background, camera, and sensor noise variations and 80 across the remaining four categories. Q-VLA gains 1,170 in the first group but loses 103 in the second (Table~\ref{supp:lib-categories}).

The declines differ by policy. W-WAM's language success falls from 88.87\% to 81.00\% at $1.25\times$ and partially recovers to 85.69\% at $2\times$. Q-VLA declines at every scale under robot state changes, from 65.16\% to 54.58\%.

\paragraph{Changes in the relative ranking.}
On background changes, Q-VLA initially leads by 39.96 points. At $1.25\times$, W-WAM reaches 93.68\% and surpasses Q-VLA (88.75\%). On robot state, W-WAM improves as Q-VLA declines. W-WAM leads Q-VLA in all seven categories at every expanded scale (Table~\ref{tab:transfer}).

\onecolumn\begingroup
\parindent=0pt
\begin{minipage}{\linewidth}\captionsetup{hypcap=true,type=figure}
\centering
\includegraphics[width=\textwidth]{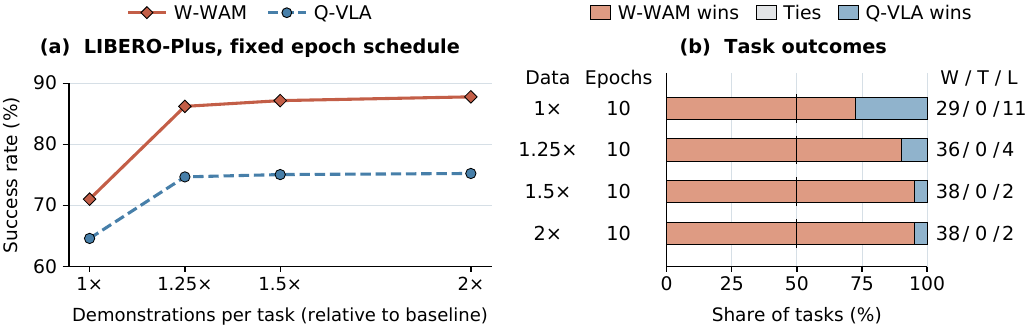}
\caption{LIBERO-Plus under a fixed epoch schedule. (a) Success on 10,030 trials after ten epochs at each scale. (b) Task wins, ties, and losses for W-WAM against Q-VLA after pooling variants within each task. Data shows the training set scale (Tables~\ref{supp:lib-budget} and~\ref{supp:plus-sweep-tasks}).}
\label{fig:plus-scaling}
\end{minipage}\par\vspace{17pt}
\begin{minipage}{\linewidth}\captionsetup{hypcap=false}
\centering\small
\captionof{table}{LIBERO-Plus success (\%) under a fixed epoch schedule. Parentheses give the target percentage increase in demonstrations per task (exact counts in Table~\ref{supp:lib-budget}). Bold marks the higher score at each scale.}
\label{tab:transfer}
\setlength{\tabcolsep}{1.1pt}
\renewcommand{\arraystretch}{1.55}
\begin{tabular*}{\textwidth}{@{\extracolsep{\fill}}llrrrrrrrr@{}}
\toprule
Data & Policy & Background$^{*}$ & Robot state & Camera$^{*}$ & Language & Sensor noise$^{*}$ & Object layout & Lighting & Overall\\
\midrule
\multirow{2}{*}{$1\times$ (baseline)} & W-WAM & 39.41 & 62.45 & \textbf{59.29} & \textbf{88.87} & \textbf{71.02} & \textbf{77.84} & \textbf{95.97} & \textbf{71.05}\\
& Q-VLA & \textbf{79.37} & \textbf{65.16} & 48.03 & 44.70 & 68.89 & 73.18 & 82.57 & 64.62\\
\midrule
\multirow{2}{*}{$1.25\times$ (+25\%)} & W-WAM & \textbf{93.68} & \textbf{66.45} & \textbf{92.31} & \textbf{81.00} & \textbf{95.00} & \textbf{82.69} & \textbf{97.02} & \textbf{86.23}\\
& Q-VLA & 88.75 & 56.84 & 87.12 & 44.70 & 92.50 & 74.82 & 83.45 & 74.69\\
\midrule
\multirow{2}{*}{$1.5\times$ (+50\%)} & W-WAM & \textbf{95.72} & \textbf{65.55} & \textbf{94.12} & \textbf{83.60} & \textbf{96.50} & \textbf{83.21} & \textbf{95.71} & \textbf{87.17}\\
& Q-VLA & 88.01 & 56.52 & 89.81 & 42.75 & 93.19 & 74.10 & 86.87 & 75.07\\
\midrule
\multirow{2}{*}{$2\times$ (+100\%)} & W-WAM & \textbf{98.23} & \textbf{65.03} & \textbf{96.00} & \textbf{85.69} & \textbf{94.69} & \textbf{83.67} & \textbf{95.97} & \textbf{87.79}\\
& Q-VLA & 87.73 & 54.58 & 91.81 & 43.40 & 92.63 & 73.44 & 89.32 & 75.25\\
\bottomrule
\end{tabular*}
\par\smallskip
\raggedright\footnotesize
$^{*}$ Test categories corresponding to the three sampled training sources. Background is the closest match to the observed environment changes.
\end{minipage}
\par\vspace{18pt}
\subsubsection{Additional demonstrations versus additional epochs}
\noindent\begin{minipage}[t]{.48\linewidth}\vspace{0pt}\setlength{\parindent}{1em}\setlength{\parskip}{5pt}
\noindent We extend the fixed-epoch experiment in Sec.~\ref{sec:fixed-epochs} by varying training duration (Table~\ref{tab:lib-updates}). At $1.5\times$, extending training from ten to 14 epochs slightly reduces success for both policies. With $2\times$ data, W-WAM reaches 85.90\% in five epochs, already above its 85.73\% after 14 epochs at $1.5\times$.

We chose 14 epochs at $1.5\times$ to approximate the update count of ten epochs at $2\times$ (Appendix~\ref{supp:match}, Tables~\ref{supp:lib-budget} and~\ref{supp:duration-scores}). At this budget, additional demonstrations outperform extra passes over the smaller set for W-WAM (87.79\% vs.\ 85.73\%) and Q-VLA (75.25\% vs.\ 74.20\%).
\end{minipage}\hfill
\begin{minipage}[t]{.49\linewidth}\vspace{0pt}\captionsetup{hypcap=false}
\centering\small
\captionof{table}{LIBERO-Plus success (\%) by training duration. Each row compares two schedules on the same data. Bold marks the higher score.}
\label{tab:lib-updates}
\setlength{\tabcolsep}{1pt}
\renewcommand{\arraystretch}{1.45}
\begin{tabular*}{\linewidth}{@{\extracolsep{\fill}}llcrr@{}}
\toprule
Data & Policy & Epochs & Earlier & Later\\
\midrule
$1.5\times$ & W-WAM & $10\to14$ & \textbf{87.17} & 85.73\\
$1.5\times$ & Q-VLA & $10\to14$ & \textbf{75.07} & 74.20\\
\midrule
$2\times$ & W-WAM & $5\to10$ & 85.90 & \textbf{87.79}\\
\bottomrule
\end{tabular*}
\end{minipage}

\par\endgroup
\twocolumn[{
\parindent=0pt
\begin{minipage}{\linewidth}\captionsetup{hypcap=true,type=figure}
\centering
\includegraphics[width=\textwidth]{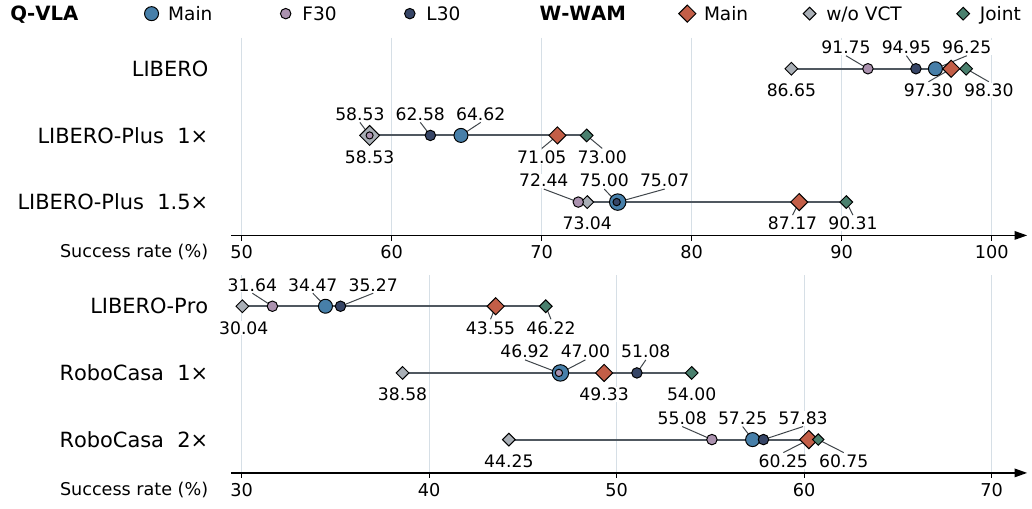}
\caption{Success under matched schedules. Main marks Q-VLA (large circle, layers 4--33) and W-WAM (large diamond, training-time video supervision). F30 and L30 use layers 1--30 and 7--36. w/o VCT removes video co-training. Joint retains it and lets actions attend to future video tokens during training and inference. RoboCasa uses human demonstrations ($1\times$) or adds generated data ($2\times$) at a fixed budget. LIBERO-Plus uses ten epochs on original ($1\times$) or expanded ($1.5\times$) data (Appendix~\ref{supp:scaling}).}
\label{fig:wan-objectives}
\end{minipage}
\vspace{8pt}
}]
\begingroup\setlength{\parskip}{2pt}
\subsection{Video supervision and future conditioning}
\label{sec:ablations}
\label{sec:wam-diagnostics}
We compare three Fast-WAM designs~\cite{fastwam} against Q-VLA to separate the effects of video supervision and attention to future video tokens (Fig.~\ref{fig:wan-objectives}).

\subsubsection{Training-time video supervision}
W-WAM w/o VCT omits the video co-training loss in Eq.~\ref{eq:comparison-objectives} and keeps inference unchanged. It trails Q-VLA in all six settings. Thus, a pretrained video backbone alone does not explain the W-WAM advantage. Restoring video supervision raises success by 10.65--16.00 percentage points and puts W-WAM ahead of Q-VLA in all six settings.

On RoboCasa at $1\times$, video supervision raises success from 38.58\% to 49.33\%, above Q-VLA (47.00\%) but below L30 (51.08\%).

At $2\times$, the gain grows to 16.00 points. W-WAM moves from one win against L30 without video supervision to 13 with it (Fig.~\ref{fig:objective-tasks}). On 12 of 24 tasks, L30 outperforms W-WAM w/o~VCT but trails standard W-WAM. No task shows the reverse ordering (Tables~\ref{supp:rc-scale} and~\ref{supp:rc-video}).

On LIBERO-Plus at $1.5\times$, video supervision raises success from 73.04\% to 87.17\% and increases wins against Q-VLA from 17 to 38 of 40 tasks.

\newpage
\subsubsection{Attention to future video tokens}
W-WAM-Joint retains both losses and lets action tokens attend to future video tokens at training and inference time. At inference, it generates video and actions together.

Joint improves success in all six settings. On RoboCasa at $1\times$, success rises from 49.33\% to 54.00\%. Joint beats L30 on 14 tasks and W-WAM on 17. At $2\times$, Joint leads W-WAM by just 0.50 points (13 wins, four ties, seven losses). Losses on unseen styles (59.38\% vs.\ 60.83\%) partly offset gains on seen styles (61.67\% vs.\ 59.86\%, Table~\ref{supp:rc-video}).

On LIBERO-Plus at $1\times$, Joint gains 1.95 points despite a drop under camera changes (59.29\% to 48.72\%). At $1.5\times$, Joint ranks first in all seven categories (Table~\ref{tab:expanded-plus}). Success rises from 95.72\% to 98.70\% for background, 94.12\% to 95.75\% for camera, and 96.50\% to 97.88\% for sensor noise. Joint reaches 90.31\% overall (W-WAM, 87.17\%) and wins 25 of 40 tasks against W-WAM and 39 against Q-VLA.

As Fast-WAM reports for LIBERO~\cite{fastwam}, generating video alongside actions improves success beyond training-time video supervision alone. The gain varies with the training schedule (Fig.~\ref{fig:wan-objectives}). On RoboCasa, it shrinks from 4.67 to 0.50 points as the data double and training drops from 20 to ten epochs. On LIBERO-Plus, we train for ten epochs at both scales. The gain rises from 1.95 points at $1\times$ to 3.14 at $1.5\times$, where Joint has 24.5\% fewer failures than W-WAM.

\par\endgroup
\twocolumn[{
\parindent=0pt
\begin{minipage}{\linewidth}\captionsetup{hypcap=true,type=figure}
\centering
\includegraphics[width=.95\textwidth]{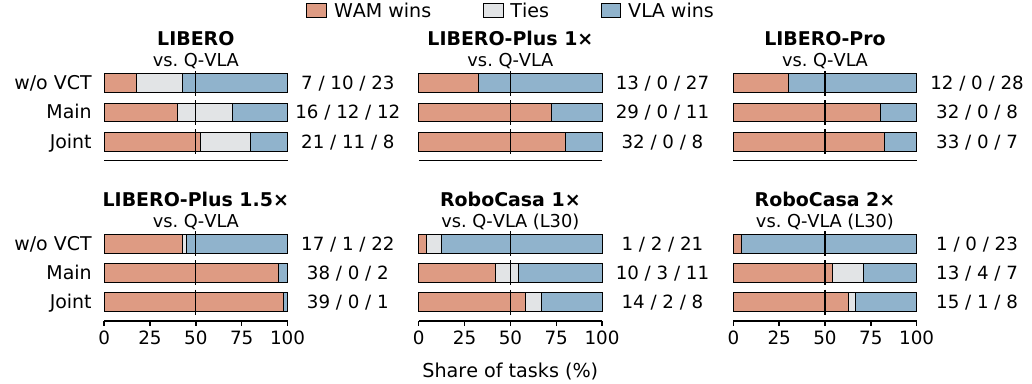}
\caption{Task wins, ties, and losses in all six settings of Fig.~\ref{fig:wan-objectives}. We use the Q-VLA baseline on the LIBERO benchmarks and its L30 variant on RoboCasa, where L30 leads the VLAs at both scales. Main is W-WAM. w/o VCT removes video supervision. Joint retains it and lets actions attend to future video tokens during training and inference. Ticks mark 50\%. See Tables~\ref{supp:tab-expert-results}, \ref{supp:rc-scale}, \ref{supp:rc-video}, and~\ref{supp:plus-expanded-tasks}.}
\label{fig:objective-tasks}
\end{minipage}\par\vspace{6pt}
}]
\subsubsection{Inference latency}
We timed 200 single-sample calls per model on an RTX 5090 after JAX warm-up (Appendix~\ref{supp:offline-inference}). Removing video supervision barely changes latency (83.11 vs.\ 83.25\,ms) but reduces success from 87.17\% to 73.04\% (Table~\ref{tab:latency-tradeoff}). Joint raises success to 90.31\% at 399.91\,ms per chunk, 4.8 times the latency of W-WAM.
\par\medskip\noindent\begin{minipage}{\linewidth}\captionsetup{hypcap=false,skip=5pt}
\centering\small\renewcommand{\arraystretch}{1.20}
\captionof{table}{LIBERO-Plus success at $1.5\times$ and mean latency per 32-action chunk. w/o~VCT omits video supervision. Joint retains it and generates video with actions.}
\label{tab:latency-tradeoff}
\begin{tabular*}{\linewidth}{@{\extracolsep{\fill}}lrr@{}}
\toprule
Policy & Success (\%) & Latency (ms)\\
\midrule
W-WAM & 87.17 & 83.25\\
Q-VLA & 75.07 & \textbf{67.57}\\
W-WAM w/o~VCT & 73.04 & 83.11\\
W-WAM-Joint & \textbf{90.31} & 399.91\\
\bottomrule
\end{tabular*}
\end{minipage}\par\smallskip
\subsection{Action-expert design}
\label{sec:expert-design}
On LIBERO-Plus, W-WAM leads the released Fast-WAM checkpoint on language changes (88.87\% vs.\ 66.88\%) but trails on background changes (39.41\% vs.\ 58.64\%, Table~\ref{tab:plus-main}). We vary initialization and direct cross-attention separately to test how each affects transfer after multi-task training on LIBERO.
\subsubsection{Initialization by weight interpolation}
LingBot-VA reports smoother training with video weights~\cite{lingbotva}. We interpolate Wan weights for the action blocks, keeping random action projections and no direct cross-attention. Success falls on all three benchmarks (Table~\ref{tab:expert-changes}(a)). On Plus, background success rises to 60.87\% but language success falls to 69.49\% (Table~\ref{tab:profiles}).
\par\newpage\noindent\begin{minipage}{\linewidth}
\small\captionsetup{hypcap=false,type=table,labelsep=none,skip=5pt}
\caption{(a). Success (\%) on the original training set. W-WAM uses random initialization. Wan init. uses interpolated weights. The w/~CA variant adds cross-attention. Bold marks column maxima. Table~\ref{supp:tab-expert-results} gives suite scores.}\label{tab:expert-changes}
\setlength{\tabcolsep}{1pt}\renewcommand{\arraystretch}{1.14}
\begin{tabular*}{\linewidth}{@{\extracolsep{\fill}}lrrr@{}}
\toprule
Expert & LIBERO & LIBERO-Plus & LIBERO-Pro \\
\midrule
Random init. & \textbf{97.30} & 71.05 & 43.55 \\
Wan init. & 95.65 & 67.85 & 36.69 \\
w/ CA & 96.95 & \textbf{75.31} & \textbf{44.50} \\
\bottomrule
\end{tabular*}
\end{minipage}\par
\subsubsection{Cross-attention to text and robot state}
Following Fast-WAM~\cite{fastwam}, we use cross-attention in the action expert, with text and robot state as inputs. Success rises on Plus and Pro but dips on LIBERO (Table~\ref{tab:expert-changes}(a)).\par
At $1\times$, the largest gains on Plus are in the three conditions covered by our added data (background, camera pose, and sensor noise). We test whether these gains persist at the smallest expansion ($1.25\times$, Appendix~\ref{supp:scaling}). W-WAM improves more than the cross-attention variant, narrowing its deficit from 4.27 to 0.11 points (Table~\ref{tab:expert-scale}(b)).
\par\medskip\noindent\begin{minipage}{\linewidth}
\small\captionsetup{hypcap=false,type=table,labelsep=none,skip=5pt}
\ContinuedFloat
\caption{(b). LIBERO-Plus success (\%) with and without cross-attention. Bold marks the better score at each scale.}\label{tab:expert-scale}
\setlength{\tabcolsep}{1pt}\renewcommand{\arraystretch}{1.08}
\begin{tabular*}{\linewidth}{@{\extracolsep{\fill}}lrrrr@{}}
\toprule
& \multicolumn{2}{c}{$1\times$} & \multicolumn{2}{c}{$1.25\times$} \\
\cmidrule(lr){2-3}\cmidrule(l){4-5}
Perturbation & W-WAM & w/ CA & W-WAM & w/ CA \\
\midrule
Background & 39.41 & \textbf{49.35} & \textbf{93.68} & 92.10 \\
Robot state & \textbf{62.45} & 61.61 & \textbf{66.45} & 65.29 \\
Camera & 59.29 & \textbf{69.73} & 92.31 & \textbf{92.62} \\
Language & \textbf{88.87} & 87.64 & 81.00 & \textbf{83.34} \\
Sensor noise & 71.02 & \textbf{85.32} & 95.00 & \textbf{95.88} \\
Object layout & 77.84 & \textbf{78.49} & \textbf{82.69} & 82.30 \\
Lighting & \textbf{95.97} & 91.33 & \textbf{97.02} & 96.76 \\
\midrule
Overall & 71.05 & \textbf{75.31} & 86.23 & \textbf{86.34} \\
\bottomrule
\end{tabular*}
\end{minipage}\par
\twocolumn[{
\parindent=0pt
\begin{minipage}{\linewidth}\captionsetup{hypcap=false}
\centering\small
\captionof{table}{Success (\%) on the original training set. Main denotes W-WAM with training-only video supervision and Q-VLA with layers 4--33. w/o~VCT removes video supervision. Joint retains it and jointly generates video and actions. Wan init.\ and w/ CA follow Table~\ref{tab:expert-changes}. Bold marks the row maximum. Above counts W-WAM scores above the Q-VLA maximum. Below counts those below the Q-VLA minimum.}
\label{tab:profiles}
\setlength{\tabcolsep}{1.2pt}
\renewcommand{\arraystretch}{1.07}
\begin{tabular*}{\textwidth}{@{\extracolsep{\fill}}lcccccccccc@{}}
\toprule
& \multicolumn{5}{c}{W-WAM} & \multicolumn{3}{c}{Q-VLA} & \multicolumn{2}{c}{W-WAM count}\\
\cmidrule(lr){2-6}\cmidrule(lr){7-9}\cmidrule(l){10-11}
Perturbation & Main & w/o~VCT & Joint & Wan init. & w/ CA & Main & F30 & L30 & Above & Below \\
\midrule
\multicolumn{11}{@{}l}{\textit{LIBERO-Plus}} \\
Background & 39.41 & 46.10 & 56.69 & 60.87 & 49.35 & \textbf{79.37} & 70.45 & 68.77 & 0 & 5 \\
Robot state & 62.45 & 31.61 & \textbf{71.48} & 63.81 & 61.61 & 65.16 & 58.06 & 55.35 & 1 & 1 \\
Camera & 59.29 & \textbf{71.61} & 48.72 & 48.59 & 69.73 & 48.03 & 40.65 & 53.60 & 3 & 0 \\
Language & 88.87 & 49.90 & \textbf{92.84} & 69.49 & 87.64 & 44.70 & 31.16 & 39.75 & 5 & 0 \\
Sensor noise & 71.02 & 70.71 & 67.46 & 76.14 & \textbf{85.32} & 68.89 & 70.33 & 72.08 & 2 & 1 \\
Object layout & 77.84 & 61.57 & \textbf{80.46} & 70.95 & 78.49 & 73.18 & 67.74 & 74.69 & 3 & 1 \\
Lighting & \textbf{95.97} & 78.98 & 95.53 & 88.88 & 91.33 & 82.57 & 81.00 & 80.39 & 4 & 1 \\
\midrule
\multicolumn{11}{@{}l}{\textit{LIBERO-Pro}} \\
Object & 79.00 & 58.00 & \textbf{83.20} & 73.05 & 77.35 & 69.60 & 66.95 & 71.60 & 4 & 1 \\
Swap & 3.50 & 0.20 & 3.45 & 0.00 & \textbf{6.20} & 0.75 & 0.30 & 0.55 & 3 & 2 \\
Language & 92.85 & 68.65 & \textbf{97.90} & 80.65 & 92.05 & 63.70 & 60.30 & 66.45 & 5 & 0 \\
Task & 19.60 & 17.85 & \textbf{23.20} & 17.35 & 19.60 & 19.90 & 19.10 & 19.75 & 1 & 2 \\
Environment & 22.80 & 5.50 & 23.35 & 12.40 & \textbf{27.30} & 18.40 & 11.55 & 18.00 & 3 & 1 \\
\bottomrule
\end{tabular*}
\end{minipage}\par\vspace{5pt}
\begin{minipage}{\linewidth}\captionsetup{hypcap=false,skip=4pt}
\centering\small
\captionof{table}{LIBERO-Plus success (\%) after ten epochs at $1.5\times$. Bold marks the best score per column. Variants follow Table~\ref{tab:profiles}.}
\label{tab:expanded-plus}
\setlength{\tabcolsep}{1pt}
\begin{tabular*}{\textwidth}{@{\extracolsep{\fill}}lrrrrrrrr@{}}
\toprule
Model & Background & Robot state & Camera & Language & Sensor noise & Object layout & Lighting & Overall\\
\midrule
W-WAM & 95.72 & 65.55 & 94.12 & 83.60 & 96.50 & 83.21 & 95.71 & 87.17\\
Q-VLA & 88.01 & 56.52 & 89.81 & 42.75 & 93.19 & 74.10 & 86.87 & 75.07\\
Q-VLA (F30) & 88.01 & 47.03 & 89.62 & 35.33 & 92.19 & 72.85 & 89.93 & 72.44\\
Q-VLA (L30) & 87.55 & 56.39 & 90.18 & 41.83 & 92.63 & 74.03 & 88.44 & 75.00\\
W-WAM w/o~VCT & 82.62 & 33.74 & 88.68 & 59.47 & 89.94 & 69.05 & 95.36 & 73.04\\
W-WAM-Joint & \textbf{98.70} & \textbf{69.94} & \textbf{95.75} & \textbf{92.84} & \textbf{97.88} & \textbf{83.67} & \textbf{97.29} & \textbf{90.31}\\
\bottomrule
\end{tabular*}
\end{minipage}\vspace{5pt}
}]
\raggedbottom
\subsection{Perturbation sensitivity across WAM variants}
\label{sec:profiles}
On both Plus and Pro, all five W-WAM models outperform all three VLAs under language changes (Table~\ref{tab:profiles}). On Plus backgrounds, even the best W-WAM score (60.87\%) falls below the lowest VLA score (68.77\%). Direct cross-attention leads on sensor noise, while the model without video supervision leads on camera changes. On Pro, direct cross-attention leads on Swap and Environment, and Joint leads on the other three categories.

At $1.5\times$, the language advantage persists. On backgrounds, W-WAM and Joint now surpass all three VLAs, while the variant without video supervision still trails all three (Table~\ref{tab:expanded-plus}).

\renewcommand{\dbltopfraction}{.99}
\setcounter{dbltopnumber}{1}
\section{Discussion and conclusion}
With matched action experts and demonstrations, W-WAM leads on all three standard benchmarks and wins 62 of 114 tasks against Q-VLA. It also wins a majority against F30 and L30. On RoboCasa, its lead over Q-VLA widens from $2\times$ to $4\times$ despite fewer epochs, and its wins against L30 rise from 10 to 19 of 24 tasks across the four scales.
\par
\newpage
On LIBERO-Plus, W-WAM leads on language changes but trails on background changes at $1\times$. Adding visually diverse demonstrations reverses the background ranking. At $2\times$, W-WAM rises from 71.05\% to 87.79\% and Q-VLA from 64.62\% to 75.25\%. Both outperform longer training at $1.5\times$ with similar update counts. On the robot, W-WAM achieves more pickups and completions under all three distractor types. Both policies struggle with target selection and precise placement.

Video supervision reverses the ranking against Q-VLA in all six settings. Attending to future video tokens yields smaller additional gains at substantially higher inference cost. Neither action-expert modification consistently improves success.

\section*{Acknowledgments}
This research was supported in part with Cloud TPUs from Google's TPU Research Cloud (TRC).
\clearpage\flushbottom
{\small
\bibliographystyle{ieeenat_fullname}
\bibliography{references}
}

\clearpage
\appendix\captionsetup{hypcap=false}\captionsetup[figure]{hypcap=true}
\makeatletter
\setlength{\@dblfptop}{0pt}
\setlength{\@dblfpbot}{0pt plus 1fil}
\twocolumn[{\centering
  \vspace*{0.375in}
  {\Large\bfseries \papertitle\par}
  \vspace{0.3em}
  {\large\bfseries Supplementary Material\par}
  \vspace{20pt}
  \vspace{17pt}
}]
\makeatother
\setcounter{equation}{0}
\renewcommand{\theHequation}{appendix.\arabic{equation}}
\renewcommand{\theHfigure}{appendix.\arabic{figure}}
\renewcommand{\theHtable}{appendix.\arabic{table}}

\setcounter{figure}{0}
\setcounter{table}{0}
\renewcommand{\thefigure}{S\arabic{figure}}
\renewcommand{\thetable}{S\arabic{table}}
\section{Action-expert architecture and training}
\label{supp:architecture}

\paragraph{Shared action expert.}
Q-VLA and W-WAM use the same flow-matching action-expert design, with independently trained parameters. Each block applies timestep-conditioned normalization, mixed attention, and a feed-forward network. The action queries attend jointly to the backbone conditioning keys and values and to the action chunk. A timestep-dependent gate scales each residual update. Both main configurations omit a separate text cross-attention layer in the action expert. Language and proprioception still enter through the respective backbones.

\begin{table}[!htbp]
\centering\small
\caption{Shared action-expert specifications for Q-VLA and W-WAM. Parameter count refers to the LIBERO experts.}
\label{supp:tab-ae}
\begin{tabularx}{\columnwidth}{@{}Xr@{}}
\toprule
Component & Setting \\
\midrule
Transformer blocks & 30 \\
Hidden / feed-forward width & 1,024 / 4,096 \\
Attention heads $\times$ head dimension & $24\times128$ \\
Timestep embedding dimension & 256 \\
Action-expert parameters & $\approx$638M \\
Predicted action horizon & 32 steps \\
Euler denoising iterations & 10 \\
\bottomrule
\end{tabularx}
\end{table}

\paragraph{Layer-wise conditioning.}
Q-VLA connects its expert to Qwen3-VL layers 4--33. The F30 and L30 variants shift the window to layers 1--30 and 7--36, respectively, using one-based indexing. The action expert repeats each of Qwen's 8 key--value heads three times. W-WAM connects to all 30 Wan layers and uses their native 24 key--value heads. The two backbones retain their native image and language encoders.

\paragraph{Action gradients through the backbone.}\label{supp:gradients}
Let $[b,e]$ denote the selected Qwen layers. Each key and value at layer $j\in[b,e]$ depends on the hidden state produced by layers $1,\ldots,j-1$. We retain this gradient path through all layers below $b$. At layer $e$, only the operations that produce keys and values receive action gradients. The layer's own query, attention output, and feed-forward branch affect subsequent hidden states, which the expert does not read. Thus the action loss reaches layers 1--30, 1--33, and 1--36 for Q-VLA (F30), Q-VLA, and Q-VLA (L30), respectively, with the final layer in each range contributing through the key and value paths alone.

\paragraph{Numerical precision.}\label{supp:precision}
Both policies start from pretrained backbones and randomly initialized action experts, with FP32 master weights for trainable parameters. The action experts use BF16 for the main attention and feed-forward computations and FP32 for timestep modulation, normalization statistics, and gated residual updates. Full training checkpoints preserve the FP32 master weights and optimizer state. Evaluation loads BF16 weight exports and uses the same mixed-precision policy in the action expert.

\subsection{Conditioning and objectives}
The Q-VLA prefix $P$ contains current image tokens, instruction tokens, and a projected robot-state token. For W-WAM, $C$ and $F$ denote tokens of the current and future frames. In both models, $A$ is the action chunk. The training masks below use block orders $(P,A)$ for Q-VLA and $(C,F,A)$ for W-WAM. Rows index queries, columns index keys, and $1$ permits attention.
\begin{equation}
  M_{\mathrm{Q}}=\begin{bmatrix}1&0\\1&1\end{bmatrix}_{(P,A)},
  \qquad M_{\mathrm{W}}=\begin{bmatrix}1&0&0\\1&1&0\\1&0&1\end{bmatrix}_{(C,F,A)}.
\end{equation}
W-WAM passes the instruction and robot state to the Wan backbone through cross-attention. Its action branch reads the current-frame keys and values during training and inference. During training, the action loss can update the backbone through this path. The video objective samples noise and timesteps independently of the action objective and excludes the clean current frame from its loss.

\subsection{Simulation training and action execution}
\label{supp:sim-training}
\paragraph{Training recipe.}
For each benchmark, Q-VLA and W-WAM use the same demonstrations and normalization statistics. We optimize the backbone and action expert jointly with AdamW ($\beta_1=0.9$, $\beta_2=0.95$, $\epsilon=10^{-8}$), a weight decay of $0.01$, and a gradient-norm limit of $1.0$. The learning rate warms up to $10^{-4}$ over the first 5\% of training, then follows a cosine schedule to $10^{-6}$.

\newpage\paragraph{LIBERO.}
We use all 1,712 demonstrations from the Fast-WAM dataset on Hugging Face~\cite{fastwam}, 288 fewer than the 2,000 expected at 50 per task. Each epoch covers 277,713 windows. We place the $224\times224$ main and wrist views side by side, main view on the left, on a $448\times224$ canvas.

\paragraph{RoboTwin.}
Of 2,500 Clean and 25,000 Randomized demonstrations, we randomly hold out 1\% by trajectory (seed 42). The 27,225 training trajectories yield 6,013,555 windows per epoch. We place the head view ($320\times256$) above the left and right wrist views ($160\times128$ each) on a $320\times384$ canvas.

\paragraph{RoboCasa.}
We pool 1,199 successful human demonstrations from Cosmos Policy~\cite{kim2026cosmospolicy} (39--54 per task) with 50 of the 300 MimicGen trajectories per task in HAMLET's GR00T subset~\cite{grootn1,koo2025hamlet}. After shuffling within each task, we use 2,361 trajectories for training and 38 for validation (Appendix~\ref{supp:rc-data}).

Both RoboCasa datasets provide 20\,Hz observations. On a $352\times352$ canvas, we place the wrist view ($352\times176$) above the left and right views ($176\times176$ each). Each observation also includes the instruction, end-effector position and orientation quaternion, and both finger positions.

\begin{samepage}
\paragraph{Action execution.}
LIBERO and RoboCasa use relative end-effector commands and a gripper command. RoboTwin uses absolute joint targets. Table~\ref{supp:tab-train} lists the observations, training budgets, and number of actions executed per prediction for each benchmark.
\par\end{samepage}

\begin{table}[!htbp]
\centering\small
\caption{Simulation settings for both policies. Image sizes are width by height.}
\label{supp:tab-train}
\renewcommand{\arraystretch}{1.22}
\setlength{\tabcolsep}{2pt}
\begin{tabular*}{\columnwidth}{@{\extracolsep{\fill}}lrrr@{}}
\toprule
Setting & LIBERO & RoboTwin & RoboCasa \\
\midrule
Tasks & 40 & 50 & 24 \\
Total trajectories & 1,712 & 27,500 & 2,399 \\
Training & 1,712 & 27,225 & 2,361 \\
Validation & 0 & 275 & 38 \\
\addlinespace
Camera views & 2 & 3 & 3 \\
Image canvas & $448\times224$ & $320\times384$ & $352\times352$ \\
State dimensions & 8 & 14 & 9 \\
Action dimensions & 7 & 14 & 7 \\
\addlinespace
Global batch size & 128 & 1,024 & 128 \\
Epochs & 10 & 5 & 10 \\
Optimizer updates & 21,700 & 29,365 & 50,850 \\
\addlinespace
Actions executed & 10 & 24 & 16 \\
\bottomrule
\end{tabular*}
\end{table}
\section{Simulation evaluation protocol}
\label{supp:aggregation}

\subsection{Benchmark evaluation}
\label{supp:benchmark-eval}
\paragraph{LIBERO.}
We test 40 tasks from 50 initial states each (2,000 episodes).
\paragraph{RoboTwin.}
Each of 50 tasks has 100 Clean and 100 Randomized trials (10,000 episodes).
\paragraph{RoboCasa.}\label{supp:rc-eval}
Each of 24 tasks has ten trials in each of five kitchens (1,200 episodes). The seen layout--style pairs are Scandinavian $(1,1)$, Coastal $(2,2)$, and Modern $(4,4)$. We hold out Mediterranean $(6,9)$ and Transitional $(7,10)$. We use PandaMobile in RoboCasa Kitchen v0.2.0 with operational-space pose control and object split B~\cite{nasiriany2024robocasa}. Task limits range from 300 to 1,000 actions.
\paragraph{LIBERO-Plus and LIBERO-Pro.}
We evaluate the LIBERO checkpoints once on each of 10,030 Plus variants (280 task--category pairs) and on 50 initial states for each of 200 Pro pairs (10,000 episodes).
\paragraph{Task-level comparisons.}
Each of the $40+50+24=114$ standard tasks counts once. We compare success rates over 50 trials per LIBERO task, 200 per RoboTwin task with equal weight on both conditions, and 50 per RoboCasa task across the five kitchens. On Plus and Pro we compare each task--category pair and also pool all trials within each task.
\subsection{Data scaling protocols}
\label{supp:scaling}
\paragraph{Training budget.}
Each trajectory contributes $L_i$ action windows per epoch. For $D$ trajectories, batch size $B=128$ and $E$ epochs, the number of windows $N$ and updates $U$ are
\begin{equation}
 N=\sum_{i=1}^{D}L_i,\qquad U=E\left\lceil N/B\right\rceil .
 \label{eq:training-budget}
\end{equation}
If the last batch contains fewer than 128 windows, it still counts as one update. Only the available windows contribute to the loss. Trajectory lengths therefore affect the number of updates even when the product of the target demonstration count and epoch count stays fixed.

\onecolumn\raggedbottom
\pairedtext{\phantomsection\textbf{RoboCasa.}\label{supp:rc-data}\enspace We keep all 1,199 human demonstrations at every scale (Table~\ref{supp:rc-budget}). For each task, we put its 300 MimicGen trajectories in a reproducible pseudorandom order by hashing each trajectory ID with the task name and seed 42. We take the first 0, 50, 150, or 200 for $1\times$, $2\times$, $4\times$, or $5\times$, respectively. Each larger pool includes the trajectories selected at smaller scales.
\par\smallskip\noindent At each scale, we combine the selected trajectories with the human demonstrations for the same task and shuffle the $n$ trajectories using a task-specific seed derived from 42. We use the first $\lfloor0.99n\rfloor$ for training and the rest for validation. At $2\times$, the 38 validation trajectories include 18 human demonstrations and 20 generated trajectories. Models share this split and normalization statistics at each scale. Each starts with a pretrained backbone and a randomly initialized action expert. We reshuffle training windows every epoch and evaluate on the same five kitchens with object split~B.}{\phantomsection\textbf{LIBERO.}\enspace We keep all 1,712 demonstrations and the original normalization statistics (Table~\ref{supp:lib-budget}). We sample equally from the environment, camera pose, and sensor noise subsets of LIBERO-Plus~\cite{liberoplus}. We round each target increase over 50 demonstrations per task to the nearest multiple of three. For each task and source, we take the first 4, 8, or 17 trajectories in a fixed pseudorandom order (seed 42). All models use the same 12, 24, or 51 additions per task, giving 1.28, 1.56, or 2.19 times the original training count.\par\smallskip\noindent \phantomsection\textbf{Perturbation coverage.}\label{supp:coverage}\enspace LIBERO-Plus uses separate training and test conditions for textures, camera poses, and sensor noise~\cite[Appendix~D]{liberoplus}. In the 680 environment demonstrations sampled at $2\times$ (17 per task), we observed texture changes and no added distractors. We count background, camera, and sensor noise as covered and evaluate object layout as transfer.\par\smallskip\noindent\phantomsection\textbf{Matching optimizer updates.}\label{supp:match}\enspace At $1.5\times$, 14 epochs give $14\times3{,}427=47{,}978$ updates, the closest whole-epoch match to 48,380 updates in ten epochs at $2\times$.}

\par\medskip
\begingroup\small
\centering
\setlength{\tabcolsep}{3pt}
\renewcommand{\arraystretch}{1.48}
\captionsetup{hypcap=false,skip=5pt}\captionof{table}{RoboCasa schedules under a fixed training budget. The schedule uses about 50 demonstrations per task for 20 epochs at $1\times$ and 100 for ten epochs in the main experiment ($2\times$).}
\label{supp:rc-budget}
\begin{tabular*}{\textwidth}{@{\extracolsep{\fill}}rrrrrrrrrr@{}}
\toprule
\multicolumn{2}{c}{Per task} & \multicolumn{2}{c}{All trajectories} & \multicolumn{3}{c}{Training trajectories} & \multicolumn{3}{c}{Optimization} \\
\cmidrule(r){1-2}\cmidrule(lr){3-4}\cmidrule(lr){5-7}\cmidrule(l){8-10}
Approx. total & Generated & Pool & Validation & Human & Generated & Total & Windows/epoch & Epochs & Updates \\
\midrule
50 & 0 & 1,199 & 24 & 1,175 & 0 & 1,175 & 311,057 & 20 & 48,620 \\
100 & 50 & 2,399 & 38 & 1,181 & 1,180 & 2,361 & 650,875 & 10 & 50,850 \\
200 & 150 & 4,799 & 62 & 1,186 & 3,551 & 4,737 & 1,336,713 & 5 & 52,220 \\
250 & 200 & 5,999 & 72 & 1,187 & 4,740 & 5,927 & 1,678,212 & 4 & 52,448 \\
\bottomrule
\end{tabular*}\par\endgroup

\par\medskip\noindent\begin{minipage}{\linewidth}\captionsetup{hypcap=false,skip=5pt}\small\renewcommand{\arraystretch}{1.52}
\centering
\captionof{table}{LIBERO training schedules. Scale gives the target data multiplier. Added counts are per task. $D$ and $N$ give the actual training trajectory and window counts.}
\label{supp:lib-budget}
\setlength{\tabcolsep}{2pt}
\begin{tabular*}{\linewidth}{@{\extracolsep{\fill}}lrrrrr@{}}
\toprule
Scale & Added & $D$ & $N$ & Epochs & Updates \\
\midrule
$1\times$ & 0 & 1,712 & 277,713 & 10 & 21,700 \\
$1.25\times$ & 12 & 2,192 & 358,505 & 10 & 28,010 \\
$1.5\times$ & 24 & 2,672 & 438,567 & 10 & 34,270 \\
$2\times$ & 51 & 3,752 & 619,258 & 10 & 48,380 \\
\midrule
$1\times$ & 0 & 1,712 & 277,713 & 15 & 32,550 \\
$1.5\times$ & 24 & 2,672 & 438,567 & 14 & 47,978 \\
$2\times$ & 51 & 3,752 & 619,258 & 5 & 24,190 \\
\bottomrule
\end{tabular*}\par\end{minipage}\par

\clearpage
\section{Supplementary simulation results}\label{supp:ablations}
\par\noindent\begin{minipage}{\linewidth}\captionsetup{hypcap=false,skip=5pt}\small\renewcommand{\arraystretch}{1.15}
\centering
\captionof{table}{LIBERO-Plus success (\%) after ten training epochs. The first group covers the three visual perturbations most closely related to the training sources. The second group measures transfer to the four remaining categories, including object layout. Each pooled rate weights categories by their trial counts.}
\label{supp:lib-categories}
\setlength{\tabcolsep}{3pt}
\begin{tabular*}{\linewidth}{@{\extracolsep{\fill}}lrrrrrrrrr@{}}
\toprule
 &  & \multicolumn{4}{c}{W-WAM} & \multicolumn{4}{c}{Q-VLA} \\
\cmidrule(lr){3-6}\cmidrule(lr){7-10}
Category & Trials & $1\times$ & $1.25\times$ & $1.5\times$ & $2\times$ & $1\times$ & $1.25\times$ & $1.5\times$ & $2\times$ \\
\midrule
Background & 1,076 & 39.41 & 93.68 & 95.72 & 98.23 & 79.37 & 88.75 & 88.01 & 87.73 \\
Camera & 1,599 & 59.29 & 92.31 & 94.12 & 96.00 & 48.03 & 87.12 & 89.81 & 91.81 \\
Sensor noise & 1,601 & 71.02 & 95.00 & 96.50 & 94.69 & 68.89 & 92.50 & 93.19 & 92.63 \\
\textit{Pooled} & 4,276 & 58.68 & 93.66 & 95.42 & 96.07 & 63.73 & 89.55 & 90.62 & 91.09 \\
\midrule
Robot state & 1,550 & 62.45 & 66.45 & 65.55 & 65.03 & 65.16 & 56.84 & 56.52 & 54.58 \\
Object layout & 1,525 & 77.84 & 82.69 & 83.21 & 83.67 & 73.18 & 74.82 & 74.10 & 73.44 \\
Lighting & 1,142 & 95.97 & 97.02 & 95.71 & 95.97 & 82.57 & 83.45 & 86.87 & 89.32 \\
Language & 1,537 & 88.87 & 81.00 & 83.60 & 85.69 & 44.70 & 44.70 & 42.75 & 43.40 \\
\textit{Pooled} & 5,754 & 80.24 & 80.71 & 81.04 & 81.63 & 65.28 & 63.64 & 63.52 & 63.49 \\
\midrule
Overall & 10,030 & 71.05 & 86.23 & 87.17 & 87.79 & 64.62 & 74.69 & 75.07 & 75.25 \\
\bottomrule
\end{tabular*}\par\end{minipage}\par
\bigskip
\par\noindent\begin{minipage}[t]{.485\linewidth}\vspace{0pt}
\par\noindent\begin{minipage}{\linewidth}\captionsetup{hypcap=false,skip=5pt}\small\renewcommand{\arraystretch}{1.12}
\centering
\captionof{table}{Success rates (\%) and counts by training duration. Trials per policy total 2,000 on LIBERO, 10,030 on Plus, and 10,000 on Pro. Columns compare the two epoch counts shown in each row.}
\label{supp:duration-scores}
\setlength{\tabcolsep}{1.0pt}
\begin{tabular*}{\linewidth}{@{\extracolsep{\fill}}llcrrr@{}}
\toprule
& & & \multicolumn{2}{c}{Success (\%)} & Successes \\
\cmidrule(lr){4-5}
Policy & Scale & Epochs & Earlier & Later & Earlier $\to$ later \\
\midrule
\multicolumn{6}{@{}l}{\textit{LIBERO}}\\
Q-VLA & $1\times$ & $10\to15$ & 96.25 & 95.30 & $1925\to 1906$ \\
W-WAM & $2\times$ & $5\to10$ & 96.95 & 97.45 & $1939\to 1949$ \\
\midrule
\multicolumn{6}{@{}l}{\textit{LIBERO-Plus}}\\
W-WAM & $1.5\times$ & $10\to14$ & 87.17 & 85.73 & $8743\to 8599$ \\
Q-VLA & $1.5\times$ & $10\to14$ & 75.07 & 74.20 & $7530\to 7442$ \\
W-WAM & $2\times$ & $5\to10$ & 85.90 & 87.79 & $8616\to 8805$ \\
\midrule
\multicolumn{6}{@{}l}{\textit{LIBERO-Pro}}\\
W-WAM & $1.5\times$ & $10\to14$ & 46.04 & 46.33 & $4604\to 4633$ \\
W-WAM & $2\times$ & $5\to10$ & 47.28 & 46.39 & $4728\to 4639$ \\
\bottomrule
\end{tabular*}\par\end{minipage}\par
\bigskip
\par\noindent\begin{minipage}{\linewidth}\captionsetup{hypcap=false,skip=5pt}\small\renewcommand{\arraystretch}{1.13}
\centering
\captionof{table}{W-WAM designs. Direct CA denotes cross-attention to text and state. Future K/V denotes attention to future video tokens.}
\label{supp:tab-design}
\setlength{\tabcolsep}{1.4pt}
\begin{tabular*}{\linewidth}{@{\extracolsep{\fill}}lcccc@{}}
\toprule
Variant & Init. & Direct CA & Video loss & Future K/V \\
\midrule
Main & Random & No & Yes & No \\
w/o~VCT & Random & No & No & No \\
Wan init. & Wan & No & Yes & No \\
w/ CA & Random & Yes & Yes & No \\
Joint & Random & No & Yes & Yes \\
\bottomrule
\end{tabular*}\par\end{minipage}\par
\end{minipage}\hfill\begin{minipage}[t]{.485\linewidth}\vspace{0pt}
\par\noindent\begin{minipage}{\linewidth}\captionsetup{hypcap=false,skip=5pt}\small\renewcommand{\arraystretch}{1.22}
\centering
\captionof{table}{Success (\%) with the original LIBERO training set. Model definitions follow Table~\ref{supp:tab-design}.}
\label{supp:tab-expert-results}
\setlength{\tabcolsep}{1.4pt}
\renewcommand{\arraystretch}{1.07}
\begin{tabular*}{\linewidth}{@{\extracolsep{\fill}}lrrrrr@{}}
\toprule
Metric & Main & w/o~VCT & Joint & Wan init. & w/ CA \\
\midrule
\multicolumn{6}{@{}l}{\textit{LIBERO}} \\
Spatial & 97.40 & 91.60 & 99.20 & 96.60 & 98.00 \\
Object & 99.40 & 97.20 & 98.20 & 98.80 & 99.60 \\
Goal & 96.60 & 92.60 & 98.40 & 96.20 & 96.00 \\
Long & 95.80 & 65.20 & 97.40 & 91.00 & 94.20 \\
Overall & 97.30 & 86.65 & 98.30 & 95.65 & 96.95 \\
\midrule
\multicolumn{6}{@{}l}{\textit{LIBERO-Plus}} \\
Background & 39.41 & 46.10 & 56.69 & 60.87 & 49.35 \\
Robot state & 62.45 & 31.61 & 71.48 & 63.81 & 61.61 \\
Camera & 59.29 & 71.61 & 48.72 & 48.59 & 69.73 \\
Language & 88.87 & 49.90 & 92.84 & 69.49 & 87.64 \\
Sensor noise & 71.02 & 70.71 & 67.46 & 76.14 & 85.32 \\
Object layout & 77.84 & 61.57 & 80.46 & 70.95 & 78.49 \\
Lighting & 95.97 & 78.98 & 95.53 & 88.88 & 91.33 \\
Overall & 71.05 & 58.53 & 73.00 & 67.85 & 75.31 \\
\midrule
\multicolumn{6}{@{}l}{\textit{LIBERO-Pro}} \\
Object & 79.00 & 58.00 & 83.20 & 73.05 & 77.35 \\
Swap & 3.50 & 0.20 & 3.45 & 0.00 & 6.20 \\
Language & 92.85 & 68.65 & 97.90 & 80.65 & 92.05 \\
Task & 19.60 & 17.85 & 23.20 & 17.35 & 19.60 \\
Environment & 22.80 & 5.50 & 23.35 & 12.40 & 27.30 \\
Overall & 43.55 & 30.04 & 46.22 & 36.69 & 44.50 \\
\bottomrule
\end{tabular*}\par\end{minipage}\par
\end{minipage}\par
\clearpage
\section{Physical robot experiments}
\label{supp:realworld}
\subsection{Demonstrations and control}

\pairedtext{We collected 1,000 demonstrations on a Franka Research 3 arm across the four tasks in Table~\ref{supp:tab-franka-data}. Q-VLA and W-WAM concatenate the main and wrist images horizontally, with the main view on the left.}{The state comprises seven measured joint angles and the gripper width in meters. Table~\ref{supp:tab-franka-config} gives the shared settings. The external $\pi_{0.5}$ reference uses its own preprocessing and normalization.}
\par\medskip
\par\noindent\begin{minipage}[t]{.485\linewidth}\vspace{0pt}
\par\noindent\begin{minipage}{\linewidth}\captionsetup{hypcap=false,skip=5pt}\small\renewcommand{\arraystretch}{1.1}
\centering
\captionof{table}{Physical demonstrations collected for each task.}
\label{supp:tab-franka-data}
\renewcommand{\arraystretch}{1.12}
\begin{tabular*}{\linewidth}{@{\extracolsep{\fill}}lr@{}}
\toprule
Task & Collected trajectories \\
\midrule
Stand flipping & 200 \\
Produce into basket & 400 \\
Block stacking & 200 \\
Cylinder insertion & 200 \\
\midrule
Total & 1,000 \\
\bottomrule
\end{tabular*}\par\end{minipage}\par
\par\smallskip\noindent\phantomsection\label{supp:control}\textbf{Control.}
We evaluate the 30,000-step checkpoints of all three policies. Each action specifies seven absolute joint targets and a binary gripper command. The controller acquires a new observation after 16 actions and waits for the next prediction before resuming execution.
\end{minipage}\hfill\begin{minipage}[t]{.485\linewidth}\vspace{0pt}
\par\noindent\begin{minipage}{\linewidth}\captionsetup{hypcap=false,skip=5pt}\small\renewcommand{\arraystretch}{1.1}
\centering
\captionof{table}{Shared image and training settings on Franka. Image sizes are width by height.}
\label{supp:tab-franka-config}
\renewcommand{\arraystretch}{1.12}
\begin{tabular*}{\linewidth}{@{\extracolsep{\fill}}lr@{}}
\toprule
Setting & Value \\
\midrule
Raw RGB per view & $640\times480$ \\
Resized RGB per view & $224\times224$ \\
Combined image & $448\times224$ \\
\addlinespace
Optimizer & AdamW, $\beta=(0.9,0.95)$ \\
Weight decay & 0.01 \\
Gradient norm limit & 1.0 \\
Global batch size & 128 \\
Optimizer updates & 30,000 \\
Schedule & 5\% warm-up, cosine decay \\
Peak learning rate & $2.5\times10^{-5}$ \\
Final learning rate & $10^{-6}$ \\
\bottomrule
\end{tabular*}\par\end{minipage}\par
\end{minipage}\par
\subsection{Standard tasks and successful rollouts}
\label{supp:goals}
\pairedtext{The robot must flip the white stand or place both the banana and carrot in the basket (Fig.~\ref{supp:fig-franka-standard}).}{The robot must stack the red block on the blue block or fully seat the cylinder in its base (Fig.~\ref{supp:fig-franka-standard-2}).}
\par\medskip
\par\noindent\begin{minipage}{\linewidth}\captionsetup{type=figure,hypcap=true}\centering
\includegraphics[width=.73\linewidth]{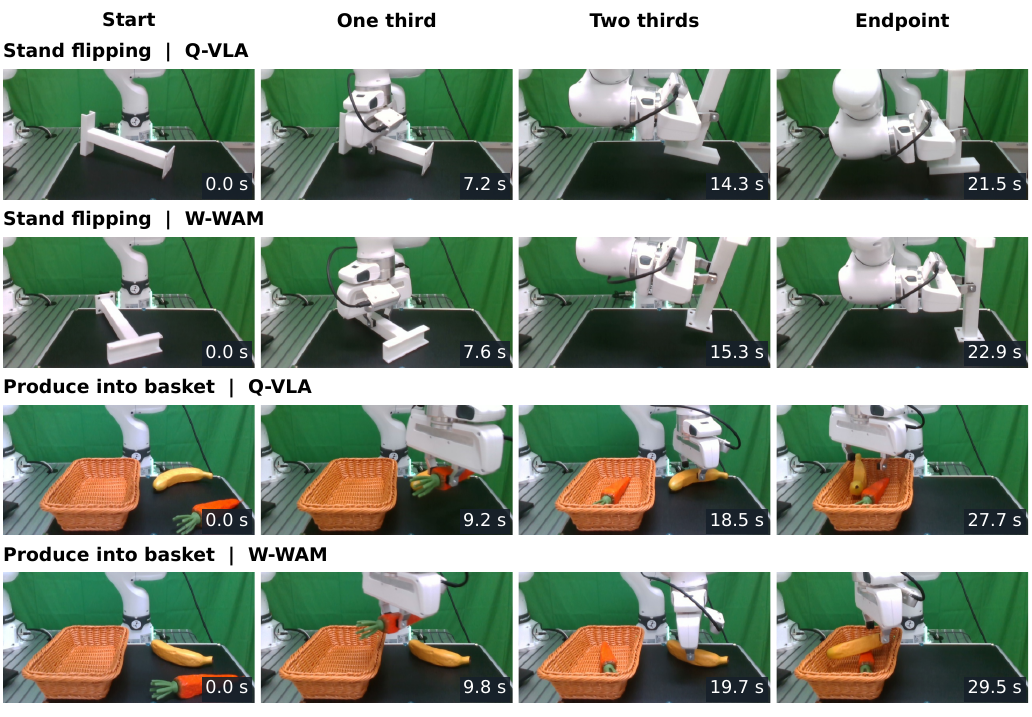}
\caption{Successful Q-VLA and W-WAM trials for stand flipping and produce placement. Timestamps are seconds from trial start.}
\label{supp:fig-franka-standard}
\end{minipage}\par
\clearpage
\par\noindent\begin{minipage}{\linewidth}\captionsetup{type=figure,hypcap=true}\centering
\includegraphics[width=.85\linewidth]{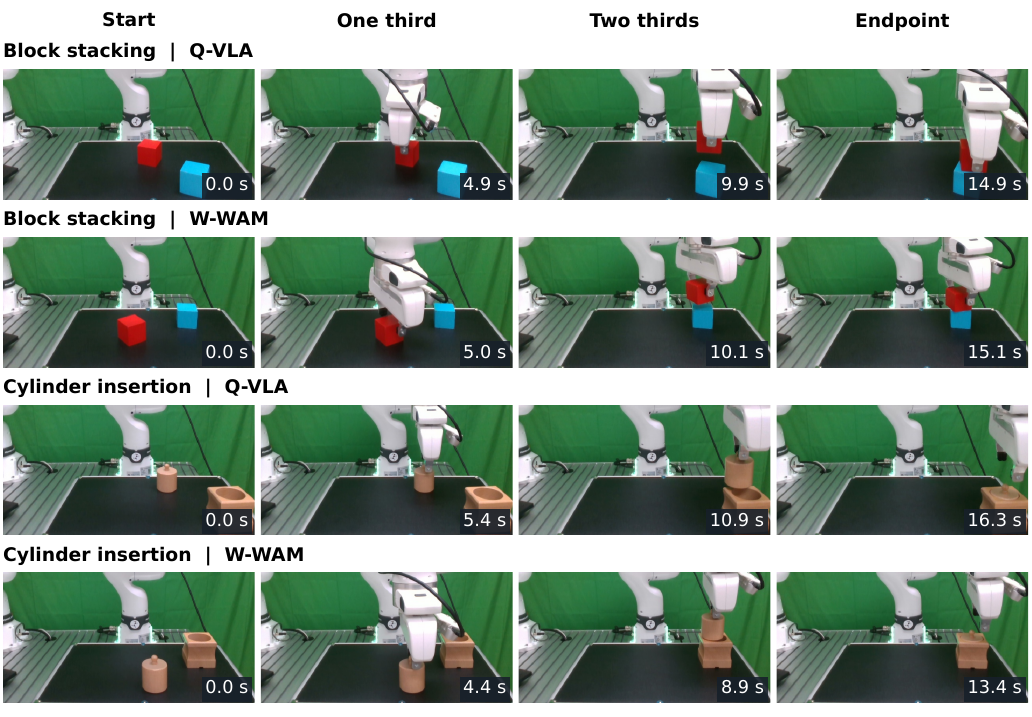}
\caption{Successful Q-VLA and W-WAM trials for block stacking and cylinder insertion. Timestamps are seconds from trial start.}
\label{supp:fig-franka-standard-2}
\end{minipage}\par
\subsection{Timing on standard tasks}\label{supp:timing}
\pairedtext{We run one model at a time on one RTX 5090 at batch size one and complete JAX compilation and warm-up before collecting times. Per-chunk latency measures generation of a 32-action chunk, including input preparation, image and instruction encoding, 10 denoising iterations, output conversion, and device synchronization. It excludes request transport and service queuing.}{We average chunk latencies within each successful episode, then average the episode means within each task. The reported standard latency weights the four task means equally. End-to-end completion time starts at trial acceptance and ends at the operator's success confirmation. It includes inference waits and action execution and excludes scene reset and repositioning between trials. Table~\ref{supp:tab-franka-timing} reports the successful-trial sample sizes and means.}
\par\medskip
\par\noindent\begin{minipage}{\linewidth}\captionsetup{hypcap=false,skip=5pt}\small\renewcommand{\arraystretch}{1.10}
\centering
\captionof{table}{Timing for fully successful standard-task episodes. Per-chunk latency is averaged within each episode before aggregation.}
\label{supp:tab-franka-timing}
\begin{tabular}{@{}llrrrr@{}}
\toprule
Model & Task & Successful trials & Completion (s) & Per chunk (ms) & Requests \\
\midrule
W-WAM & Stand flipping & 25/25 & 24.48 & 79.96 & 26.08 \\
W-WAM & Produce into basket & 23/25 & 31.64 & 79.84 & 34.65 \\
W-WAM & Block stacking & 17/25 & 17.22 & 80.13 & 21.53 \\
W-WAM & Cylinder insertion & 13/25 & 14.27 & 80.31 & 18.62 \\
Q-VLA & Stand flipping & 16/25 & 22.44 & 63.80 & 22.94 \\
Q-VLA & Produce into basket & 20/25 & 32.31 & 63.57 & 35.70 \\
Q-VLA & Block stacking & 19/25 & 16.71 & 63.40 & 20.79 \\
Q-VLA & Cylinder insertion & 17/25 & 17.46 & 63.80 & 22.35 \\
$\pi_{0.5}$ & Stand flipping & 21/25 & 28.60 & 64.28 & 33.62 \\
$\pi_{0.5}$ & Produce into basket & 25/25 & 27.66 & 64.31 & 30.08 \\
$\pi_{0.5}$ & Block stacking & 25/25 & 15.62 & 64.67 & 18.72 \\
$\pi_{0.5}$ & Cylinder insertion & 22/25 & 16.20 & 64.84 & 20.41 \\
\bottomrule
\end{tabular}\par\end{minipage}\par
\clearpage
\subsection{Four-task distractor evaluation}
\label{supp:four-task}

\pairedtext{All three policies follow a ten-layout protocol for each task and distractor type, with two or three distractors per scene. We use unrelated objects, objects that resemble the target, or targets from other tasks (Fig.~\ref{fig:realrobot-scenes}).}{\phantomsection\textbf{Outcome criteria.}\label{supp:criteria}\enspace A pickup requires lifting the target clear of its support for at least one second. Either produce item counts for pickup, but both must reach the basket for completion. The goal in Sec.~\ref{supp:goals} must hold for one second after release.}

\par\medskip
\par\noindent\begin{minipage}{\linewidth}\captionsetup{hypcap=false,skip=5pt}\small\renewcommand{\arraystretch}{1.0}
\centering
\captionof{table}{Pickup (Pick) and task completion (Full) with distractors. Each task row gives counts out of ten trials per policy.}
\label{supp:tab-four-task}
\setlength{\tabcolsep}{2pt}
\begin{tabular*}{\linewidth}{@{\extracolsep{\fill}}lrrrrrr@{}}
\toprule
 & \multicolumn{2}{c}{W-WAM} & \multicolumn{2}{c}{Q-VLA} & \multicolumn{2}{c}{$\pi_{0.5}$} \\
\cmidrule(lr){2-3}\cmidrule(lr){4-5}\cmidrule(l){6-7}
Task & Pick & Full & Pick & Full & Pick & Full \\
\midrule
\multicolumn{7}{@{}l}{\textit{Irrelevant distractors}} \\
Stand flipping & 9 & 9 & 4 & 4 & 10 & 8 \\
Produce into basket & 10 & 8 & 8 & 6 & 9 & 7 \\
Block stacking & 10 & 6 & 6 & 2 & 10 & 10 \\
Cylinder insertion & 5 & 0 & 8 & 1 & 10 & 10 \\
\addlinespace
\multicolumn{7}{@{}l}{\textit{Visually similar distractors}} \\
Stand flipping & 9 & 8 & 5 & 5 & 8 & 7 \\
Produce into basket & 5 & 3 & 6 & 3 & 4 & 4 \\
Block stacking & 9 & 3 & 4 & 3 & 7 & 4 \\
Cylinder insertion & 7 & 1 & 9 & 1 & 8 & 6 \\
\addlinespace
\multicolumn{7}{@{}l}{\textit{Task-related distractors}} \\
Stand flipping & 4 & 4 & 2 & 2 & 8 & 7 \\
Produce into basket & 7 & 4 & 6 & 4 & 8 & 5 \\
Block stacking & 8 & 2 & 4 & 1 & 7 & 7 \\
Cylinder insertion & 5 & 0 & 6 & 0 & 8 & 7 \\
\midrule
Total (120) & 88 & 48 & 68 & 32 & 97 & 82 \\
\bottomrule
\end{tabular*}\par\end{minipage}\par
\medskip

\noindent\begin{minipage}{\linewidth}\captionsetup{hypcap=true,type=figure}
\centering\small\sffamily
\newcommand{\trialFrame}[1]{\includegraphics[width=.181\textwidth]{figures/franka/#1.jpg}}
\newcommand{\trialRow}[2]{\raisebox{.075\textwidth}{#1} &
  \trialFrame{stack-#2-start} & \trialFrame{stack-#2-end} &
  \trialFrame{insert-#2-start} & \trialFrame{insert-#2-end}}
\setlength{\tabcolsep}{1.6pt}
\begin{tabular}{@{}lcc@{\hspace{7pt}}cc@{}}
 & \multicolumn{2}{c}{\textbf{(a) Block stacking}} & \multicolumn{2}{c}{\textbf{(b) Cylinder insertion}} \\
 & \multicolumn{2}{c}{Visually similar distractors} & \multicolumn{2}{c}{Task-related distractors} \\
\cmidrule(r){2-3}\cmidrule(l){4-5}
 & Start & Endpoint & Start & Endpoint \\
\trialRow{Q-VLA}{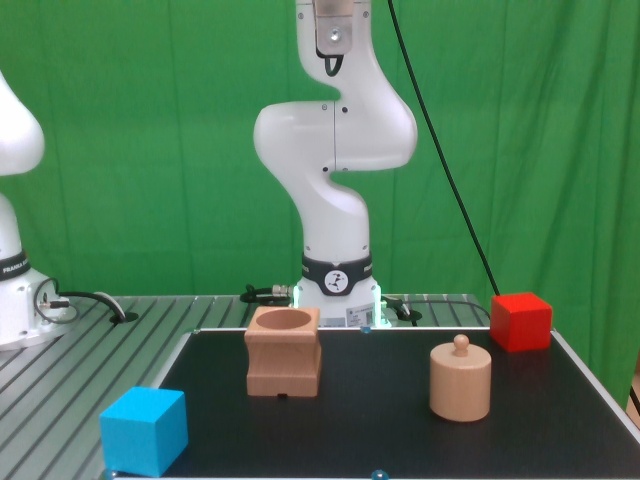} \\
\trialRow{W-WAM}{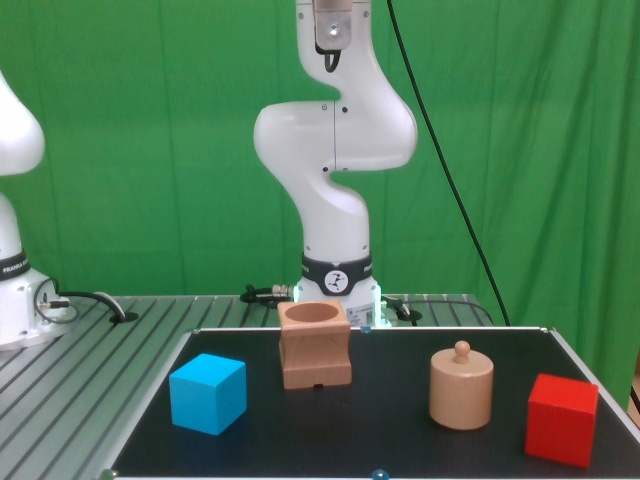} \\
\trialRow{$\pi_{0.5}$}{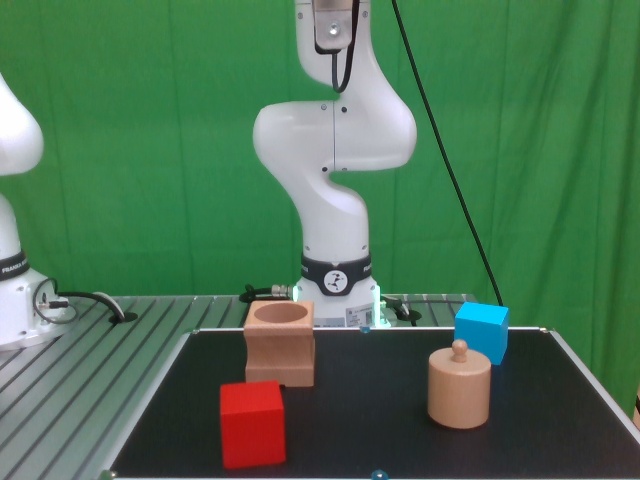}
\end{tabular}
\caption{Pickups with different placement outcomes. Q-VLA and W-WAM lift the correct object in both examples but do not complete the task. The $\pi_{0.5}$ reference completes both.}
\label{supp:fig-four-task}
\par\end{minipage}

\clearpage
\subsubsection{Irrelevant distractors}
\begingroup\captionsetup{hypcap=true,type=figure}\centering\normalsize\sffamily
\setlength{\tabcolsep}{1.4pt}
\renewcommand{\arraystretch}{1.25}
\begin{tabular}{@{}cccc@{}}
Frame 1 & Frame 2 & Frame 3 & Frame 4\\
\midrule
\multicolumn{4}{@{}l@{}}{\textbf{(a) Produce into basket}\quad Q-VLA\quad\textcolor{BrickRed}{No target pickup}} \\[3pt]
\includegraphics[width=.244\textwidth]{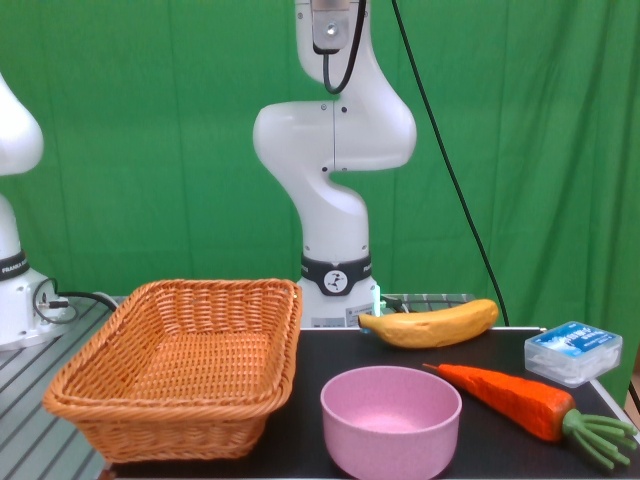} & \includegraphics[width=.244\textwidth]{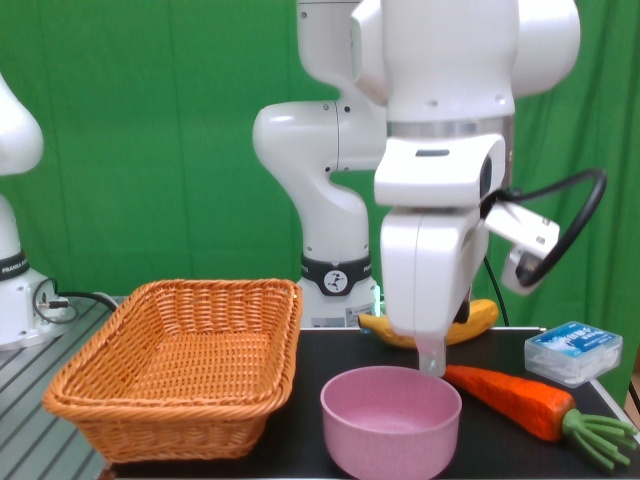} & \includegraphics[width=.244\textwidth]{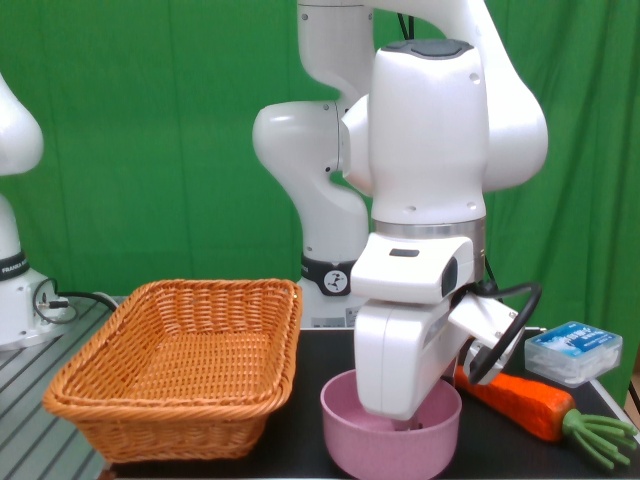} & \includegraphics[width=.244\textwidth]{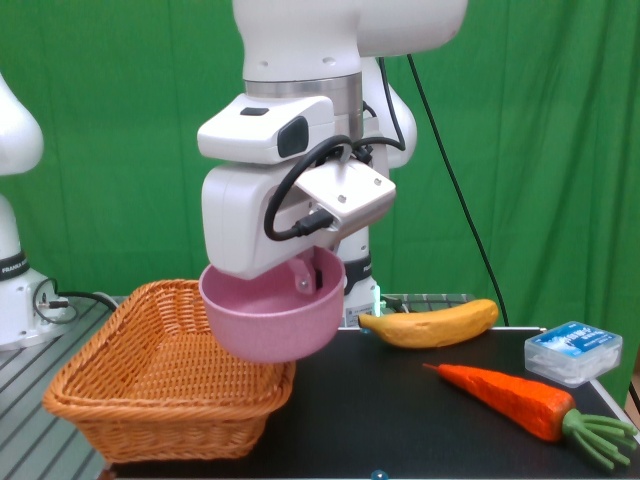} \\[11pt]
\multicolumn{4}{@{}l@{}}{\textbf{(a) Produce into basket}\quad W-WAM\quad\textcolor{PineGreen}{Completed}} \\[3pt]
\includegraphics[width=.244\textwidth]{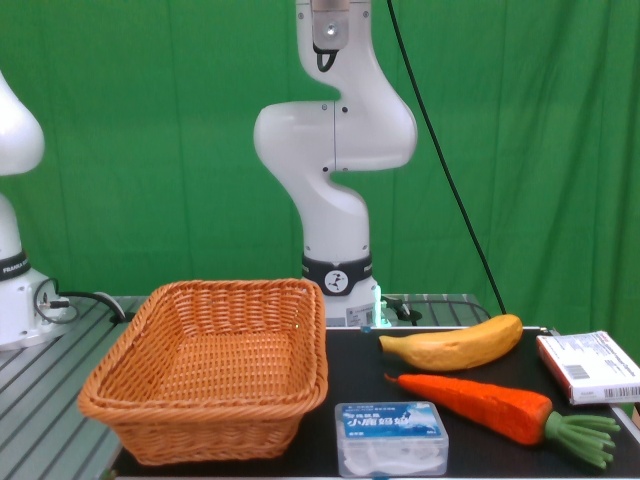} & \includegraphics[width=.244\textwidth]{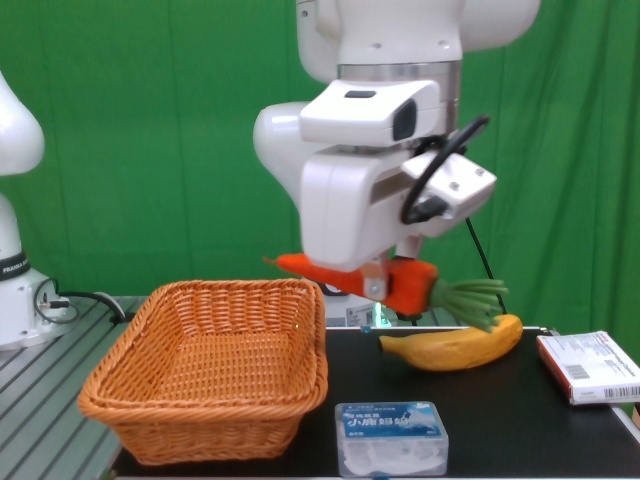} & \includegraphics[width=.244\textwidth]{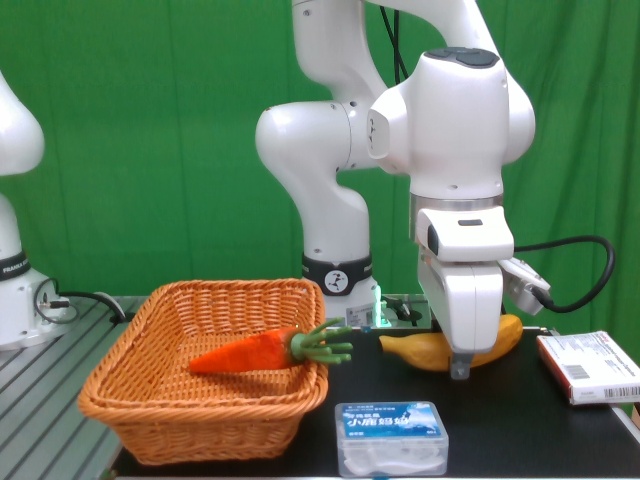} & \includegraphics[width=.244\textwidth]{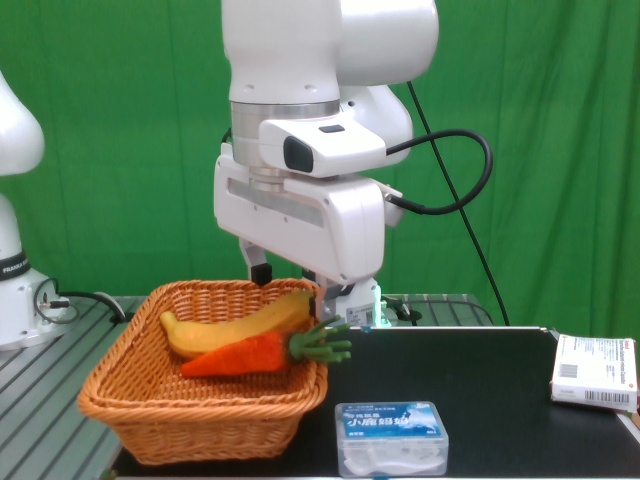} \\[11pt]
\multicolumn{4}{@{}l@{}}{\textbf{(b) Stand flipping}\quad Q-VLA\quad\textcolor{BrickRed}{No target pickup}} \\[3pt]
\includegraphics[width=.244\textwidth]{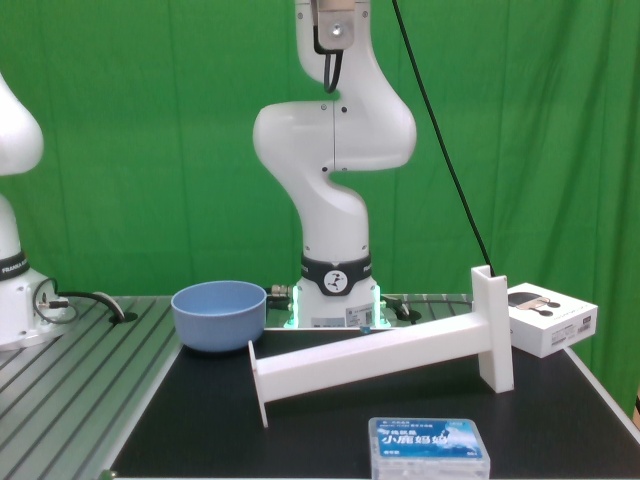} & \includegraphics[width=.244\textwidth]{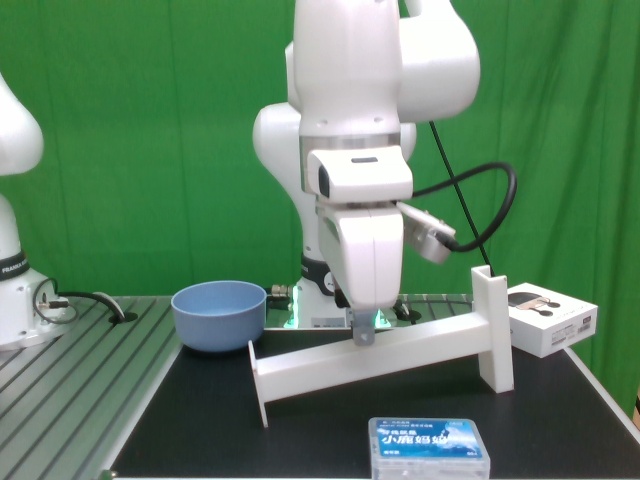} & \includegraphics[width=.244\textwidth]{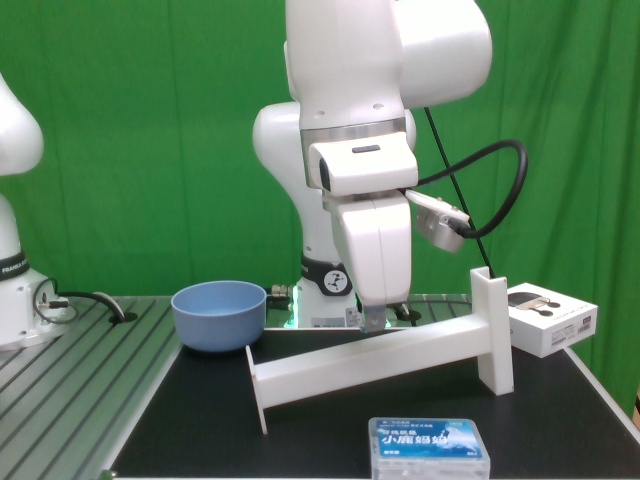} & \includegraphics[width=.244\textwidth]{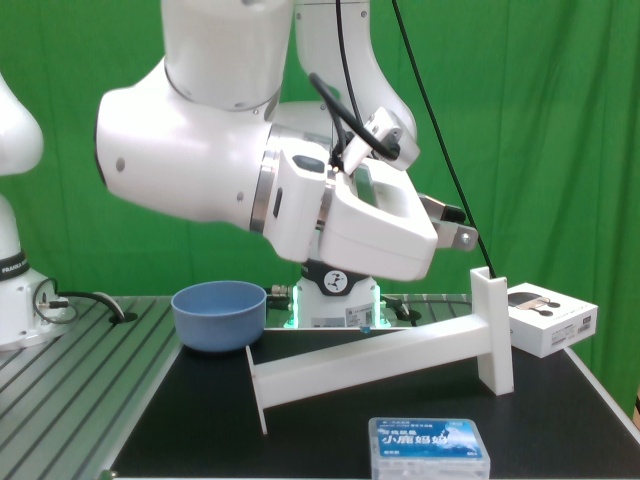} \\[11pt]
\multicolumn{4}{@{}l@{}}{\textbf{(b) Stand flipping}\quad W-WAM\quad\textcolor{PineGreen}{Completed}} \\[3pt]
\includegraphics[width=.244\textwidth]{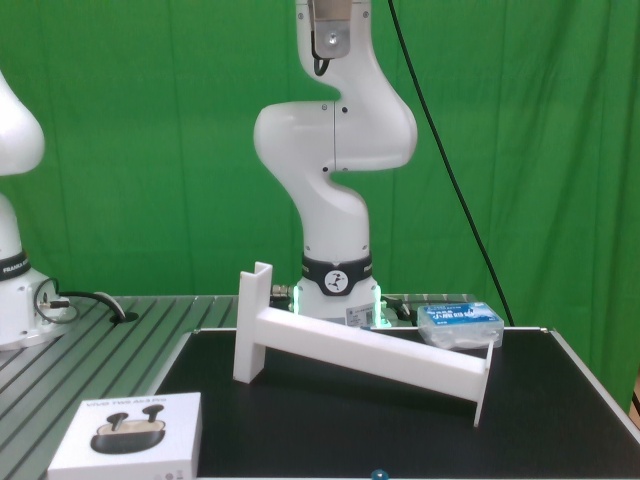} & \includegraphics[width=.244\textwidth]{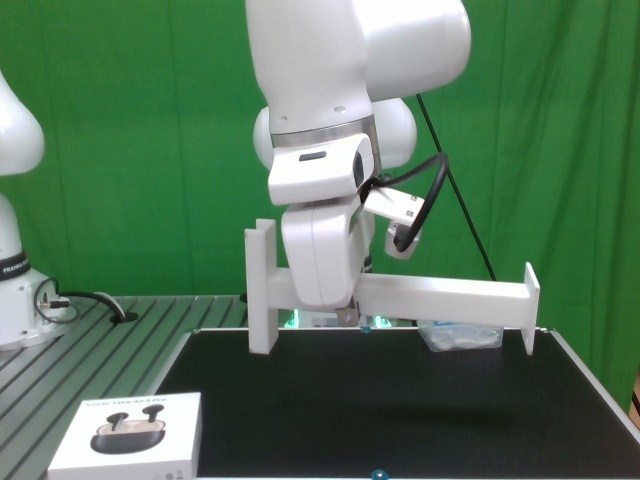} & \includegraphics[width=.244\textwidth]{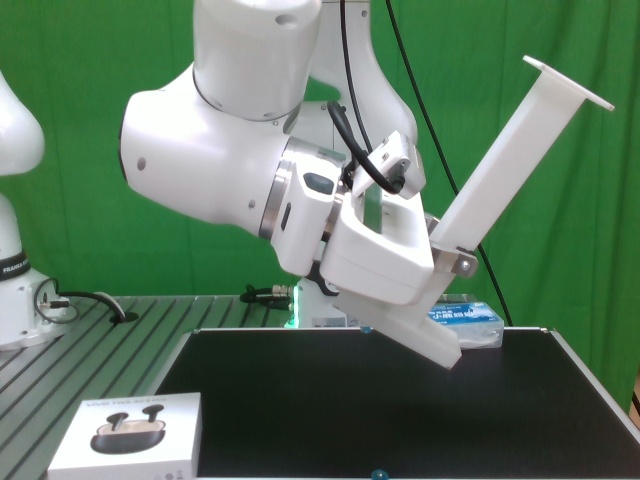} & \includegraphics[width=.244\textwidth]{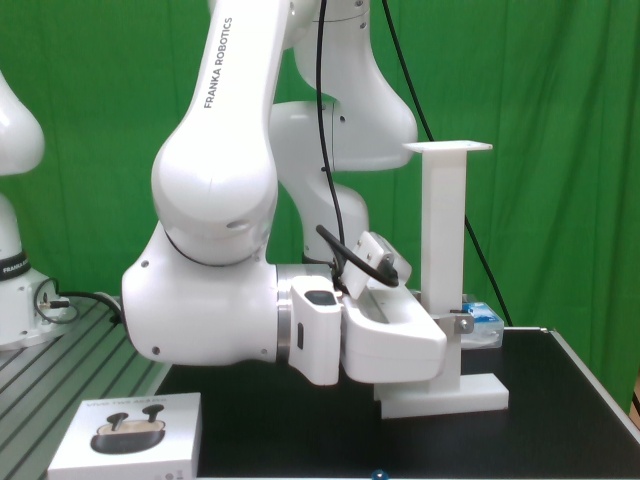} \\[11pt]
\end{tabular}\par
\normalfont\normalsize\caption{Irrelevant objects in the workspace. (a) Q-VLA lifts a bowl while the produce remains on the table. W-WAM transfers the carrot and banana into the basket. (b) In separate layouts, Q-VLA approaches the stand without lifting it, while W-WAM lifts the stand and sets it upright.}\label{supp:fig-irrelevant}
\par\endgroup\medskip

\clearpage
\subsubsection{Visually similar distractors}
\begingroup\captionsetup{hypcap=true,type=figure}\centering\normalsize\sffamily
\setlength{\tabcolsep}{1.4pt}
\renewcommand{\arraystretch}{1.25}
\begin{tabular}{@{}cccc@{}}
Frame 1 & Frame 2 & Frame 3 & Frame 4\\
\midrule
\multicolumn{4}{@{}l@{}}{\textbf{(a) Produce into basket}\quad Q-VLA\quad\textcolor{BrickRed}{No target pickup}} \\[3pt]
\includegraphics[width=.244\textwidth]{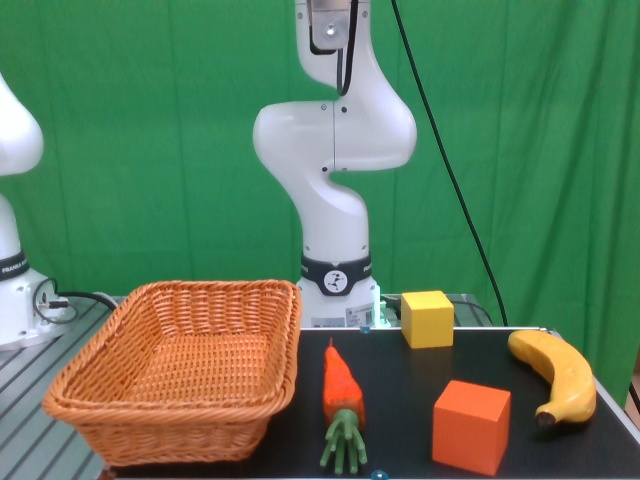} & \includegraphics[width=.244\textwidth]{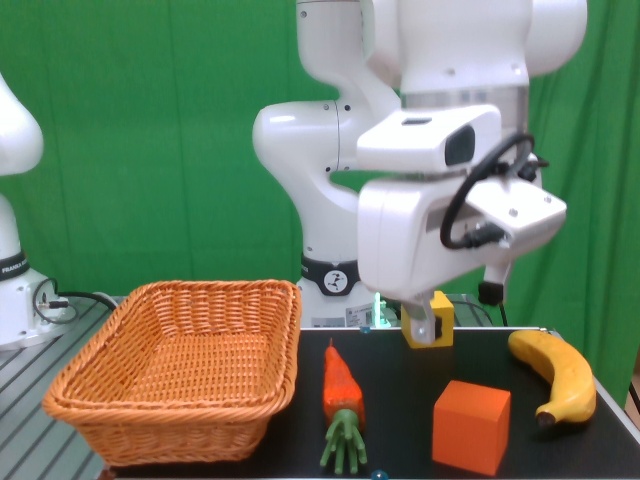} & \includegraphics[width=.244\textwidth]{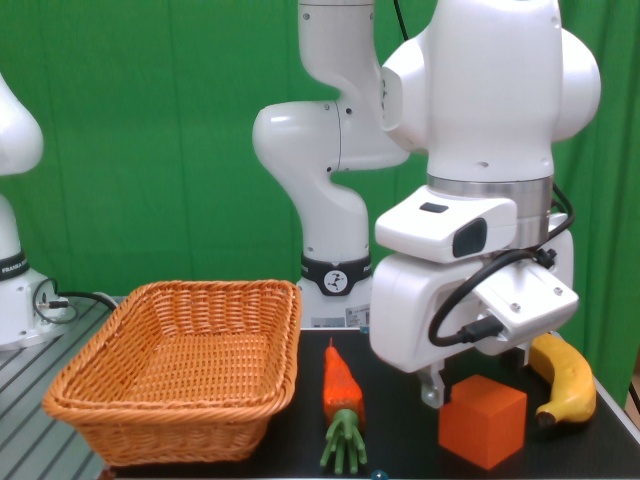} & \includegraphics[width=.244\textwidth]{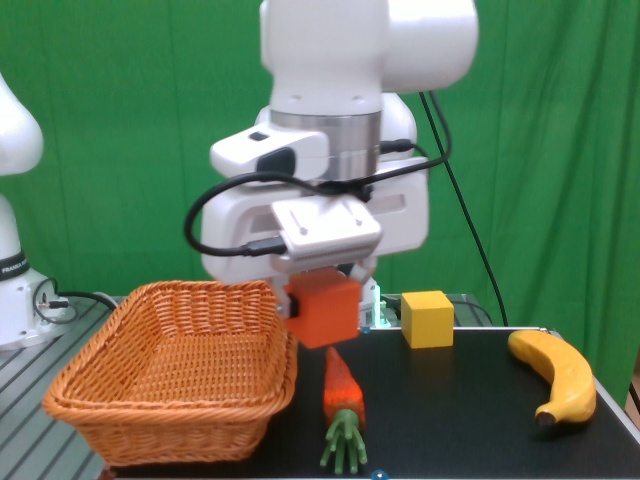} \\[11pt]
\multicolumn{4}{@{}l@{}}{\textbf{(a) Produce into basket}\quad W-WAM\quad\textcolor{BrickRed}{No target pickup}} \\[3pt]
\includegraphics[width=.244\textwidth]{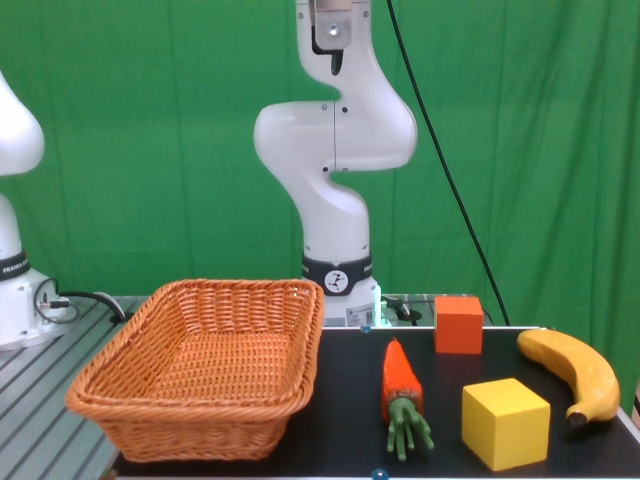} & \includegraphics[width=.244\textwidth]{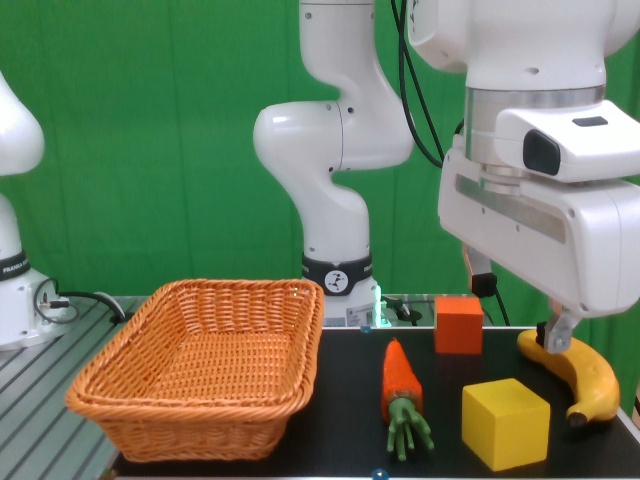} & \includegraphics[width=.244\textwidth]{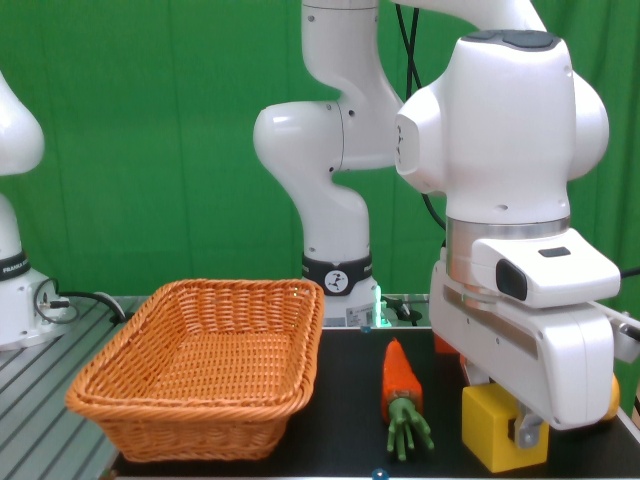} & \includegraphics[width=.244\textwidth]{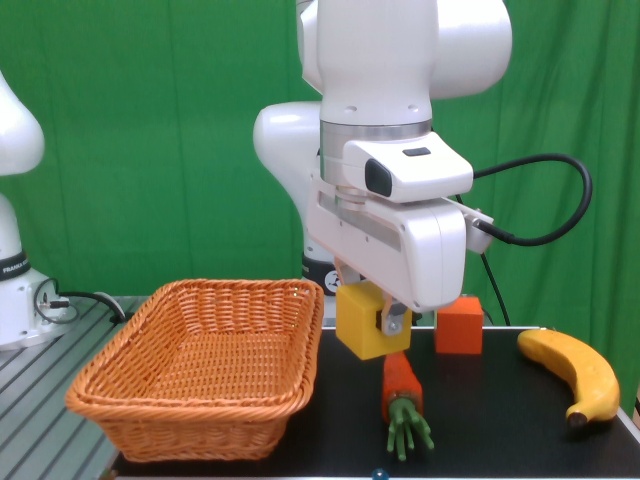} \\[11pt]
\multicolumn{4}{@{}l@{}}{\textbf{(b) Block stacking}\quad Q-VLA\quad\textcolor{BrickRed}{No target pickup}} \\[3pt]
\includegraphics[width=.244\textwidth]{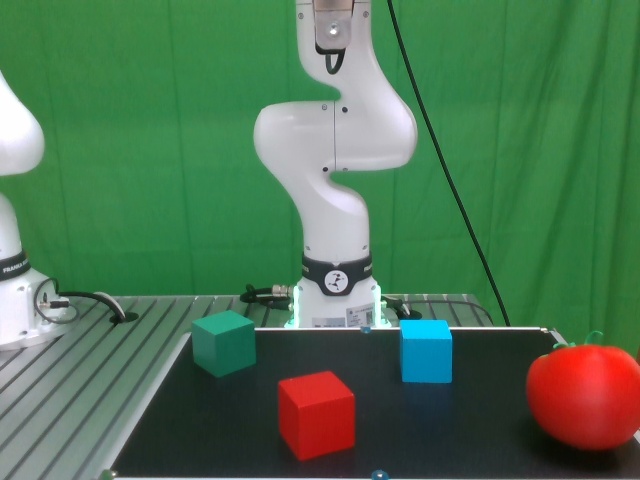} & \includegraphics[width=.244\textwidth]{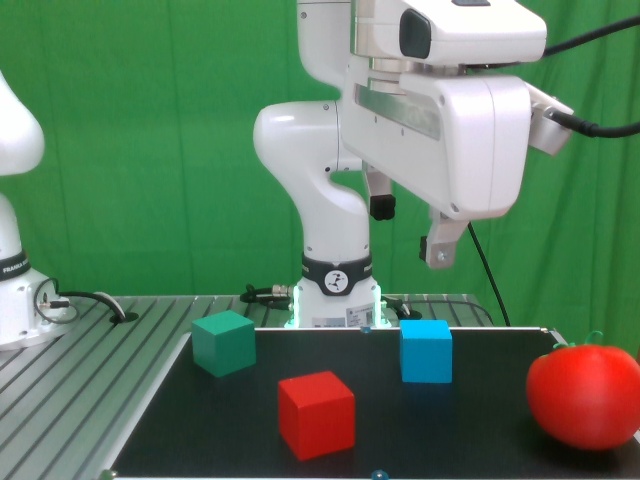} & \includegraphics[width=.244\textwidth]{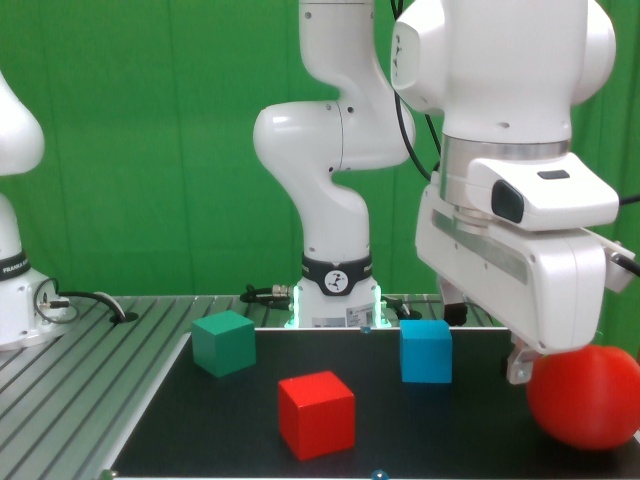} & \includegraphics[width=.244\textwidth]{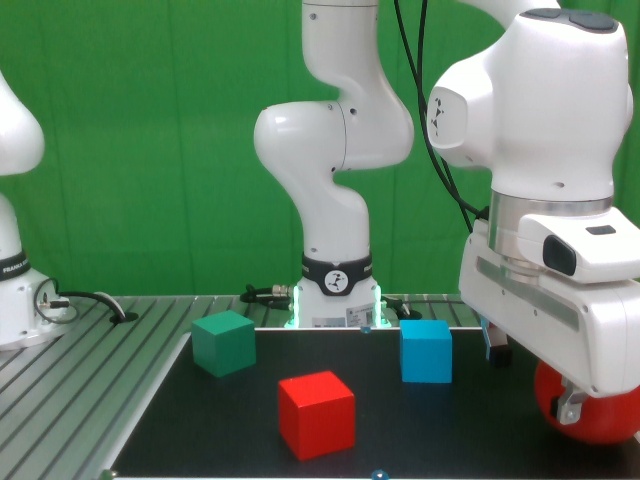} \\[11pt]
\multicolumn{4}{@{}l@{}}{\textbf{(b) Block stacking}\quad W-WAM\quad\textcolor{PineGreen}{Completed}} \\[3pt]
\includegraphics[width=.244\textwidth]{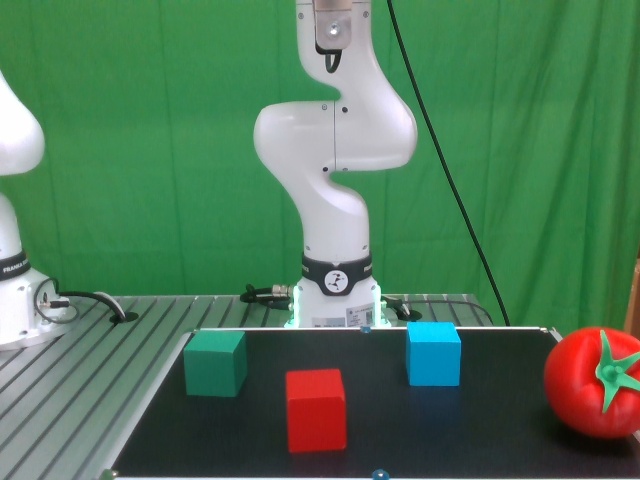} & \includegraphics[width=.244\textwidth]{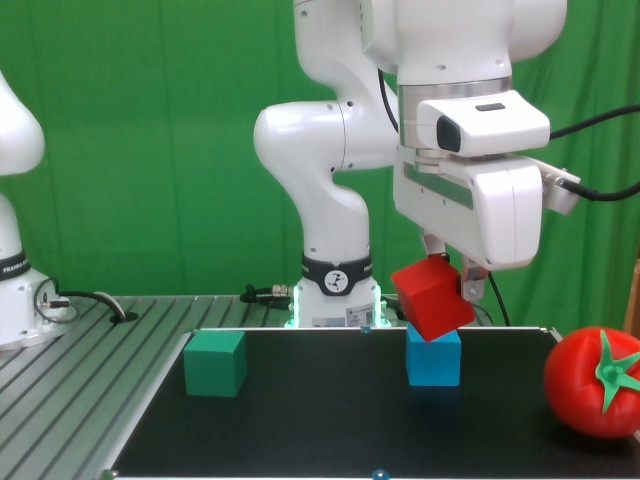} & \includegraphics[width=.244\textwidth]{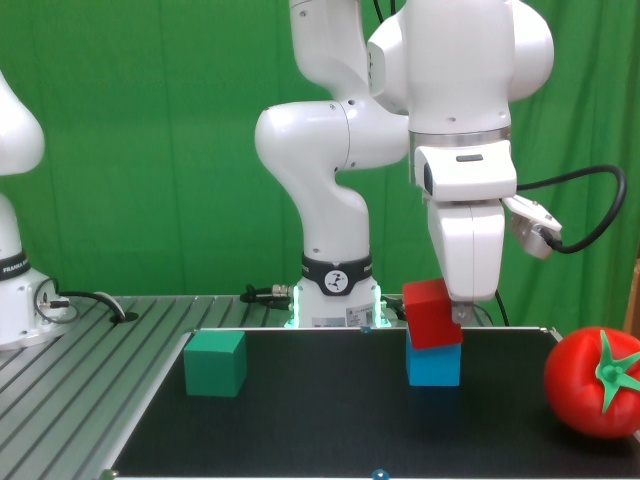} & \includegraphics[width=.244\textwidth]{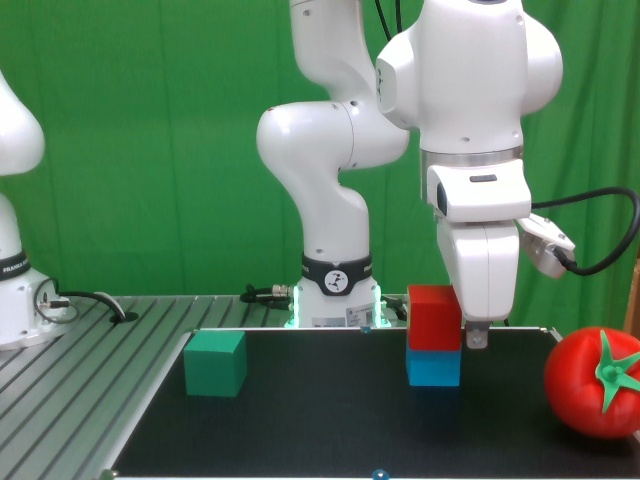} \\[11pt]
\end{tabular}\par
\normalfont\normalsize\caption{Objects sharing a target color. (a) Q-VLA lifts an orange block and W-WAM lifts a yellow block. The carrot and banana remain on the table. (b) Q-VLA reaches toward the tomato. W-WAM lifts the red block and places it on the blue block.}\label{supp:fig-selection}
\par\endgroup\medskip

\clearpage
\subsubsection{Task-related distractors}
\begingroup\captionsetup{hypcap=true,type=figure}\centering\normalsize\sffamily
\setlength{\tabcolsep}{1.4pt}
\renewcommand{\arraystretch}{1.25}
\begin{tabular}{@{}cccc@{}}
Frame 1 & Frame 2 & Frame 3 & Frame 4\\
\midrule
\multicolumn{4}{@{}l@{}}{\textbf{(a) Produce into basket}\quad Q-VLA\quad\textcolor{BrickRed}{No target pickup}} \\[3pt]
\includegraphics[width=.244\textwidth]{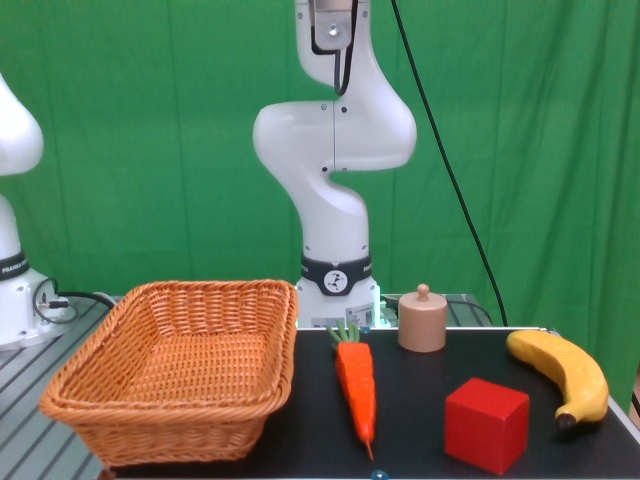} & \includegraphics[width=.244\textwidth]{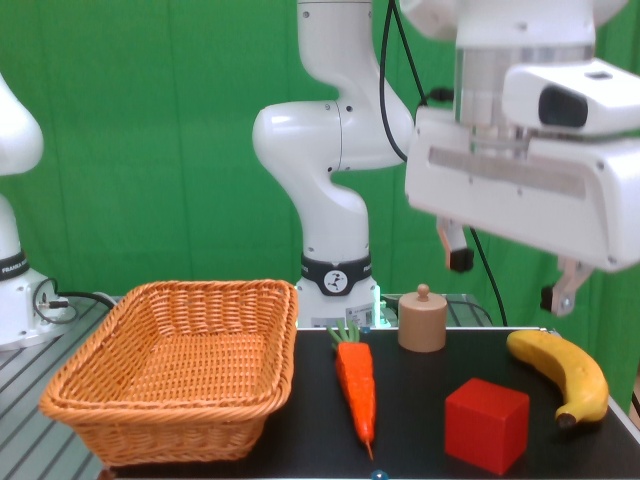} & \includegraphics[width=.244\textwidth]{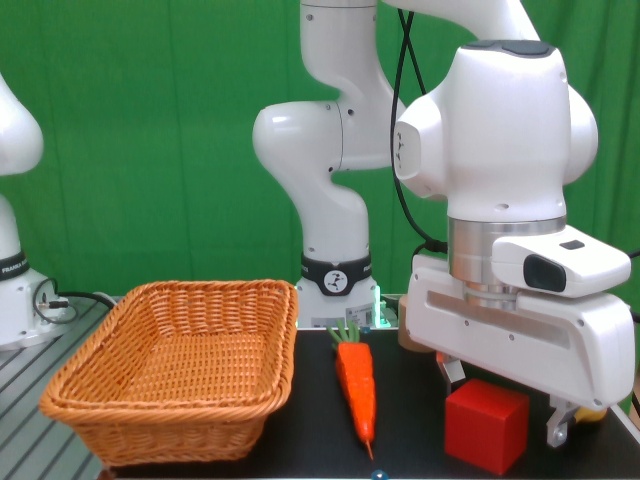} & \includegraphics[width=.244\textwidth]{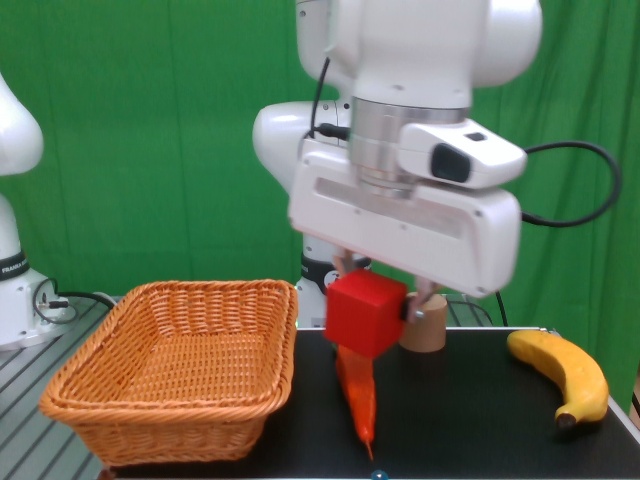} \\[11pt]
\multicolumn{4}{@{}l@{}}{\textbf{(a) Produce into basket}\quad W-WAM\quad\textcolor{BrickRed}{No target pickup}} \\[3pt]
\includegraphics[width=.244\textwidth]{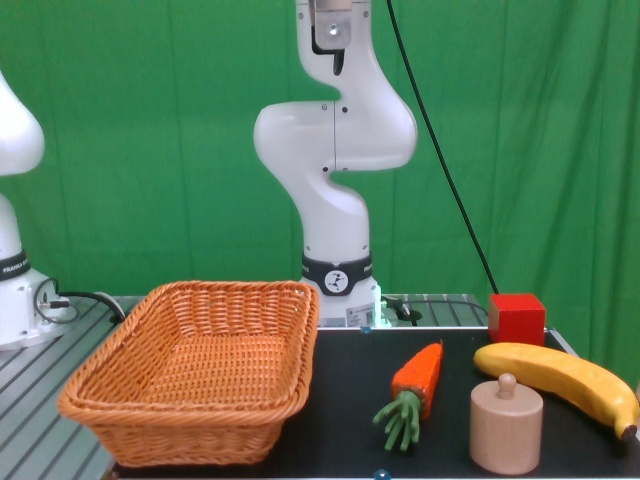} & \includegraphics[width=.244\textwidth]{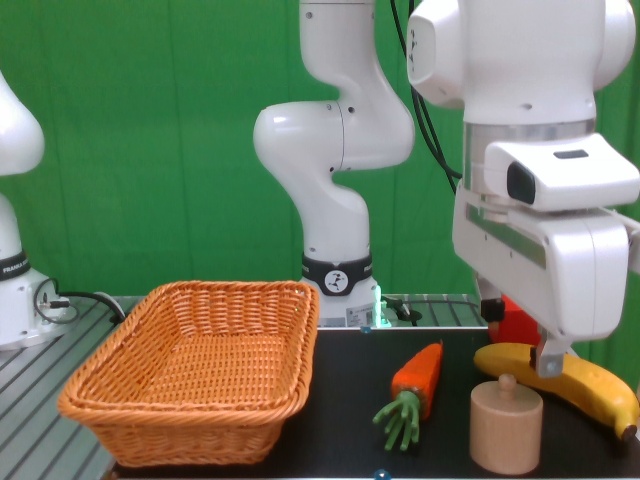} & \includegraphics[width=.244\textwidth]{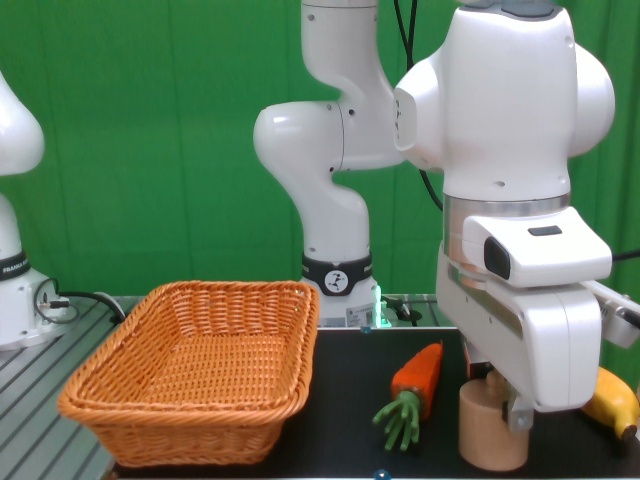} & \includegraphics[width=.244\textwidth]{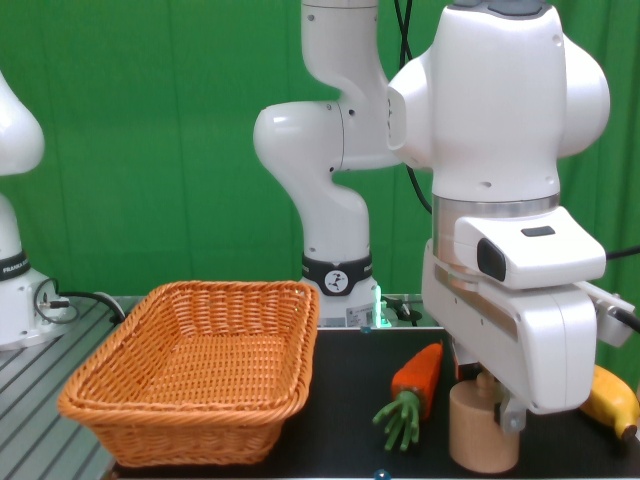} \\[11pt]
\multicolumn{4}{@{}l@{}}{\textbf{(b) Stand flipping}\quad Q-VLA\quad\textcolor{BrickRed}{No target pickup}} \\[3pt]
\includegraphics[width=.244\textwidth]{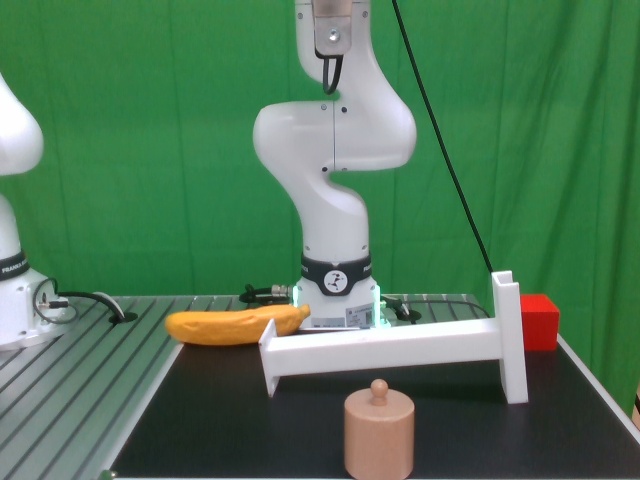} & \includegraphics[width=.244\textwidth]{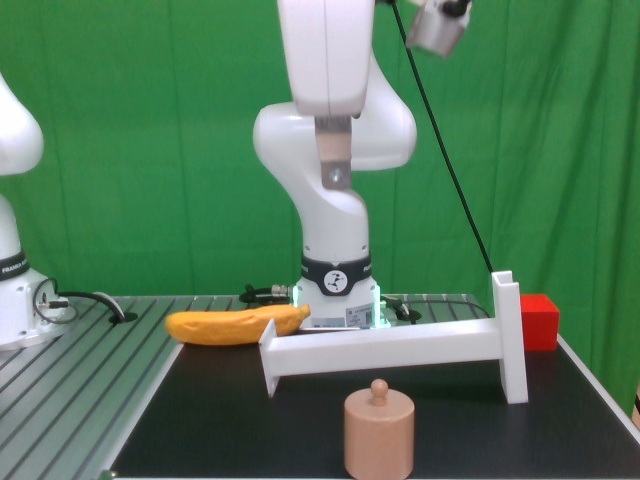} & \includegraphics[width=.244\textwidth]{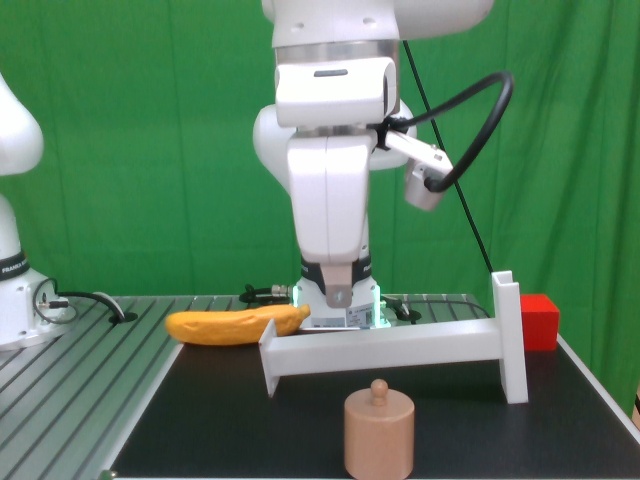} & \includegraphics[width=.244\textwidth]{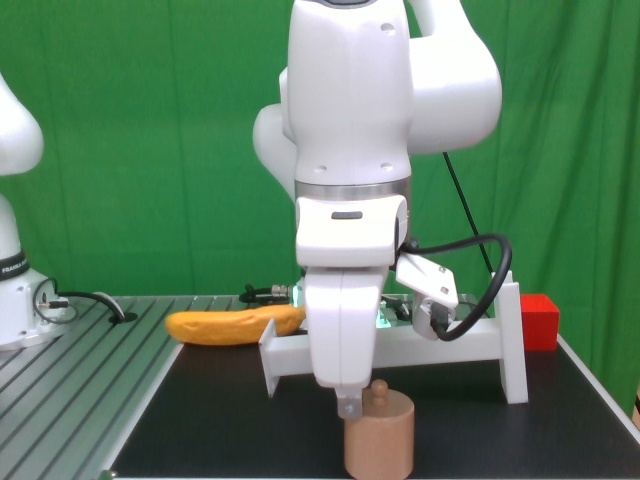} \\[11pt]
\multicolumn{4}{@{}l@{}}{\textbf{(b) Stand flipping}\quad W-WAM\quad\textcolor{BrickRed}{No target pickup}} \\[3pt]
\includegraphics[width=.244\textwidth]{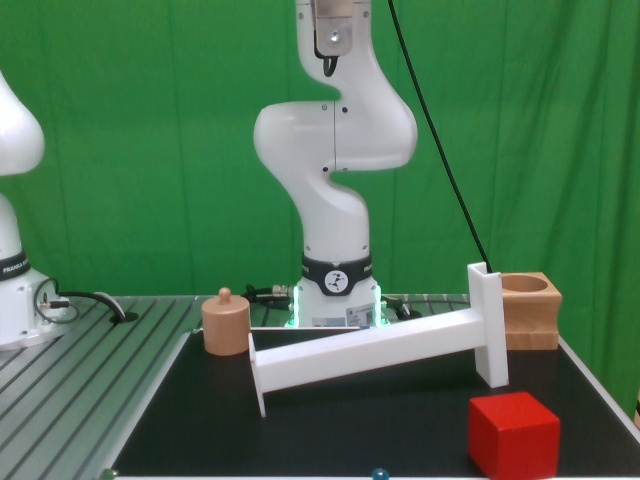} & \includegraphics[width=.244\textwidth]{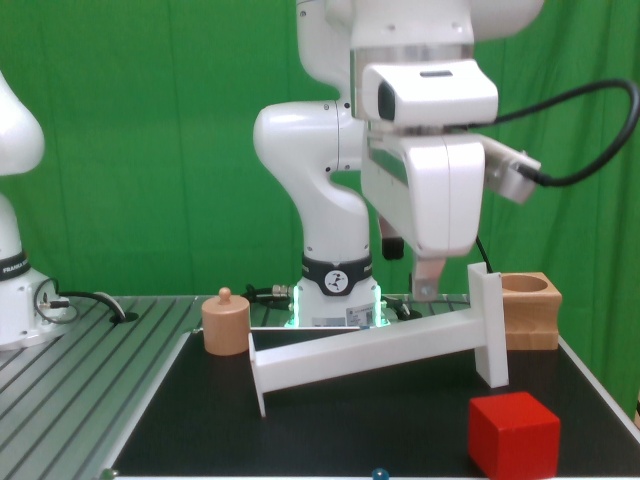} & \includegraphics[width=.244\textwidth]{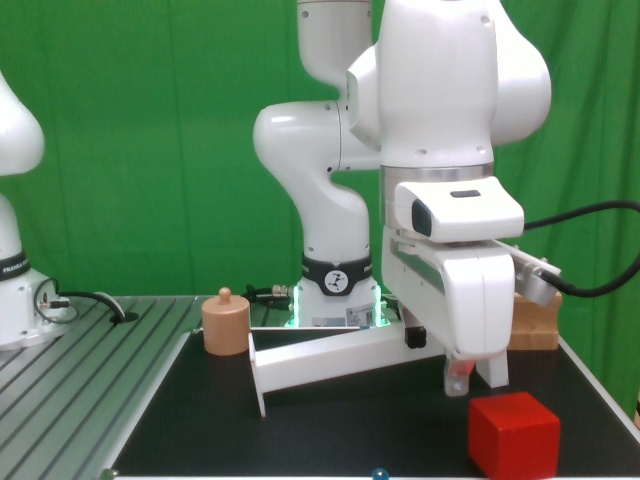} & \includegraphics[width=.244\textwidth]{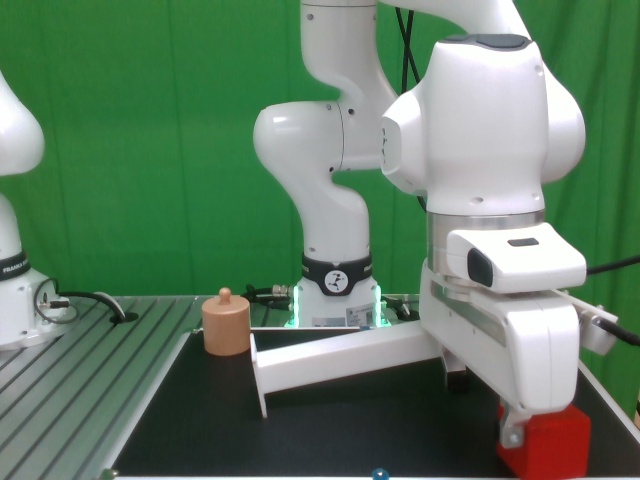} \\[11pt]
\end{tabular}\par
\normalfont\normalsize\caption{Distractors from other trained tasks. (a) Q-VLA lifts the red stacking block. W-WAM closes its gripper around the insertion cylinder. Neither lifts the produce. (b) Q-VLA approaches the cylinder and W-WAM approaches the red block while the stand remains on the table.}\label{supp:fig-related}
\par\endgroup\medskip

\clearpage
\subsubsection{Successful trials under three distractor conditions}
\begingroup\captionsetup{hypcap=true,type=figure}\centering\sffamily
\setlength{\tabcolsep}{1.3pt}
\begin{tabular}{@{}lcccc@{}}
& Frame 1 & Frame 2 & Frame 3 & Frame 4 \\
\midrule
\multicolumn{5}{@{}l@{}}{\textbf{(a) Irrelevant distractors}} \\[3pt]
\raisebox{34pt}{Q-VLA} & \includegraphics[width=.204\textwidth]{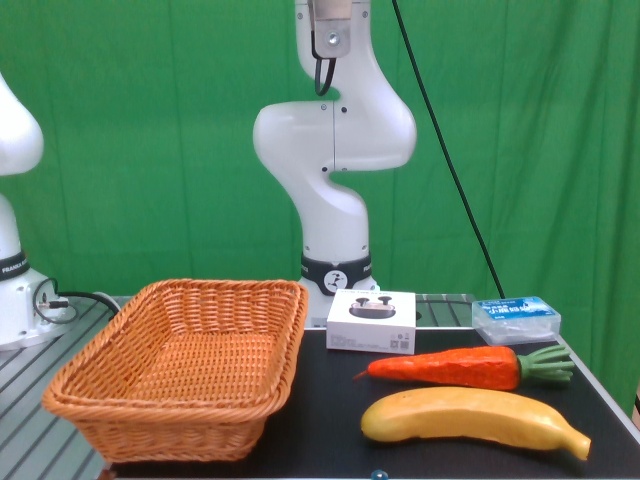} & \includegraphics[width=.204\textwidth]{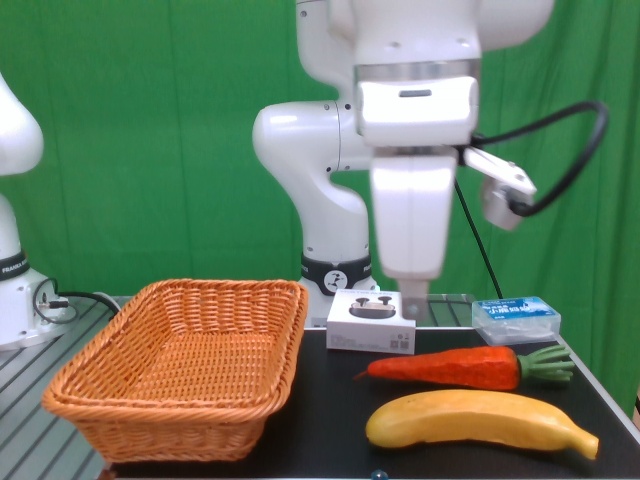} & \includegraphics[width=.204\textwidth]{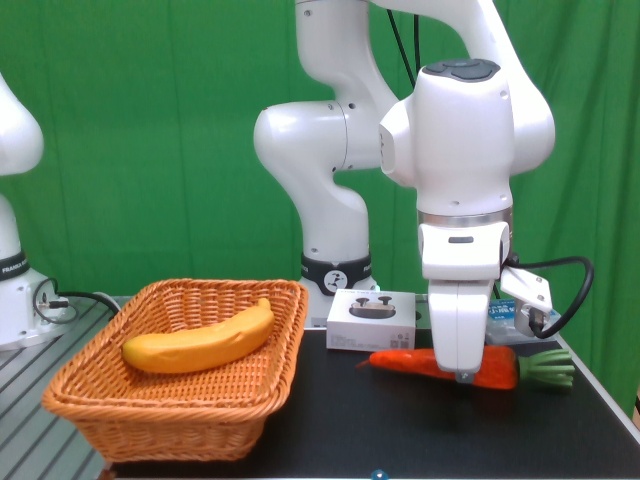} & \includegraphics[width=.204\textwidth]{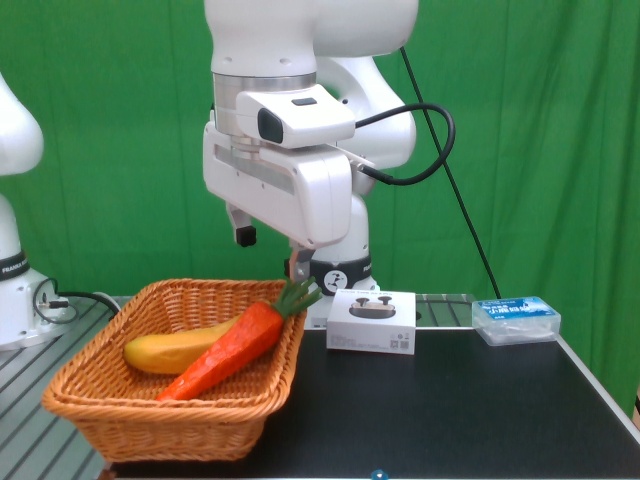} \\[2pt]
\raisebox{34pt}{W-WAM} & \includegraphics[width=.204\textwidth]{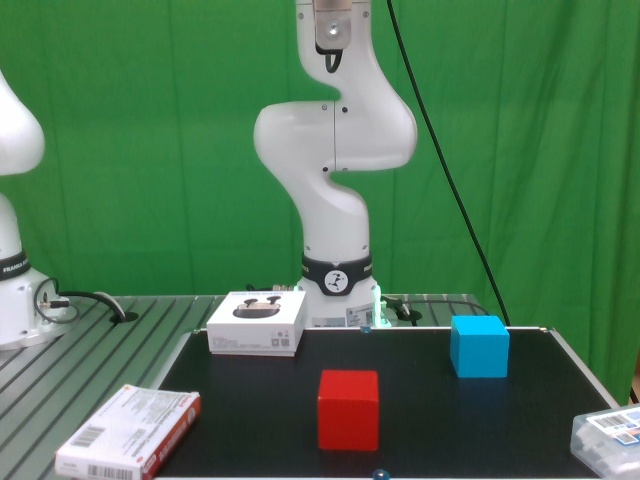} & \includegraphics[width=.204\textwidth]{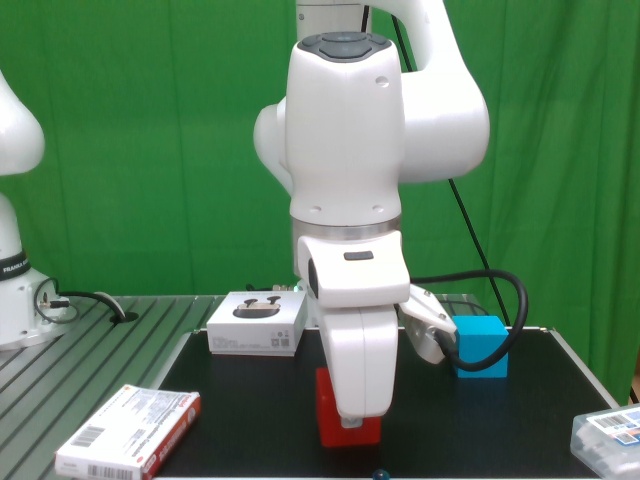} & \includegraphics[width=.204\textwidth]{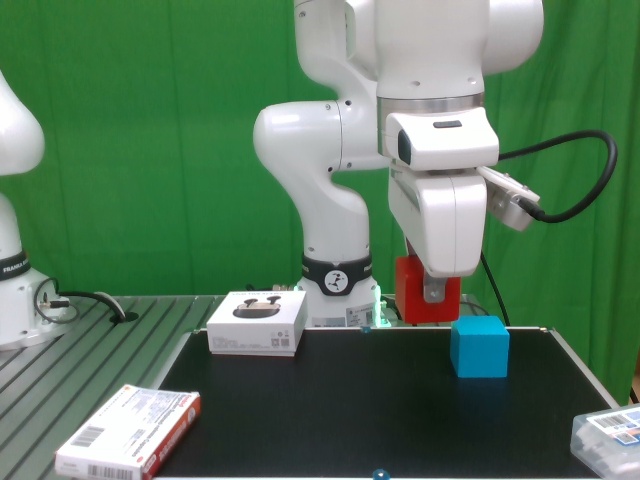} & \includegraphics[width=.204\textwidth]{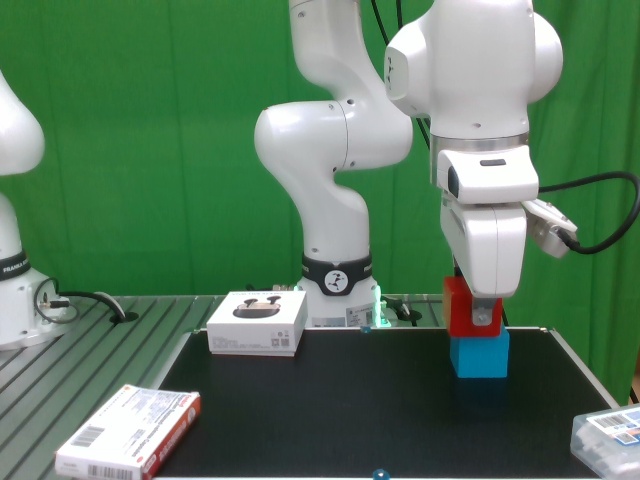} \\[6pt]
\multicolumn{5}{@{}l@{}}{\textbf{(b) Visually similar distractors}} \\[3pt]
\raisebox{34pt}{Q-VLA} & \includegraphics[width=.204\textwidth]{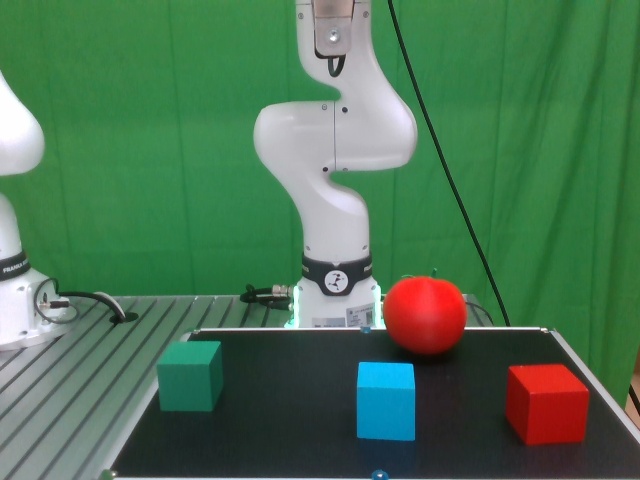} & \includegraphics[width=.204\textwidth]{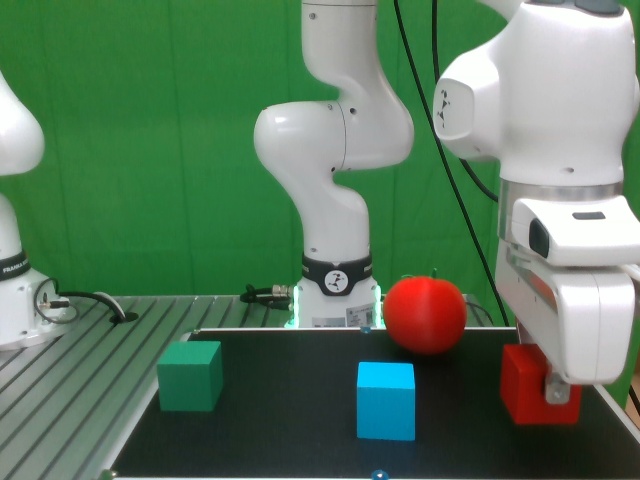} & \includegraphics[width=.204\textwidth]{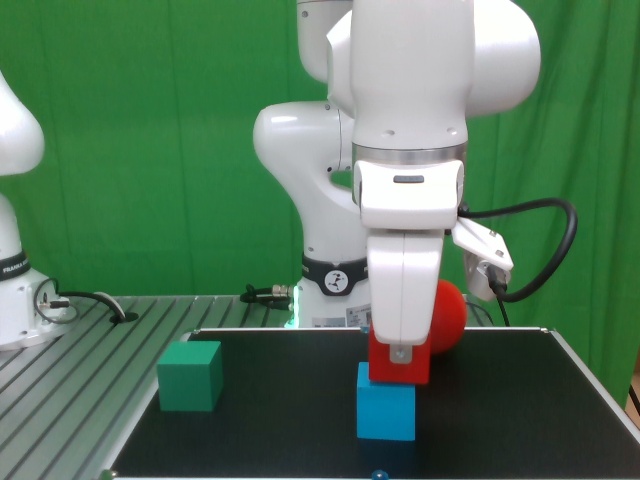} & \includegraphics[width=.204\textwidth]{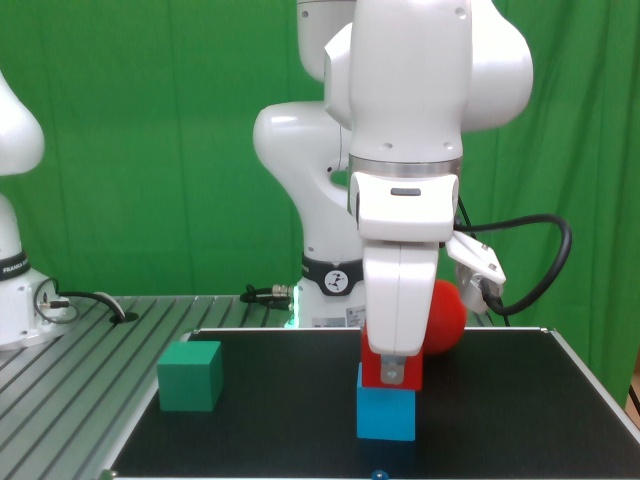} \\[2pt]
\raisebox{34pt}{W-WAM} & \includegraphics[width=.204\textwidth]{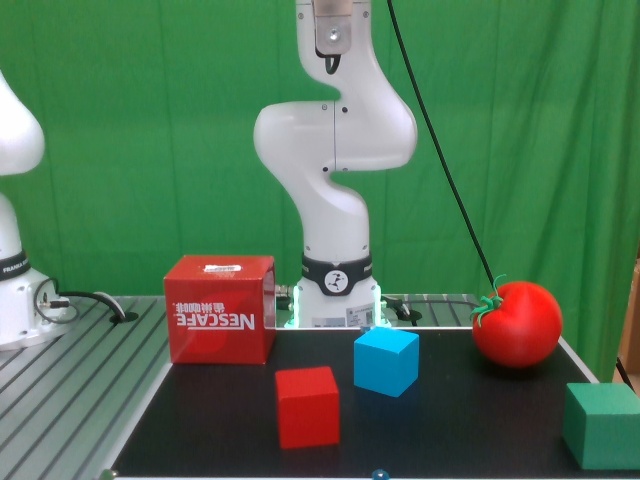} & \includegraphics[width=.204\textwidth]{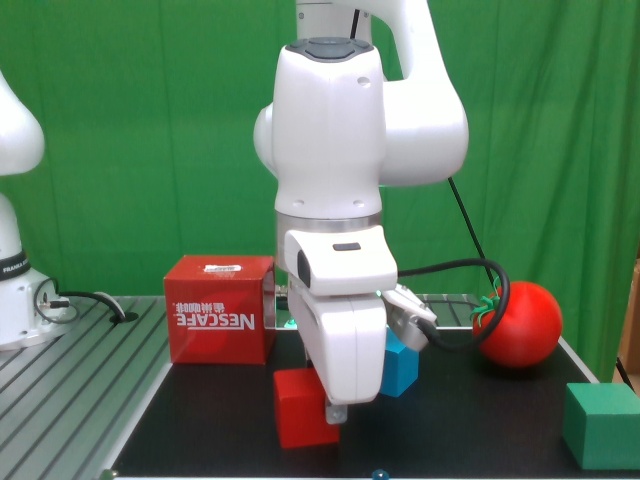} & \includegraphics[width=.204\textwidth]{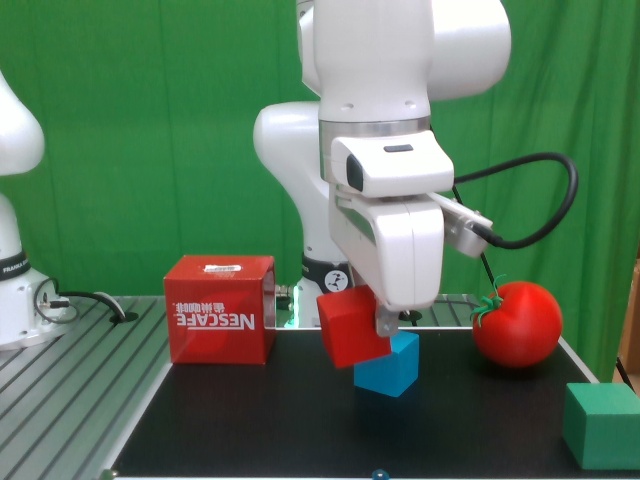} & \includegraphics[width=.204\textwidth]{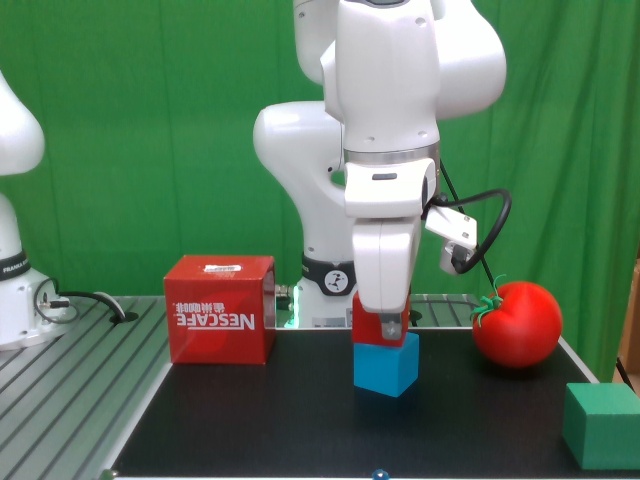} \\[6pt]
\multicolumn{5}{@{}l@{}}{\textbf{(c) Task-related distractors}} \\[3pt]
\raisebox{34pt}{Q-VLA} & \includegraphics[width=.204\textwidth]{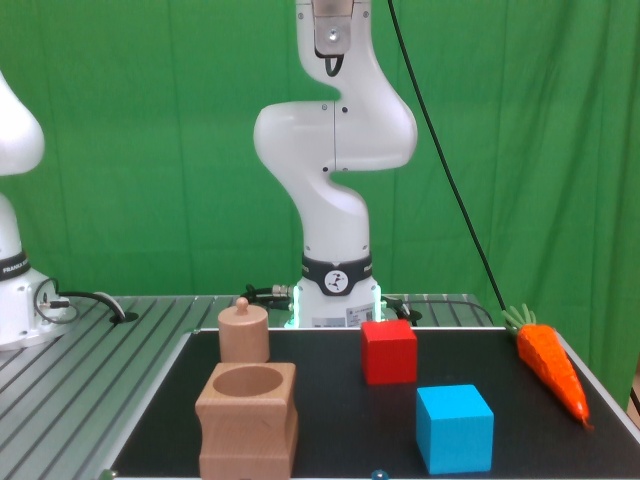} & \includegraphics[width=.204\textwidth]{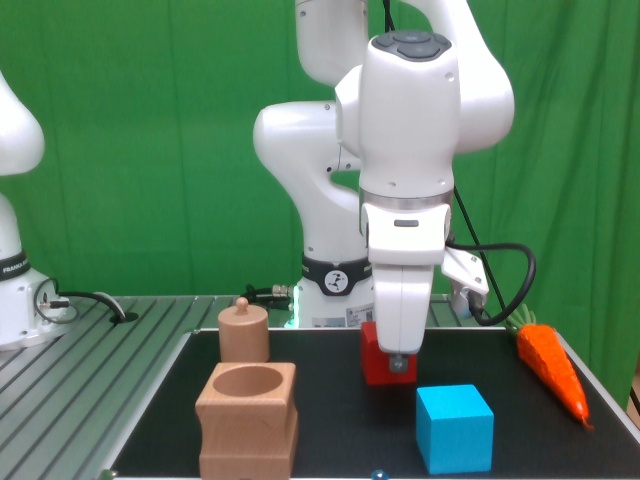} & \includegraphics[width=.204\textwidth]{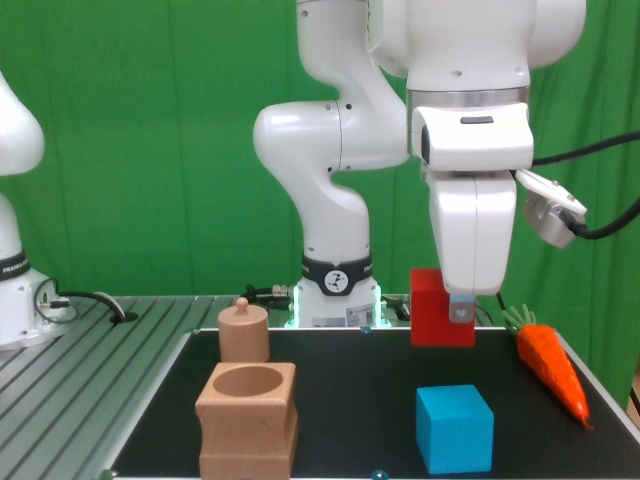} & \includegraphics[width=.204\textwidth]{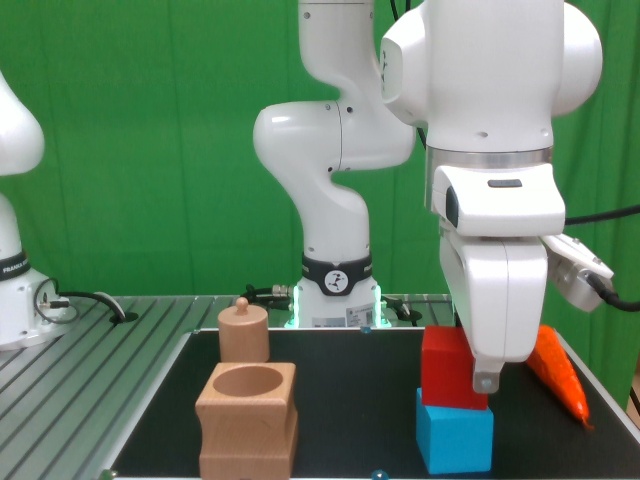} \\[2pt]
\raisebox{34pt}{W-WAM} & \includegraphics[width=.204\textwidth]{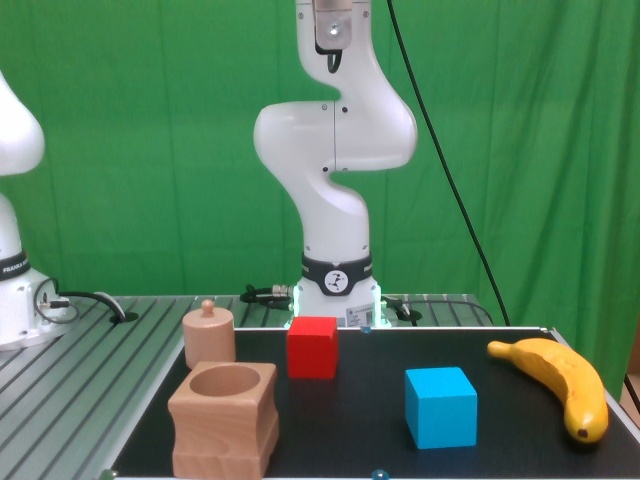} & \includegraphics[width=.204\textwidth]{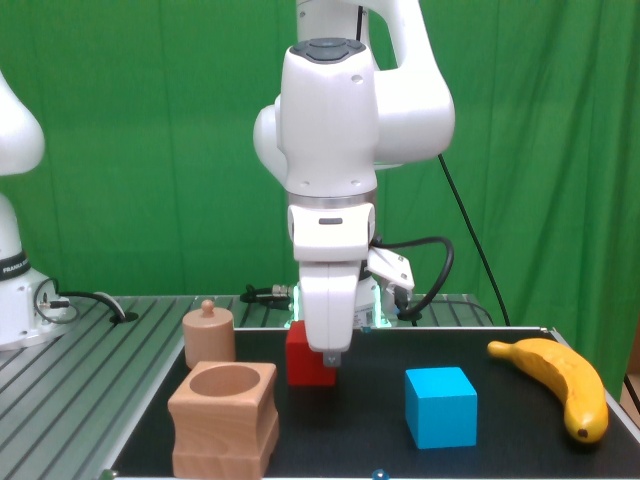} & \includegraphics[width=.204\textwidth]{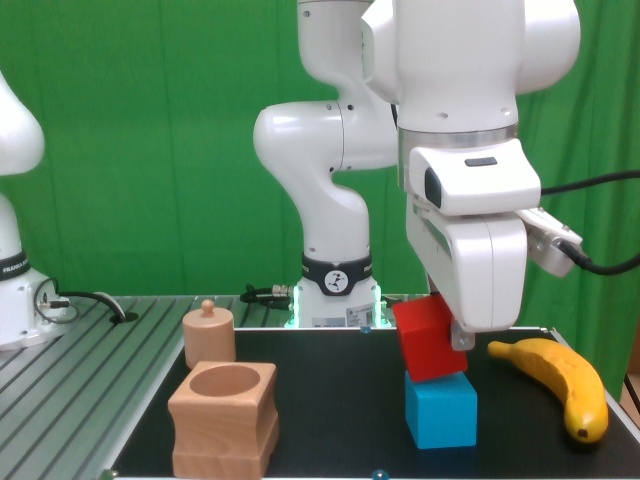} & \includegraphics[width=.204\textwidth]{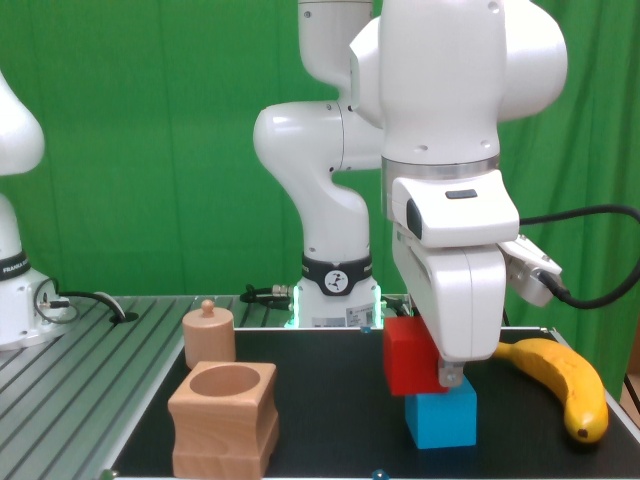} \\[6pt]
\end{tabular}\par
\normalfont\normalsize\caption{Successful trials with distractors. (a) Q-VLA puts both items in the basket and W-WAM stacks the blocks. (b) Both stack the blocks among similarly colored objects. The trials in (a) and (b) use independent layouts. (c) Both complete the stack in the same designated layout, with a carrot or banana nearby.}\label{supp:fig-successful-distractors}
\par\endgroup\medskip

\clearpage
\section{Full simulation task results}
\label{supp:fullresults}
\pairedtext{We report all standard LIBERO, RoboTwin, and RoboCasa tasks in Tables~\ref{supp:table-libero}, \ref{supp:table-robotwin}, and~\ref{supp:table-robocasa}. The Plus and Pro task tables pool perturbations within each task (Tables~\ref{supp:table-plus-tasks} and~\ref{supp:table-pro-tasks}).}{The category tables pool trials across tasks within each perturbation category (Tables~\ref{supp:table-plus-perturbations} and~\ref{supp:table-pro-perturbations}). In the Plus and Pro tables, bold indicates the highest rate when models differ.}

\begingroup\small
\setlength{\tabcolsep}{5pt}
\centering
\captionof{table}{All 40 standard LIBERO tasks. Each model is evaluated on 50 initial states per task. Entries give the number of successful trials. Bold marks the highest count for each task, including ties. Task IDs are zero-based within each suite.}\label{supp:table-libero}
\renewcommand{\arraystretch}{1.10}\begin{tabular}{@{}lrrrr@{}}
\toprule
Task & W-WAM & Q-VLA & Q-VLA (F30) & Q-VLA (L30) \\
\midrule
Spatial 0 & \textbf{50} & 49 & \textbf{50} & \textbf{50} \\
Spatial 1 & \textbf{49} & \textbf{49} & \textbf{49} & 48 \\
Spatial 2 & 48 & \textbf{50} & 48 & 48 \\
Spatial 3 & 49 & 49 & 45 & \textbf{50} \\
Spatial 4 & \textbf{47} & \textbf{47} & 40 & 44 \\
Spatial 5 & 46 & \textbf{47} & 46 & 45 \\
Spatial 6 & \textbf{50} & 49 & 49 & 49 \\
Spatial 7 & \textbf{49} & 48 & 48 & 47 \\
Spatial 8 & 49 & \textbf{50} & 47 & 46 \\
Spatial 9 & \textbf{50} & \textbf{50} & 46 & 49 \\
\addlinespace[3pt]
Object 0 & \textbf{50} & 49 & 48 & 48 \\
Object 1 & \textbf{50} & \textbf{50} & \textbf{50} & 49 \\
Object 2 & 49 & \textbf{50} & \textbf{50} & \textbf{50} \\
Object 3 & \textbf{50} & 47 & 47 & \textbf{50} \\
Object 4 & \textbf{50} & \textbf{50} & 49 & 48 \\
Object 5 & 49 & \textbf{50} & 47 & 49 \\
Object 6 & \textbf{50} & \textbf{50} & 49 & 49 \\
Object 7 & \textbf{50} & 49 & 46 & \textbf{50} \\
Object 8 & \textbf{50} & \textbf{50} & \textbf{50} & 49 \\
Object 9 & 49 & \textbf{50} & \textbf{50} & \textbf{50} \\
\addlinespace[3pt]
Goal 0 & \textbf{50} & \textbf{50} & 47 & \textbf{50} \\
Goal 1 & \textbf{49} & 48 & \textbf{49} & \textbf{49} \\
Goal 2 & \textbf{47} & \textbf{47} & 44 & 43 \\
Goal 3 & 42 & \textbf{50} & 47 & 47 \\
Goal 4 & \textbf{50} & 49 & 48 & 49 \\
Goal 5 & 49 & \textbf{50} & \textbf{50} & \textbf{50} \\
Goal 6 & 48 & 46 & \textbf{50} & 49 \\
Goal 7 & \textbf{50} & \textbf{50} & \textbf{50} & \textbf{50} \\
Goal 8 & \textbf{50} & 47 & 48 & 47 \\
Goal 9 & 48 & \textbf{49} & 43 & 47 \\
\addlinespace[3pt]
Long 0 & 46 & \textbf{47} & 39 & 46 \\
Long 1 & 49 & \textbf{50} & 44 & 48 \\
Long 2 & \textbf{48} & 47 & 44 & 45 \\
Long 3 & 49 & \textbf{50} & 49 & \textbf{50} \\
Long 4 & \textbf{44} & 37 & 36 & 38 \\
Long 5 & \textbf{50} & 47 & 49 & 47 \\
Long 6 & \textbf{46} & 44 & 43 & 43 \\
Long 7 & \textbf{49} & \textbf{49} & 36 & 47 \\
Long 8 & \textbf{48} & 39 & 21 & 41 \\
Long 9 & \textbf{50} & 46 & 44 & 45 \\
\midrule
Average (\%) & 97.30 & 96.25 & 91.75 & 94.95 \\
\bottomrule
\end{tabular}\par\endgroup
\clearpage
\begingroup\small
\setlength{\tabcolsep}{5pt}
\renewcommand{\arraystretch}{0.97}
\centering
\captionsetup{position=top}
\captionof{table}{All 50 RoboTwin tasks. Entries are successes out of 100 episodes per model and condition. W and Q denote W-WAM and Q-VLA. F and L denote Q-VLA (F30) and Q-VLA (L30). Bold marks the highest count within each condition for each task, including ties.}\label{supp:table-robotwin}
\begin{tabular*}{\textwidth}{@{\extracolsep{\fill}}lrrrr|rrrr@{}}
\toprule
Task & Clean W & Clean Q & Clean F & Clean L & Rand. W & Rand. Q & Rand. F & Rand. L \\
\midrule
adjust\_bottle & \textbf{100} & \textbf{100} & \textbf{100} & \textbf{100} & 99 & \textbf{100} & \textbf{100} & 99 \\
beat\_block\_hammer & \textbf{97} & 94 & 95 & 96 & 96 & \textbf{97} & 96 & 95 \\
blocks\_ranking\_rgb & \textbf{100} & 98 & 99 & 98 & \textbf{100} & 99 & 97 & 96 \\
blocks\_ranking\_size & \textbf{93} & 84 & 81 & 85 & \textbf{91} & 88 & 86 & 90 \\
click\_alarmclock & \textbf{100} & \textbf{100} & \textbf{100} & \textbf{100} & \textbf{100} & \textbf{100} & \textbf{100} & 99 \\
click\_bell & \textbf{100} & 99 & \textbf{100} & \textbf{100} & \textbf{100} & \textbf{100} & \textbf{100} & \textbf{100} \\
dump\_bin\_bigbin & 95 & 95 & \textbf{96} & \textbf{96} & \textbf{94} & 86 & 91 & 92 \\
grab\_roller & \textbf{100} & \textbf{100} & \textbf{100} & \textbf{100} & \textbf{100} & \textbf{100} & \textbf{100} & \textbf{100} \\
handover\_block & \textbf{90} & 84 & 88 & \textbf{90} & \textbf{86} & 77 & 80 & 75 \\
handover\_mic & 98 & \textbf{100} & \textbf{100} & \textbf{100} & \textbf{100} & \textbf{100} & \textbf{100} & 98 \\
hanging\_mug & \textbf{50} & 31 & 43 & 36 & \textbf{56} & 27 & 40 & 42 \\
lift\_pot & \textbf{100} & \textbf{100} & \textbf{100} & \textbf{100} & 99 & \textbf{100} & \textbf{100} & \textbf{100} \\
move\_can\_pot & 88 & 87 & \textbf{92} & 91 & \textbf{98} & 89 & 95 & 92 \\
move\_pillbottle\_pad & \textbf{99} & 97 & 97 & 91 & \textbf{99} & 98 & 95 & 97 \\
move\_playingcard\_away & \textbf{100} & 99 & \textbf{100} & \textbf{100} & \textbf{100} & 99 & \textbf{100} & 99 \\
move\_stapler\_pad & 89 & 78 & 79 & \textbf{95} & 79 & 74 & 80 & \textbf{88} \\
open\_laptop & \textbf{98} & \textbf{98} & \textbf{98} & 97 & \textbf{100} & \textbf{100} & 99 & \textbf{100} \\
open\_microwave & 63 & 67 & 73 & \textbf{82} & 71 & 86 & 87 & \textbf{89} \\
pick\_diverse\_bottles & \textbf{78} & 74 & 72 & 69 & \textbf{80} & 74 & 74 & 77 \\
pick\_dual\_bottles & \textbf{97} & 86 & 85 & 87 & 90 & \textbf{91} & 84 & 78 \\
place\_a2b\_left & \textbf{97} & 92 & 87 & 90 & \textbf{96} & 86 & 86 & 93 \\
place\_a2b\_right & \textbf{94} & 90 & 88 & 87 & \textbf{97} & 82 & 83 & 88 \\
place\_bread\_basket & \textbf{94} & 91 & \textbf{94} & 91 & 92 & 90 & 89 & \textbf{95} \\
place\_bread\_skillet & \textbf{94} & 90 & 92 & 91 & 93 & 84 & 90 & \textbf{95} \\
place\_burger\_fries & \textbf{99} & \textbf{99} & 98 & 98 & \textbf{99} & \textbf{99} & 98 & \textbf{99} \\
place\_can\_basket & 68 & 66 & \textbf{70} & 67 & \textbf{70} & 68 & 61 & 60 \\
place\_cans\_plasticbox & \textbf{99} & 98 & \textbf{99} & 98 & 96 & 98 & \textbf{99} & 98 \\
place\_container\_plate & \textbf{100} & 98 & 98 & 98 & \textbf{100} & 99 & 99 & 99 \\
place\_dual\_shoes & 90 & 90 & \textbf{94} & 83 & 86 & 88 & 87 & \textbf{91} \\
place\_empty\_cup & \textbf{100} & \textbf{100} & \textbf{100} & 99 & \textbf{100} & \textbf{100} & 99 & 97 \\
place\_fan & \textbf{95} & 86 & 89 & 89 & 93 & 91 & 93 & \textbf{96} \\
place\_mouse\_pad & 86 & 83 & 80 & \textbf{87} & \textbf{95} & 80 & 85 & 90 \\
place\_object\_basket & 87 & 86 & 89 & \textbf{91} & 81 & 85 & 85 & \textbf{89} \\
place\_object\_scale & \textbf{96} & 90 & 89 & 86 & \textbf{100} & 89 & 94 & 91 \\
place\_object\_stand & \textbf{98} & 92 & 91 & 94 & 95 & 91 & 90 & \textbf{99} \\
place\_phone\_stand & 98 & 95 & \textbf{100} & 96 & \textbf{98} & \textbf{98} & 97 & 97 \\
place\_shoe & 94 & 93 & \textbf{98} & 94 & 94 & 94 & \textbf{98} & 94 \\
press\_stapler & \textbf{89} & 78 & 78 & 77 & \textbf{97} & 72 & 81 & 74 \\
put\_bottles\_dustbin & 90 & \textbf{91} & 89 & 85 & 71 & 73 & \textbf{76} & 63 \\
put\_object\_cabinet & \textbf{96} & 90 & 94 & 91 & \textbf{94} & 86 & 92 & 88 \\
rotate\_qrcode & \textbf{90} & 75 & 59 & 72 & \textbf{81} & 74 & 62 & 62 \\
scan\_object & 89 & \textbf{90} & 89 & 88 & 90 & \textbf{93} & 90 & 88 \\
shake\_bottle & \textbf{100} & 98 & \textbf{100} & \textbf{100} & \textbf{100} & \textbf{100} & 99 & \textbf{100} \\
shake\_bottle\_horizontally & \textbf{100} & \textbf{100} & \textbf{100} & \textbf{100} & 99 & \textbf{100} & \textbf{100} & \textbf{100} \\
stack\_blocks\_three & \textbf{97} & 96 & 95 & 96 & \textbf{99} & 96 & 94 & 93 \\
stack\_blocks\_two & \textbf{100} & \textbf{100} & \textbf{100} & \textbf{100} & \textbf{100} & \textbf{100} & \textbf{100} & 99 \\
stack\_bowls\_three & \textbf{82} & 78 & 77 & 76 & 80 & \textbf{85} & 84 & 82 \\
stack\_bowls\_two & 92 & \textbf{96} & \textbf{96} & \textbf{96} & 96 & 95 & 97 & \textbf{99} \\
stamp\_seal & 84 & 85 & 87 & \textbf{88} & 89 & \textbf{95} & 88 & 90 \\
turn\_switch & 69 & \textbf{71} & 70 & 68 & 70 & 72 & \textbf{74} & \textbf{74} \\
\midrule
Average (\%) & 92.04 & 89.16 & 89.76 & 89.78 & 91.78 & 88.96 & 89.48 & 89.78 \\
\bottomrule
\end{tabular*}\par\endgroup
\clearpage
\begingroup\small
\centering
\setlength{\tabcolsep}{3pt}
\renewcommand{\arraystretch}{1.63}
\captionof{table}{Results on the 24 RoboCasa kitchen manipulation tasks in the main comparison (Table~\ref{tab:robocasa-main}). Entries count successful trials in three seen and two unseen kitchen styles, with ten trials per kitchen and held-out objects throughout. W denotes W-WAM and Q denotes Q-VLA. F30 and L30 denote the two shifted windows. Bold marks the highest count per task within each group, including ties.}\label{supp:table-robocasa}
\begin{tabular*}{\textwidth}{@{\extracolsep{\fill}}lrrrr@{\hspace{1.3em}}rrrr@{\hspace{1.3em}}rrrr@{}}
\toprule
& \multicolumn{4}{c}{Seen styles (30)} & \multicolumn{4}{c}{Unseen styles (20)} & \multicolumn{4}{c}{Overall (50)} \\
\cmidrule(lr){2-5}\cmidrule(lr){6-9}\cmidrule(l){10-13}
Task & W & Q & F30 & L30 & W & Q & F30 & L30 & W & Q & F30 & L30 \\
\midrule
PnPCounterToCab & \textbf{14} & 5 & 5 & 6 & \textbf{16} & 6 & 6 & 5 & \textbf{30} & 11 & 11 & 11 \\
PnPCabToCounter & 2 & 3 & 3 & \textbf{4} & 4 & 3 & 3 & \textbf{5} & 6 & 6 & 6 & \textbf{9} \\
PnPCounterToSink & \textbf{15} & 11 & 9 & 12 & \textbf{11} & 7 & 7 & 7 & \textbf{26} & 18 & 16 & 19 \\
PnPSinkToCounter & 14 & 10 & 12 & \textbf{18} & \textbf{12} & 11 & 10 & 8 & \textbf{26} & 21 & 22 & \textbf{26} \\
PnPCounterToMicrowave & \textbf{7} & 4 & 3 & 4 & 1 & 2 & 3 & \textbf{4} & \textbf{8} & 6 & 6 & \textbf{8} \\
PnPMicrowaveToCounter & 7 & 8 & 9 & \textbf{10} & \textbf{6} & 3 & 0 & 2 & \textbf{13} & 11 & 9 & 12 \\
PnPCounterToStove & \textbf{12} & 6 & 3 & 8 & \textbf{7} & 3 & 0 & 3 & \textbf{19} & 9 & 3 & 11 \\
PnPStoveToCounter & \textbf{20} & 13 & 10 & 12 & 6 & \textbf{11} & 5 & 5 & \textbf{26} & 24 & 15 & 17 \\
\addlinespace[3pt]
OpenSingleDoor & 23 & \textbf{27} & 24 & 24 & 10 & \textbf{13} & 11 & 10 & 33 & \textbf{40} & 35 & 34 \\
CloseSingleDoor & 29 & 29 & 26 & \textbf{30} & \textbf{20} & 15 & 11 & 17 & \textbf{49} & 44 & 37 & 47 \\
OpenDoubleDoor & 25 & 22 & 23 & \textbf{26} & \textbf{20} & 18 & 19 & 18 & \textbf{45} & 40 & 42 & 44 \\
CloseDoubleDoor & \textbf{27} & 22 & 22 & 26 & \textbf{17} & 13 & 13 & 12 & \textbf{44} & 35 & 35 & 38 \\
OpenDrawer & 24 & 21 & \textbf{28} & 22 & \textbf{17} & \textbf{17} & 16 & 14 & 41 & 38 & \textbf{44} & 36 \\
CloseDrawer & \textbf{30} & \textbf{30} & 29 & \textbf{30} & \textbf{20} & \textbf{20} & \textbf{20} & 19 & \textbf{50} & \textbf{50} & 49 & 49 \\
\addlinespace[3pt]
TurnOnStove & 9 & 17 & 17 & \textbf{18} & 5 & \textbf{18} & 15 & 14 & 14 & \textbf{35} & 32 & 32 \\
TurnOffStove & \textbf{7} & 6 & 5 & \textbf{7} & 0 & \textbf{3} & 1 & 1 & 7 & \textbf{9} & 6 & 8 \\
\addlinespace[3pt]
TurnOnSinkFaucet & 13 & \textbf{22} & 16 & \textbf{22} & \textbf{14} & \textbf{14} & 10 & 12 & 27 & \textbf{36} & 26 & 34 \\
TurnOffSinkFaucet & 15 & 21 & \textbf{24} & 22 & 13 & \textbf{19} & 16 & 11 & 28 & \textbf{40} & \textbf{40} & 33 \\
TurnSinkSpout & 26 & \textbf{29} & 27 & \textbf{29} & 10 & 11 & \textbf{14} & 12 & 36 & 40 & \textbf{41} & \textbf{41} \\
\addlinespace[3pt]
CoffeeSetupMug & 8 & 5 & \textbf{9} & 6 & \textbf{6} & 5 & 3 & 3 & \textbf{14} & 10 & 12 & 9 \\
CoffeeServeMug & 17 & 15 & \textbf{18} & \textbf{18} & \textbf{17} & 14 & 12 & 16 & \textbf{34} & 29 & 30 & \textbf{34} \\
CoffeePressButton & \textbf{30} & 23 & 28 & 27 & \textbf{20} & \textbf{20} & 18 & 19 & \textbf{50} & 43 & 46 & 46 \\
\addlinespace[3pt]
TurnOnMicrowave & 27 & 24 & \textbf{28} & 27 & \textbf{20} & \textbf{20} & \textbf{20} & 19 & 47 & 44 & \textbf{48} & 46 \\
TurnOffMicrowave & \textbf{30} & 28 & \textbf{30} & \textbf{30} & \textbf{20} & \textbf{20} & \textbf{20} & \textbf{20} & \textbf{50} & 48 & \textbf{50} & \textbf{50} \\
\midrule
Total successes & 431 & 401 & 408 & 438 & 292 & 286 & 253 & 256 & 723 & 687 & 661 & 694 \\
Average (\%) & 59.86 & 55.69 & 56.67 & 60.83 & 60.83 & 59.58 & 52.71 & 53.33 & 60.25 & 57.25 & 55.08 & 57.83 \\
\bottomrule
\end{tabular*}\par\endgroup

\clearpage
\begingroup\small
\centering
\setlength{\tabcolsep}{.6pt}\fontsize{8}{9.2}\selectfont
\renewcommand{\arraystretch}{1.07}
\captionof{table}{RoboCasa successes per task in 50 trials (ten per kitchen) by training scale (Fig.~\ref{fig:data-scaling}). Q-VLA uses Qwen3-VL layers 4--33. Its variants F30 and L30 use layers 1--30 and 7--36, respectively. Bold marks the best result at each scale, including ties. The last row compares W-WAM with L30 across 24 tasks.}\label{supp:rc-scale}
\renewcommand{\arraystretch}{1.015}\begin{tabular*}{\textwidth}{@{\extracolsep{\fill}}l*{4}{w{c}{29pt}}@{\hspace{6pt}}*{4}{w{c}{29pt}}@{\hspace{6pt}}*{3}{w{c}{29pt}}@{\hspace{6pt}}*{2}{w{c}{29pt}}@{}}
\toprule
& \multicolumn{4}{c}{$1\times$ training data} & \multicolumn{4}{c}{$2\times$ training data} & \multicolumn{3}{c}{$4\times$ training data} & \multicolumn{2}{c}{$5\times$ training data} \\
\cmidrule(lr){2-5}\cmidrule(lr){6-9}\cmidrule(lr){10-12}\cmidrule(l){13-14}
Task & W-WAM & Q-VLA & F30 & L30 & W-WAM & Q-VLA & F30 & L30 & W-WAM & Q-VLA & L30 & W-WAM & L30 \\
\midrule
PnPCounterToCab & \textbf{14} & 4 & 5 & 7 & \textbf{30} & 11 & 11 & 11 & \textbf{30} & 23 & 23 & \textbf{29} & 19 \\
PnPCabToCounter & \textbf{5} & 3 & 2 & \textbf{5} & 6 & 6 & 6 & \textbf{9} & \textbf{10} & 9 & 6 & \textbf{11} & 6 \\
PnPCounterToSink & \textbf{20} & 8 & 12 & 13 & \textbf{26} & 18 & 16 & 19 & \textbf{30} & 18 & 18 & \textbf{34} & 23 \\
PnPSinkToCounter & \textbf{26} & 13 & 10 & 17 & \textbf{26} & 21 & 22 & \textbf{26} & \textbf{35} & 17 & 28 & \textbf{36} & 24 \\
PnPCounterToMicrowave & \textbf{10} & 6 & 7 & \textbf{10} & \textbf{8} & 6 & 6 & \textbf{8} & \textbf{15} & 12 & \textbf{15} & \textbf{16} & 7 \\
PnPMicrowaveToCounter & 4 & \textbf{7} & 6 & \textbf{7} & \textbf{13} & 11 & 9 & 12 & \textbf{17} & 7 & 11 & \textbf{21} & 6 \\
PnPCounterToStove & \textbf{15} & 5 & 8 & 8 & \textbf{19} & 9 & 3 & 11 & \textbf{21} & 7 & 13 & \textbf{24} & 12 \\
PnPStoveToCounter & \textbf{19} & 9 & 10 & 6 & \textbf{26} & 24 & 15 & 17 & \textbf{30} & 26 & 22 & \textbf{29} & 28 \\
\addlinespace[2pt]
OpenSingleDoor & \textbf{33} & 22 & 30 & 30 & 33 & \textbf{40} & 35 & 34 & 34 & 33 & \textbf{35} & \textbf{32} & 21 \\
CloseSingleDoor & 36 & 36 & 30 & \textbf{40} & \textbf{49} & 44 & 37 & 47 & 48 & \textbf{49} & 43 & \textbf{50} & 43 \\
OpenDoubleDoor & 26 & 36 & \textbf{38} & 32 & \textbf{45} & 40 & 42 & 44 & \textbf{48} & 41 & 40 & \textbf{47} & 40 \\
CloseDoubleDoor & 38 & 38 & 36 & \textbf{41} & \textbf{44} & 35 & 35 & 38 & 33 & \textbf{38} & \textbf{38} & 33 & \textbf{40} \\
OpenDrawer & \textbf{37} & 34 & 34 & 34 & 41 & 38 & \textbf{44} & 36 & \textbf{44} & 28 & 41 & \textbf{45} & 32 \\
CloseDrawer & \textbf{50} & \textbf{50} & \textbf{50} & 49 & \textbf{50} & \textbf{50} & 49 & 49 & \textbf{50} & 43 & 47 & \textbf{50} & 49 \\
\addlinespace[2pt]
TurnOnStove & 8 & 24 & \textbf{26} & 22 & 14 & \textbf{35} & 32 & 32 & 27 & 12 & \textbf{35} & 29 & \textbf{33} \\
TurnOffStove & 5 & 4 & 9 & \textbf{14} & 7 & \textbf{9} & 6 & 8 & \textbf{9} & 8 & 5 & 8 & \textbf{10} \\
\addlinespace[2pt]
TurnOnSinkFaucet & \textbf{33} & 26 & 25 & 31 & 27 & \textbf{36} & 26 & 34 & 28 & \textbf{37} & 30 & \textbf{39} & 28 \\
TurnOffSinkFaucet & 24 & \textbf{46} & 44 & 45 & 28 & \textbf{40} & \textbf{40} & 33 & 30 & 39 & \textbf{44} & 35 & \textbf{39} \\
TurnSinkSpout & 32 & \textbf{38} & 33 & \textbf{38} & 36 & 40 & \textbf{41} & \textbf{41} & 39 & 24 & \textbf{46} & 40 & \textbf{45} \\
\addlinespace[2pt]
CoffeeSetupMug & 5 & \textbf{11} & 8 & 9 & \textbf{14} & 10 & 12 & 9 & \textbf{18} & 8 & 12 & \textbf{13} & 8 \\
CoffeeServeMug & 23 & 17 & 19 & \textbf{25} & \textbf{34} & 29 & 30 & \textbf{34} & \textbf{35} & 26 & 26 & \textbf{33} & 30 \\
CoffeePressButton & 35 & 31 & 35 & \textbf{40} & \textbf{50} & 43 & 46 & 46 & \textbf{50} & 39 & 41 & \textbf{49} & 43 \\
\addlinespace[2pt]
TurnOnMicrowave & 44 & \textbf{46} & 36 & 40 & 47 & 44 & \textbf{48} & 46 & \textbf{48} & 31 & 38 & \textbf{48} & 33 \\
TurnOffMicrowave & \textbf{50} & \textbf{50} & \textbf{50} & \textbf{50} & \textbf{50} & 48 & \textbf{50} & \textbf{50} & \textbf{50} & 43 & 48 & \textbf{50} & 48 \\
\midrule
Successes / trials & {\fontsize{7}{8}\selectfont 592/1200} & {\fontsize{7}{8}\selectfont 564/1200} & {\fontsize{7}{8}\selectfont 563/1200} & {\fontsize{7}{8}\selectfont 613/1200} & {\fontsize{7}{8}\selectfont 723/1200} & {\fontsize{7}{8}\selectfont 687/1200} & {\fontsize{7}{8}\selectfont 661/1200} & {\fontsize{7}{8}\selectfont 694/1200} & {\fontsize{7}{8}\selectfont 779/1200} & {\fontsize{7}{8}\selectfont 618/1200} & {\fontsize{7}{8}\selectfont 705/1200} & {\fontsize{7}{8}\selectfont 801/1200} & {\fontsize{7}{8}\selectfont 667/1200} \\
Overall rate & 49.33\% & 47.00\% & 46.92\% & \textbf{51.08\%} & \textbf{60.25\%} & 57.25\% & 55.08\% & 57.83\% & \textbf{64.92\%} & 51.50\% & 58.75\% & \textbf{66.75\%} & 55.58\% \\
Wins / ties / losses & \multicolumn{4}{c}{10 / 3 / 11} & \multicolumn{4}{c}{13 / 4 / 7} & \multicolumn{3}{c}{17 / 1 / 6} & \multicolumn{2}{c}{19 / 0 / 5} \\
\bottomrule
\end{tabular*}\par\endgroup

\smallskip
\begingroup\small
\centering
\setlength{\tabcolsep}{2pt}
\renewcommand{\arraystretch}{.98}
\captionof{table}{RoboCasa successes in 50 trials per task. Main is W-WAM. w/o VCT removes video supervision. Joint retains it and lets actions attend to future video tokens during training and inference. Bold marks the best result at each scale.}\label{supp:rc-video}
\fontsize{8}{10}\selectfont
\setlength{\tabcolsep}{.95pt}
\begin{tabular*}{\textwidth}{@{\extracolsep{\fill}}l*{3}{w{c}{26pt}}@{\hspace{5pt}}*{3}{w{c}{26pt}}@{\hspace{11pt}}l*{3}{w{c}{26pt}}@{\hspace{5pt}}*{3}{w{c}{26pt}}@{}}
\toprule
& \multicolumn{3}{c}{$1\times$ training data} & \multicolumn{3}{c}{$2\times$ training data} && \multicolumn{3}{c}{$1\times$ training data} & \multicolumn{3}{c}{$2\times$ training data} \\
\cmidrule(lr){2-4}\cmidrule(lr){5-7}\cmidrule(lr){9-11}\cmidrule(l){12-14}
Task & w/o~VCT & Main & Joint & w/o~VCT & Main & Joint & Task & w/o~VCT & Main & Joint & w/o~VCT & Main & Joint \\
\midrule
PnPCounterToCab & 1 & 14 & \textbf{17} & 6 & \textbf{30} & 25 & OpenDrawer & 21 & 37 & \textbf{45} & 26 & 41 & \textbf{44} \\
PnPCabToCounter & 3 & 5 & \textbf{7} & \textbf{6} & \textbf{6} & \textbf{6} & CloseDrawer & 49 & \textbf{50} & \textbf{50} & 48 & \textbf{50} & \textbf{50} \\
PnPCounterToSink & 7 & 20 & \textbf{25} & 14 & \textbf{26} & 24 & TurnOnStove & \textbf{20} & 8 & 3 & \textbf{18} & 14 & 11 \\
PnPSinkToCounter & 10 & 26 & \textbf{27} & 21 & 26 & \textbf{32} & TurnOffStove & \textbf{7} & 5 & 1 & 6 & \textbf{7} & 5 \\
PnPCounterToMicrowave & 4 & 10 & \textbf{11} & 4 & 8 & \textbf{16} & TurnOnSinkFaucet & 29 & \textbf{33} & 17 & \textbf{27} & \textbf{27} & 21 \\
PnPMicrowaveToCounter & \textbf{7} & 4 & 6 & 8 & 13 & \textbf{14} & TurnOffSinkFaucet & \textbf{35} & 24 & 27 & \textbf{32} & 28 & \textbf{32} \\
PnPCounterToStove & 6 & 15 & \textbf{20} & 14 & 19 & \textbf{24} & TurnSinkSpout & 29 & 32 & \textbf{40} & 28 & 36 & \textbf{37} \\
PnPStoveToCounter & 5 & 19 & \textbf{21} & 9 & 26 & \textbf{29} & CoffeeSetupMug & 4 & 5 & \textbf{9} & 7 & 14 & \textbf{15} \\
OpenSingleDoor & 23 & \textbf{33} & 32 & 32 & 33 & \textbf{39} & CoffeeServeMug & 11 & 23 & \textbf{24} & 22 & 34 & \textbf{36} \\
CloseSingleDoor & 39 & 36 & \textbf{48} & 40 & 49 & \textbf{50} & CoffeePressButton & 23 & 35 & \textbf{39} & 33 & \textbf{50} & 41 \\
OpenDoubleDoor & 12 & 26 & \textbf{47} & 14 & 45 & \textbf{48} & TurnOnMicrowave & 44 & 44 & \textbf{48} & 43 & \textbf{47} & \textbf{47} \\
CloseDoubleDoor & 25 & \textbf{38} & 34 & 25 & \textbf{44} & 33 & TurnOffMicrowave & 49 & \textbf{50} & \textbf{50} & 48 & \textbf{50} & \textbf{50} \\
\bottomrule
\end{tabular*}\par
\begin{tabular*}{\textwidth}{@{\extracolsep{\fill}}lcccccc@{}}
& \multicolumn{3}{c}{$1\times$ training data} & \multicolumn{3}{c}{$2\times$ training data} \\
\cmidrule(lr){2-4}\cmidrule(l){5-7}
Measure & w/o~VCT & Main & Joint & w/o~VCT & Main & Joint \\
\midrule
Successes / trials & 463/1200 & 592/1200 & 648/1200 & 531/1200 & 723/1200 & 729/1200 \\
Seen (720 trials) & 39.72\% & 51.11\% & \textbf{56.67\%} & 45.14\% & 59.86\% & \textbf{61.67\%} \\
Unseen (480 trials) & 36.88\% & 46.67\% & \textbf{50.00\%} & 42.92\% & \textbf{60.83\%} & 59.38\% \\
Overall rate & 38.58\% & 49.33\% & \textbf{54.00\%} & 44.25\% & 60.25\% & \textbf{60.75\%} \\
\bottomrule
\end{tabular*}\par\endgroup
\clearpage
\begingroup\small
\setlength{\tabcolsep}{5pt}
\centering
\captionof{table}{LIBERO-Plus success rates by task (\%). Each task pools its evaluated variants across the seven perturbation categories. Overall pools all trials, and task IDs are zero-based.}\label{supp:table-plus-tasks}
\renewcommand{\arraystretch}{1.16}\begin{tabular*}{.75\textwidth}{@{\extracolsep{\fill}}lrrrr@{}}
\toprule
Task & W-WAM & Q-VLA & Q-VLA (F30) & Q-VLA (L30) \\
\midrule
Spatial 0 & \textbf{92.21} & 77.06 & 83.98 & 78.79 \\
Spatial 1 & 54.55 & 68.69 & 68.18 & \textbf{74.24} \\
Spatial 2 & \textbf{89.14} & 78.28 & 77.90 & 83.90 \\
Spatial 3 & \textbf{82.11} & 69.92 & 62.60 & 78.46 \\
Spatial 4 & 57.86 & \textbf{66.07} & 48.57 & 48.21 \\
Spatial 5 & 62.11 & \textbf{62.50} & 58.98 & 60.94 \\
Spatial 6 & \textbf{78.45} & 75.00 & 62.07 & 67.67 \\
Spatial 7 & \textbf{77.70} & 76.95 & 54.65 & 54.65 \\
Spatial 8 & \textbf{87.78} & 72.22 & 60.56 & 64.44 \\
Spatial 9 & 73.25 & \textbf{73.66} & 56.79 & 60.08 \\
\addlinespace[3pt]
Object 0 & 72.31 & \textbf{73.14} & 68.18 & 63.22 \\
Object 1 & \textbf{87.28} & 76.30 & 75.14 & 67.63 \\
Object 2 & \textbf{84.09} & 78.79 & 74.24 & 79.55 \\
Object 3 & \textbf{77.74} & 67.81 & 62.67 & 70.89 \\
Object 4 & \textbf{65.42} & 57.01 & 50.47 & 53.27 \\
Object 5 & \textbf{75.30} & 68.53 & 59.76 & 65.74 \\
Object 6 & \textbf{87.91} & 70.33 & 62.64 & 72.16 \\
Object 7 & \textbf{69.85} & 68.38 & 48.16 & 49.26 \\
Object 8 & \textbf{85.21} & 74.71 & 73.93 & 72.37 \\
Object 9 & \textbf{81.43} & 72.14 & 71.43 & 79.29 \\
\addlinespace[3pt]
Goal 0 & 52.99 & \textbf{79.10} & 77.24 & 76.12 \\
Goal 1 & \textbf{78.85} & 67.95 & 67.31 & 66.67 \\
Goal 2 & 57.04 & 60.37 & 58.89 & \textbf{68.52} \\
Goal 3 & 46.91 & \textbf{51.23} & 49.38 & 28.09 \\
Goal 4 & \textbf{68.72} & 62.14 & 67.08 & 62.55 \\
Goal 5 & 71.11 & \textbf{80.37} & 74.81 & 75.19 \\
Goal 6 & \textbf{67.70} & 43.64 & 49.14 & 57.39 \\
Goal 7 & 87.07 & 88.79 & \textbf{89.66} & 78.45 \\
Goal 8 & \textbf{82.55} & 71.91 & 68.09 & 66.38 \\
Goal 9 & \textbf{62.25} & 40.40 & 26.82 & 44.04 \\
\addlinespace[3pt]
Long 0 & \textbf{83.96} & 67.45 & 51.89 & 72.17 \\
Long 1 & \textbf{88.57} & 74.29 & 68.57 & 71.90 \\
Long 2 & \textbf{73.31} & 62.63 & 54.45 & 61.57 \\
Long 3 & 56.25 & \textbf{58.88} & 56.91 & 51.97 \\
Long 4 & 34.49 & 30.31 & 22.65 & \textbf{47.74} \\
Long 5 & \textbf{87.76} & 40.08 & 60.76 & 64.98 \\
Long 6 & \textbf{63.25} & 53.36 & 50.18 & 49.82 \\
Long 7 & 57.73 & 54.12 & 39.18 & \textbf{61.34} \\
Long 8 & \textbf{44.64} & 42.06 & 20.60 & 34.33 \\
Long 9 & \textbf{65.47} & 50.72 & 31.65 & 45.32 \\
\midrule
Overall & \textbf{71.05} & 64.62 & 58.53 & 62.58 \\
\bottomrule
\end{tabular*}\par\endgroup
\clearpage
\begingroup\small
\setlength{\tabcolsep}{5pt}
\centering
\captionof{table}{LIBERO-Pro success rates by task (\%). Each task has 250 trials per model, pooled across the five perturbation categories. Overall pools all trials, and task IDs are zero-based.}\label{supp:table-pro-tasks}
\renewcommand{\arraystretch}{1.16}\begin{tabular*}{.75\textwidth}{@{\extracolsep{\fill}}lrrrr@{}}
\toprule
Task & W-WAM & Q-VLA & Q-VLA (F30) & Q-VLA (L30) \\
\midrule
Spatial 0 & \textbf{64.00} & 34.80 & 39.60 & 44.40 \\
Spatial 1 & 38.40 & 56.00 & \textbf{58.00} & \textbf{58.00} \\
Spatial 2 & 60.40 & 56.00 & 54.40 & \textbf{65.20} \\
Spatial 3 & \textbf{45.20} & 32.00 & 34.80 & 38.80 \\
Spatial 4 & \textbf{32.40} & 19.60 & 14.00 & 18.00 \\
Spatial 5 & 60.00 & 57.60 & 54.40 & \textbf{68.00} \\
Spatial 6 & \textbf{78.80} & 55.60 & 46.40 & 55.20 \\
Spatial 7 & \textbf{54.00} & 18.00 & 16.80 & 17.20 \\
Spatial 8 & \textbf{48.00} & 42.00 & 39.20 & 40.40 \\
Spatial 9 & \textbf{57.20} & 37.20 & 37.20 & 34.00 \\
\addlinespace[3pt]
Object 0 & \textbf{32.00} & 26.40 & 23.60 & 20.80 \\
Object 1 & \textbf{78.40} & 75.60 & 70.80 & 72.00 \\
Object 2 & \textbf{40.00} & 38.80 & 39.20 & \textbf{40.00} \\
Object 3 & \textbf{58.80} & 49.20 & 39.20 & 43.60 \\
Object 4 & \textbf{41.60} & 40.00 & 33.20 & 40.40 \\
Object 5 & \textbf{58.80} & 46.40 & 44.40 & 43.20 \\
Object 6 & 40.00 & \textbf{44.00} & 35.60 & 36.40 \\
Object 7 & \textbf{39.60} & 36.40 & 23.60 & 34.80 \\
Object 8 & 42.80 & \textbf{49.60} & 39.60 & 40.40 \\
Object 9 & \textbf{53.20} & 47.60 & 40.80 & 40.40 \\
\addlinespace[3pt]
Goal 0 & 29.60 & \textbf{38.00} & 36.00 & 33.60 \\
Goal 1 & 32.80 & 40.00 & 49.20 & \textbf{50.80} \\
Goal 2 & \textbf{35.20} & 32.40 & 34.40 & 32.00 \\
Goal 3 & \textbf{16.40} & 6.40 & 4.00 & 4.80 \\
Goal 4 & 34.00 & 25.60 & \textbf{40.40} & 35.20 \\
Goal 5 & \textbf{41.60} & 21.20 & 37.60 & 19.20 \\
Goal 6 & 28.40 & 5.20 & 10.00 & \textbf{30.40} \\
Goal 7 & 62.80 & \textbf{68.00} & 60.40 & 46.80 \\
Goal 8 & \textbf{53.60} & 14.40 & 14.00 & 20.00 \\
Goal 9 & \textbf{38.80} & 13.60 & 15.20 & 29.20 \\
\addlinespace[3pt]
Long 0 & \textbf{25.20} & 18.80 & 21.20 & 22.00 \\
Long 1 & \textbf{54.40} & 37.20 & 16.80 & 36.00 \\
Long 2 & 30.00 & \textbf{33.20} & 19.20 & 12.00 \\
Long 3 & 38.40 & 31.60 & 27.60 & \textbf{41.20} \\
Long 4 & \textbf{36.40} & 26.80 & 24.00 & 28.80 \\
Long 5 & 21.60 & 17.20 & 14.80 & \textbf{25.60} \\
Long 6 & \textbf{32.80} & 11.20 & 4.00 & 2.40 \\
Long 7 & 22.40 & 18.00 & 15.60 & \textbf{27.60} \\
Long 8 & \textbf{54.40} & 26.40 & 10.40 & 37.60 \\
Long 9 & 29.60 & \textbf{30.80} & 26.00 & 24.40 \\
\midrule
Overall & \textbf{43.55} & 34.47 & 31.64 & 35.27 \\
\bottomrule
\end{tabular*}\par\endgroup
\clearpage
\begingroup\small
\centering
\captionof{table}{LIBERO-Plus success (\%) by task and data scale. Bold marks the higher success rate within each pair. Overall success pools all 10,030 trials.}
\label{supp:plus-sweep-tasks}
\setlength{\tabcolsep}{2pt}
\renewcommand{\arraystretch}{1.11}
\begin{tabular*}{\textwidth}{@{\extracolsep{\fill}}lrrrrrrrrr@{}}
\toprule
& & \multicolumn{2}{c}{$1\times$} & \multicolumn{2}{c}{$1.25\times$} & \multicolumn{2}{c}{$1.5\times$} & \multicolumn{2}{c}{$2\times$}\\
\cmidrule(lr){3-4}\cmidrule(lr){5-6}\cmidrule(lr){7-8}\cmidrule(l){9-10}
Task & Trials & W-WAM & Q-VLA & W-WAM & Q-VLA & W-WAM & Q-VLA & W-WAM & Q-VLA \\
\midrule
Spatial 0 & 231 & \textbf{92.21} & 77.06 & \textbf{96.97} & 81.39 & \textbf{95.67} & 84.85 & \textbf{96.10} & 86.58 \\
Spatial 1 & 198 & 54.55 & \textbf{68.69} & 73.74 & \textbf{80.30} & \textbf{80.30} & 74.24 & \textbf{82.83} & 75.25 \\
Spatial 2 & 267 & \textbf{89.14} & 78.28 & \textbf{98.88} & 90.26 & \textbf{99.25} & 90.64 & \textbf{98.50} & 89.51 \\
Spatial 3 & 246 & \textbf{82.11} & 69.92 & \textbf{95.53} & 85.77 & \textbf{93.09} & 81.71 & \textbf{94.31} & 77.24 \\
Spatial 4 & 280 & 57.86 & \textbf{66.07} & 75.36 & \textbf{75.71} & \textbf{80.71} & 78.21 & \textbf{74.29} & 66.07 \\
Spatial 5 & 256 & 62.11 & \textbf{62.50} & \textbf{91.41} & 83.98 & 75.78 & \textbf{86.33} & \textbf{91.80} & 88.67 \\
Spatial 6 & 232 & \textbf{78.45} & 75.00 & \textbf{95.69} & 80.17 & \textbf{100.00} & 78.02 & \textbf{96.98} & 32.76 \\
Spatial 7 & 269 & \textbf{77.70} & 76.95 & \textbf{95.91} & 71.00 & \textbf{91.82} & 79.55 & \textbf{92.19} & 74.35 \\
Spatial 8 & 180 & \textbf{87.78} & 72.22 & \textbf{90.56} & 72.22 & \textbf{86.67} & 75.00 & \textbf{80.00} & 74.44 \\
Spatial 9 & 243 & 73.25 & \textbf{73.66} & \textbf{86.01} & 69.55 & \textbf{81.89} & 74.90 & \textbf{86.83} & 75.31 \\
\midrule
Object 0 & 242 & 72.31 & \textbf{73.14} & \textbf{87.19} & 83.47 & \textbf{87.19} & 78.51 & \textbf{88.43} & 85.95 \\
Object 1 & 173 & \textbf{87.28} & 76.30 & \textbf{94.80} & 82.08 & \textbf{93.64} & 80.92 & \textbf{93.06} & 80.35 \\
Object 2 & 264 & \textbf{84.09} & 78.79 & \textbf{93.94} & 87.12 & \textbf{92.80} & 82.20 & \textbf{92.05} & 83.33 \\
Object 3 & 292 & \textbf{77.74} & 67.81 & \textbf{92.47} & 83.90 & \textbf{91.44} & 69.52 & 81.85 & \textbf{86.30} \\
Object 4 & 214 & \textbf{65.42} & 57.01 & \textbf{85.05} & 71.96 & \textbf{82.24} & 69.16 & \textbf{83.64} & 63.55 \\
Object 5 & 251 & \textbf{75.30} & 68.53 & \textbf{91.24} & 82.87 & \textbf{88.45} & 82.47 & \textbf{89.64} & 82.87 \\
Object 6 & 273 & \textbf{87.91} & 70.33 & \textbf{93.77} & 77.29 & \textbf{93.77} & 89.38 & \textbf{92.31} & 84.98 \\
Object 7 & 272 & \textbf{69.85} & 68.38 & \textbf{89.71} & 72.43 & \textbf{91.91} & 79.78 & \textbf{91.54} & 73.90 \\
Object 8 & 257 & \textbf{85.21} & 74.71 & \textbf{89.49} & 83.27 & \textbf{90.66} & 83.27 & \textbf{87.55} & 83.27 \\
Object 9 & 280 & \textbf{81.43} & 72.14 & \textbf{92.14} & 84.64 & \textbf{92.50} & 84.29 & \textbf{93.21} & 84.29 \\
\midrule
Goal 0 & 268 & 52.99 & \textbf{79.10} & \textbf{85.07} & 82.84 & 80.60 & \textbf{81.34} & 83.21 & \textbf{86.57} \\
Goal 1 & 156 & \textbf{78.85} & 67.95 & \textbf{73.72} & 69.23 & \textbf{76.28} & 72.44 & \textbf{75.00} & 69.87 \\
Goal 2 & 270 & 57.04 & \textbf{60.37} & \textbf{89.26} & 75.56 & \textbf{90.74} & 70.37 & \textbf{91.48} & 74.81 \\
Goal 3 & 324 & 46.91 & \textbf{51.23} & \textbf{64.81} & 63.27 & \textbf{59.88} & 58.02 & \textbf{69.44} & 61.11 \\
Goal 4 & 243 & \textbf{68.72} & 62.14 & \textbf{86.42} & 68.72 & \textbf{87.24} & 72.02 & \textbf{83.13} & 69.14 \\
Goal 5 & 270 & 71.11 & \textbf{80.37} & \textbf{86.67} & 80.00 & \textbf{94.07} & 74.81 & \textbf{94.44} & 85.19 \\
Goal 6 & 291 & \textbf{67.70} & 43.64 & \textbf{78.69} & 52.92 & \textbf{83.51} & 71.82 & \textbf{85.57} & 40.21 \\
Goal 7 & 232 & 87.07 & \textbf{88.79} & 79.74 & \textbf{87.50} & \textbf{91.38} & 89.22 & \textbf{87.93} & 83.19 \\
Goal 8 & 235 & \textbf{82.55} & 71.91 & \textbf{89.36} & 74.47 & \textbf{88.94} & 76.60 & \textbf{88.09} & 80.85 \\
Goal 9 & 302 & \textbf{62.25} & 40.40 & \textbf{81.46} & 58.28 & \textbf{85.43} & 66.89 & \textbf{81.13} & 71.19 \\
\midrule
Long 0 & 212 & \textbf{83.96} & 67.45 & \textbf{79.72} & 76.42 & \textbf{91.98} & 73.11 & \textbf{85.85} & 76.89 \\
Long 1 & 210 & \textbf{88.57} & 74.29 & \textbf{96.67} & 90.00 & \textbf{94.29} & 84.76 & \textbf{95.24} & 89.52 \\
Long 2 & 281 & \textbf{73.31} & 62.63 & \textbf{94.66} & 66.90 & \textbf{93.59} & 72.60 & \textbf{97.86} & 78.65 \\
Long 3 & 304 & 56.25 & \textbf{58.88} & \textbf{91.12} & 85.53 & \textbf{94.08} & 82.57 & \textbf{96.05} & 88.49 \\
Long 4 & 287 & \textbf{34.49} & 30.31 & 57.14 & \textbf{59.93} & \textbf{69.34} & 47.39 & \textbf{80.14} & 55.05 \\
Long 5 & 237 & \textbf{87.76} & 40.08 & \textbf{94.51} & 81.86 & \textbf{95.36} & 83.12 & \textbf{97.47} & 77.22 \\
Long 6 & 283 & \textbf{63.25} & 53.36 & \textbf{90.46} & 60.07 & \textbf{72.79} & 62.90 & \textbf{81.27} & 75.97 \\
Long 7 & 194 & \textbf{57.73} & 54.12 & \textbf{80.41} & 72.68 & \textbf{84.54} & 64.43 & \textbf{84.54} & 73.20 \\
Long 8 & 233 & \textbf{44.64} & 42.06 & \textbf{84.98} & 38.20 & \textbf{87.98} & 52.79 & \textbf{74.25} & 63.52 \\
Long 9 & 278 & \textbf{65.47} & 50.72 & \textbf{61.15} & 55.40 & \textbf{82.73} & 52.16 & \textbf{91.37} & 64.03 \\
\midrule
Overall & 10,030 & \textbf{71.05} & 64.62 & \textbf{86.23} & 74.69 & \textbf{87.17} & 75.07 & \textbf{87.79} & 75.25 \\
\bottomrule
\end{tabular*}\par\endgroup
\clearpage
\begingroup\small
\centering
\captionof{table}{LIBERO-Plus success (\%) by task after adding 12 or 24 demonstrations per task. Within each data scale, bold marks the highest score, including ties. All policies use ten epochs. Overall rates pool trials across tasks. \wamvariants}
\label{supp:plus-expanded-tasks}
\setlength{\tabcolsep}{2pt}
\renewcommand{\arraystretch}{1.11}
\begin{tabular*}{\textwidth}{@{\extracolsep{\fill}}llrrrrrrrrrr@{}}
\toprule
& & & \multicolumn{3}{c}{$1.25\times$ data} & \multicolumn{6}{c}{$1.5\times$ data}\\
\cmidrule(lr){4-6}\cmidrule(l){7-12}

Suite & ID & Trials & W-WAM & Q-VLA & w/ CA & W-WAM & Q-VLA & F30 & L30 & w/o~VCT & Joint \\
\midrule
Spatial & 0 & 231 & \textbf{96.97} & 81.39 & \textbf{96.97} & 95.67 & 84.85 & 81.82 & 82.68 & 86.58 & \textbf{99.57} \\
 & 1 & 198 & 73.74 & 80.30 & \textbf{85.35} & 80.30 & 74.24 & 80.30 & 82.32 & 41.41 & \textbf{90.91} \\
 & 2 & 267 & \textbf{98.88} & 90.26 & 97.00 & \textbf{99.25} & 90.64 & 87.64 & 89.14 & 89.89 & 94.76 \\
 & 3 & 246 & \textbf{95.53} & 85.77 & 92.28 & 93.09 & 81.71 & 83.33 & 82.93 & 84.55 & \textbf{95.53} \\
 & 4 & 280 & 75.36 & 75.71 & \textbf{87.50} & \textbf{80.71} & 78.21 & 73.57 & 70.00 & 54.64 & 75.00 \\
 & 5 & 256 & \textbf{91.41} & 83.98 & 85.55 & 75.78 & 86.33 & 82.03 & 82.03 & 71.48 & \textbf{89.45} \\
 & 6 & 232 & 95.69 & 80.17 & \textbf{99.14} & \textbf{100.00} & 78.02 & 76.29 & 80.60 & 85.78 & 95.69 \\
 & 7 & 269 & \textbf{95.91} & 71.00 & 92.19 & 91.82 & 79.55 & 56.51 & 72.12 & 72.86 & \textbf{94.05} \\
 & 8 & 180 & \textbf{90.56} & 72.22 & 84.44 & 86.67 & 75.00 & 72.22 & 77.78 & 25.00 & \textbf{99.44} \\
 & 9 & 243 & 86.01 & 69.55 & \textbf{89.71} & 81.89 & 74.90 & 68.72 & 67.08 & 62.96 & \textbf{93.42} \\
\midrule
Object & 0 & 242 & \textbf{87.19} & 83.47 & 84.30 & 87.19 & 78.51 & 75.21 & 71.49 & \textbf{88.84} & 86.78 \\
 & 1 & 173 & \textbf{94.80} & 82.08 & 89.60 & \textbf{93.64} & 80.92 & 76.30 & 88.44 & 79.77 & 87.86 \\
 & 2 & 264 & \textbf{93.94} & 87.12 & 91.29 & \textbf{92.80} & 82.20 & 81.44 & 81.82 & 89.02 & 91.29 \\
 & 3 & 292 & 92.47 & 83.90 & \textbf{93.49} & 91.44 & 69.52 & 80.48 & 85.27 & 86.30 & \textbf{91.78} \\
 & 4 & 214 & 85.05 & 71.96 & \textbf{86.92} & \textbf{82.24} & 69.16 & 73.36 & 65.89 & 72.43 & \textbf{82.24} \\
 & 5 & 251 & \textbf{91.24} & 82.87 & 88.45 & 88.45 & 82.47 & 80.08 & 86.85 & 86.45 & \textbf{91.63} \\
 & 6 & 273 & 93.77 & 77.29 & \textbf{95.24} & \textbf{93.77} & 89.38 & 82.78 & 83.88 & 72.16 & 90.48 \\
 & 7 & 272 & \textbf{89.71} & 72.43 & 88.97 & \textbf{91.91} & 79.78 & 45.96 & 69.12 & 79.41 & 91.54 \\
 & 8 & 257 & \textbf{89.49} & 83.27 & 88.33 & \textbf{90.66} & 83.27 & 82.10 & 82.10 & 87.55 & 85.99 \\
 & 9 & 280 & \textbf{92.14} & 84.64 & 87.14 & \textbf{92.50} & 84.29 & 84.64 & 90.00 & 83.21 & 90.71 \\
\midrule
Goal & 0 & 268 & \textbf{85.07} & 82.84 & 83.58 & 80.60 & 81.34 & 84.70 & 83.58 & 79.85 & \textbf{85.07} \\
 & 1 & 156 & 73.72 & 69.23 & \textbf{78.21} & 76.28 & 72.44 & 66.03 & 72.44 & 65.38 & \textbf{83.33} \\
 & 2 & 270 & 89.26 & 75.56 & \textbf{90.00} & 90.74 & 70.37 & 77.41 & 72.96 & 77.78 & \textbf{91.11} \\
 & 3 & 324 & 64.81 & 63.27 & \textbf{68.83} & 59.88 & 58.02 & 49.07 & 62.96 & 76.23 & \textbf{84.26} \\
 & 4 & 243 & \textbf{86.42} & 68.72 & 80.66 & \textbf{87.24} & 72.02 & 69.96 & 67.08 & 34.16 & 81.48 \\
 & 5 & 270 & \textbf{86.67} & 80.00 & 85.56 & \textbf{94.07} & 74.81 & 76.67 & 79.63 & 77.04 & 88.52 \\
 & 6 & 291 & 78.69 & 52.92 & \textbf{82.13} & 83.51 & 71.82 & 71.13 & 49.83 & 71.48 & \textbf{89.00} \\
 & 7 & 232 & 79.74 & 87.50 & \textbf{92.24} & 91.38 & 89.22 & 77.59 & 87.07 & 80.17 & \textbf{92.24} \\
 & 8 & 235 & 89.36 & 74.47 & \textbf{89.79} & 88.94 & 76.60 & 71.06 & 79.15 & 71.91 & \textbf{90.64} \\
 & 9 & 302 & 81.46 & 58.28 & \textbf{85.10} & 85.43 & 66.89 & 61.59 & 50.33 & 65.56 & \textbf{86.09} \\
\midrule
Long & 0 & 212 & 79.72 & 76.42 & \textbf{84.43} & \textbf{91.98} & 73.11 & 65.57 & 75.94 & 61.32 & 91.04 \\
 & 1 & 210 & \textbf{96.67} & 90.00 & 95.71 & 94.29 & 84.76 & 84.76 & 88.10 & 82.86 & \textbf{98.57} \\
 & 2 & 281 & 94.66 & 66.90 & \textbf{95.73} & 93.59 & 72.60 & 73.67 & 71.89 & 72.60 & \textbf{96.44} \\
 & 3 & 304 & \textbf{91.12} & 85.53 & 84.54 & 94.08 & 82.57 & 76.32 & 76.64 & 86.51 & \textbf{96.71} \\
 & 4 & 287 & 57.14 & \textbf{59.93} & 54.70 & 69.34 & 47.39 & 55.05 & 71.08 & 61.32 & \textbf{90.94} \\
 & 5 & 237 & 94.51 & 81.86 & \textbf{96.20} & 95.36 & 83.12 & 79.32 & 83.54 & 78.48 & \textbf{96.20} \\
 & 6 & 283 & \textbf{90.46} & 60.07 & 75.62 & 72.79 & 62.90 & 55.12 & 69.61 & 66.78 & \textbf{91.52} \\
 & 7 & 194 & \textbf{80.41} & 72.68 & 77.32 & 84.54 & 64.43 & 70.62 & 76.29 & 69.59 & \textbf{88.66} \\
 & 8 & 233 & \textbf{84.98} & 38.20 & 83.69 & \textbf{87.98} & 52.79 & 56.22 & 51.50 & 42.06 & 87.12 \\
 & 9 & 278 & 61.15 & 55.40 & \textbf{73.74} & 82.73 & 52.16 & 62.95 & 56.83 & 73.38 & \textbf{87.77} \\
\midrule
Overall &  & 10,030 & 86.23 & 74.69 & \textbf{86.34} & 87.17 & 75.07 & 72.44 & 75.00 & 73.04 & \textbf{90.31} \\
\bottomrule
\end{tabular*}\par\endgroup
\clearpage

\begingroup\small
\setlength{\tabcolsep}{5pt}
\centering
\captionof{table}{LIBERO-Plus success rates by perturbation category (\%). Each row pools all evaluated trials in that category.}\label{supp:table-plus-perturbations}
\begin{tabular*}{.75\textwidth}{@{\extracolsep{\fill}}lrrrr@{}}
\toprule
Perturbation & W-WAM & Q-VLA & Q-VLA (F30) & Q-VLA (L30) \\
\midrule
Background & 39.41 & \textbf{79.37} & 70.45 & 68.77 \\
Robot state & 62.45 & \textbf{65.16} & 58.06 & 55.35 \\
Camera & \textbf{59.29} & 48.03 & 40.65 & 53.60 \\
Language & \textbf{88.87} & 44.70 & 31.16 & 39.75 \\
Sensor noise & 71.02 & 68.89 & 70.33 & \textbf{72.08} \\
Object layout & \textbf{77.84} & 73.18 & 67.74 & 74.69 \\
Lighting & \textbf{95.97} & 82.57 & 81.00 & 80.39 \\
\midrule
Overall & \textbf{71.05} & 64.62 & 58.53 & 62.58 \\
\bottomrule
\end{tabular*}\par\endgroup
\bigskip
\begingroup\small
\setlength{\tabcolsep}{5pt}
\centering
\captionof{table}{LIBERO-Pro success rates by perturbation category (\%). Each row pools all evaluated trials in that category.}\label{supp:table-pro-perturbations}
\begin{tabular*}{.75\textwidth}{@{\extracolsep{\fill}}lrrrr@{}}
\toprule
Perturbation & W-WAM & Q-VLA & Q-VLA (F30) & Q-VLA (L30) \\
\midrule
Object & \textbf{79.00} & 69.60 & 66.95 & 71.60 \\
Swap & \textbf{3.50} & 0.75 & 0.30 & 0.55 \\
Language & \textbf{92.85} & 63.70 & 60.30 & 66.45 \\
Task & 19.60 & \textbf{19.90} & 19.10 & 19.75 \\
Environment & \textbf{22.80} & 18.40 & 11.55 & 18.00 \\
\midrule
Overall & \textbf{43.55} & 34.47 & 31.64 & 35.27 \\
\bottomrule
\end{tabular*}\par\endgroup

\bigskip
\section{Offline inference with LIBERO checkpoints}
\label{supp:offline-inference}

\pairedtext{To measure the inference cost of video conditioning, we profile Q-VLA and the three W-WAM variants from the LIBERO experiment with 24 additional trajectories per task (Table~\ref{tab:latency-tradeoff}). All four checkpoints correspond to 34,270 optimizer updates. We run each policy separately on one RTX 5090 at batch size one. We hold the recorded main and wrist images and the robot state fixed, and cycle through four Franka instructions. Each policy encodes the instruction on every call.}{We use 12 warm-up calls per model to compile the JAX functions and reuse the compiled executables for 200 timed calls (50 per instruction). We measure wall-clock time from input preprocessing through ten denoising steps to the return of a 32-action chunk. This interval excludes communication with the robot and action execution.}

\par\medskip
\begingroup
\centering\small
\captionsetup{hypcap=false}
\captionof{table}{Offline latency per 32-action chunk and GPU memory per process. P50 and P95 denote the median and 95th percentile over 200 calls. We sample memory with NVML at approximately 10\,ms intervals and report the time-weighted mean and sampled peak. \wamvariants}
\label{supp:tab-libero-latency}
\setlength{\tabcolsep}{5pt}
\renewcommand{\arraystretch}{1.15}
\begin{tabular*}{\textwidth}{@{\extracolsep{\fill}}lrrrrr@{}}
\toprule
& \multicolumn{3}{c}{Latency (ms)} & \multicolumn{2}{c}{Memory (GiB)} \\
\cmidrule(lr){2-4}\cmidrule(l){5-6}
Policy & Mean & P50 & P95 & Mean & Peak \\
\midrule
W-WAM & 83.25 & 83.23 & 83.80 & 23.56 & 23.61 \\
Q-VLA & 67.57 & 67.54 & 68.26 & 18.50 & 18.54 \\
W-WAM w/o~VCT & 83.11 & 83.15 & 83.74 & 23.56 & 23.61 \\
W-WAM-Joint & 399.91 & 400.02 & 401.46 & 23.79 & 23.81 \\
\bottomrule
\end{tabular*}
\par\endgroup
\end{document}